\documentclass{article}

\usepackage{iclr2027_conference,times}
\usepackage[T1]{fontenc}

\usepackage{graphicx}
\usepackage{amsmath,amssymb}
\usepackage{amsthm}
\usepackage{booktabs}
\usepackage{float}
\usepackage{multirow}
\usepackage{wrapfig}
\usepackage{microtype}
\usepackage{url}
\usepackage{hyperref}
\usepackage[capitalize]{cleveref}

\AtBeginDocument{%
  \crefname{table}{Table}{Tables}%
  \Crefname{table}{Table}{Tables}%
  \crefname{figure}{Figure}{Figures}%
  \Crefname{figure}{Figure}{Figures}%
  \crefname{section}{Section}{Sections}%
  \Crefname{section}{Section}{Sections}%
  \crefname{equation}{Equation}{Equations}%
  \Crefname{equation}{Equation}{Equations}%
  \crefname{proposition}{Proposition}{Propositions}%
  \Crefname{proposition}{Proposition}{Propositions}%
}
\newtheorem{proposition}{Proposition}

\newcommand{\bb}{f}                       
\newcommand{\md}{\Phi_{\theta}}           
\newcommand{\Fg}{F}                       
\newcommand{\Tz}{T}                       
\newcommand{\Zs}{Y}                       
\newcommand{\miou}{mIoU}

\title{Foveal Re-Encoding for Frozen Backbones}

\author{Junghwan Park \\
TelePIX \\
\texttt{junghwan@telepix.net}}

\iclrfinalcopy

\begin{document}

\maketitle

\begin{abstract}
Human vision is foveated, resolving detail only around the point of gaze and moving it wherever the task needs acuity, whereas a vision foundation model encodes one global view into a low-resolution grid and can look closer only by pushing a crop through the backbone again. Feature upsamplers do not change this, since they are trained to reproduce the backbone's encoding of the same field of view sampled more finely, which leaves the scale of analysis where the single global pass put it. We give a frozen DINOv3 a fovea. Conditioned on a point query, foveal re-encoding (FoRE) runs a lightweight modulator on the coarse map and the queried box of that same global view, predicting the features the backbone would produce by re-encoding the box at native resolution, in 2.8 milliseconds per query and almost six times more cheaply. It reads no pixel outside the view an image-guided upsampler receives, and what it learns is a remapping of that view's encoding rather than a reconstruction from pixels, so it differs from an upsampler in what it predicts rather than in what it reads. Distillation against the backbone's own re-encodings needs no labels or backbone updates. Across 25 datasets, more than fifteen readouts, and three domains, the predicted features are the strongest source apart from the teacher almost everywhere and lead every upsampling baseline by wide margins under in-context matching, with the largest gains where one wide-field encoding collapses most structure. On per-patch readouts they surpass even the re-encoding they were distilled from, an effect we trace to variance reduction and summarize in an averaging law for when it appears and reverses.
\end{abstract}

\section{Introduction}
\label{sec:intro}

\begin{wrapfigure}[18]{r}{0.42\textwidth}
  \vspace{-\intextsep}
  \centering
  \includegraphics[width=0.37\textwidth]{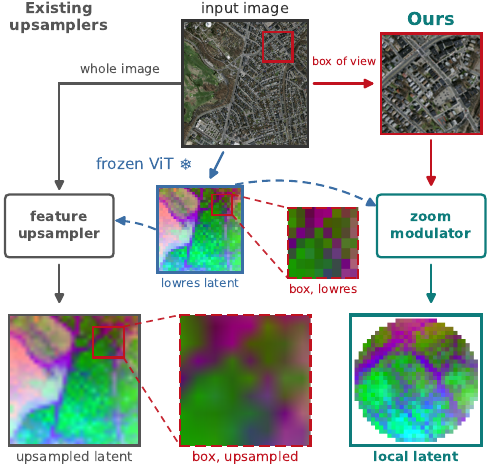}
  \caption{\textbf{Motivation.} Both branches see one image and its coarse map, which an upsampler resamples while our modulator re-encodes the marked box.}
  \label{fig:motiv}
\end{wrapfigure}
The eye does not analyze a scene at a single resolution. Acuity falls off sharply with distance from the point of gaze, and a saccade brings the fovea to whatever the task needs to see clearly, so a fixed budget of photoreceptors buys detail where it matters and coarse context everywhere else. Vision foundation models such as DINOv2~\citep{oquab2023dinov2} and DINOv3~\citep{simeoni2025dinov3} offer no counterpart, since they resize an image to a fixed global view and encode it once into a feature grid far below the pixel grid, committing every location to one wide-field scale of analysis. The loss is most conspicuous in remote sensing, where buildings, roads, and vehicles remain visible in the view yet collapse into a handful of patch tokens. The constraint tightens under a fixed compute budget, as on a satellite~\citep{park2026summarize} or a mobile robot, where the scene dwarfs the encoder, so re-encoding all of it at the resolution a few regions demand is out of reach, though those regions are usually all the task needs.

No remedy today supplies a fovea, as \cref{fig:motiv} illustrates, since one available route is faithful but expensive and the other is cheap but blind to the scale of the region. Re-encoding the queried crop of that same global view, whose pixels an upsampler also receives, reproduces the encoding of the region cut from the full-resolution image at a patch cosine of 0.986, while interpolating the coarse map reaches 0.635, so what the coarse map lacks is not pixels but an analysis at the scale of the region. Re-encoding, however, spends a full forward pass on every glance, and retraining the encoder for flexible resolutions~\citep{beyer2023flexivit, dehghani2023patch} presupposes control of pretraining. Feature upsamplers~\citep{kopf2007joint, fu2024featup} are cheap, but the learned ones~\citep{wimmer2026anyup, couairon2026jafar} train on the backbone's own encoding of the same field of view sampled more finely, so they add detail at the scale of analysis the wide-field pass has fixed rather than at that of the region. FeatSharp~\citep{ranzinger2025featsharp} also fuses re-encoded tiles, but they are fixed in advance and cost a pass each. The eye provides what is missing, cheap high-acuity features at a chosen location on an intact global percept.

\begin{figure}[t]
  \centering
  \includegraphics[width=\linewidth]{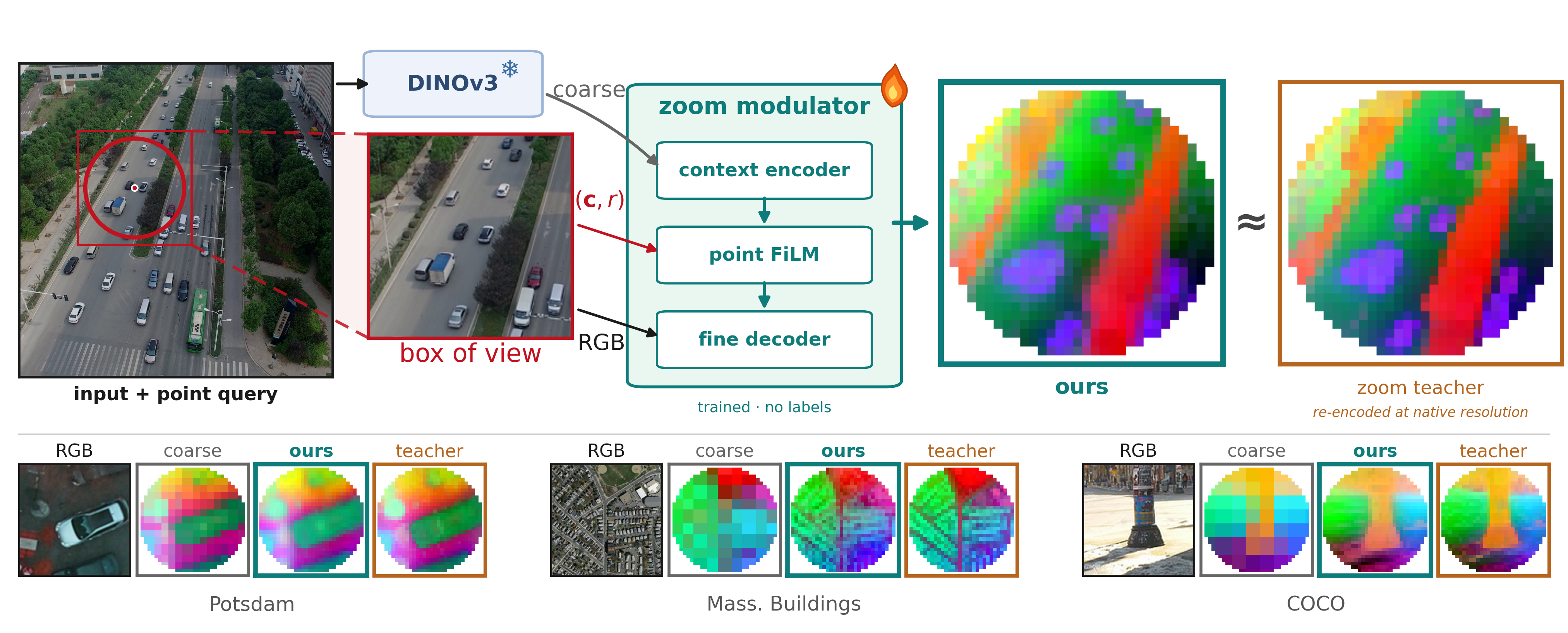}
  \caption{\textbf{Method overview.} The frozen backbone encodes the global view once, and a lightweight modulator, conditioned on the point query and the queried box of that view, turns the coarse map into a prediction of the zoom teacher, the features the backbone would produce by re-encoding the box at native resolution. The strip shows joint PCA of the coarse map, our prediction, and the teacher for three queries. Each feature panel shows the query support, the disc our model may change.}
  \label{fig:teaser}
\end{figure}

This paper builds that mechanism for a frozen backbone, as sketched in \cref{fig:teaser}. A point query, consisting of a normalized center and a normalized radius, plays the role of gaze, and a modulator reads the global feature map together with the queried box of that view and predicts the features the backbone would produce by re-encoding the box at native resolution. We call that re-encoding the zoom teacher and distill it without labels or backbone updates, and although the modulator reads only what an image-guided upsampler reads, it learns a re-encoding rather than a filter. Active and glimpse-based vision have long placed resolution where a task needs it~\citep{bajcsy1988active, mnih2014recurrent}, but they train an encoder end to end, whereas we retrofit a fovea onto a frozen checkpoint. Feature change is structurally confined to a disc around the query, keeping the untouched global map as periphery, and once the view is encoded each foveation costs 2.8 milliseconds, almost six times cheaper than re-encoding. A fixed budget therefore buys many glances rather than one. \Cref{fig:demo} shows this on one aerial tile, where the places worth a closer look cover a small part of the scene, so one wide pass settles where they are and a few queries resolve them without re-encoding the rest.

We evaluate it as a drop-in feature source under the readouts dense tasks already run on frozen features~\citep{amir2021deep, balazevic2023towards}, across 25 datasets, more than fifteen readouts, and three domains. It is the best source apart from the teacher on nine of eleven segmentation readouts, and its margin over upsampling baselines is widest where the wide-field encoding destroys the most structure, correlating at 0.82 with the teacher's lead over interpolation. The recipe reproduces the ordering on three further frozen encoders. Readouts that decide patch by patch even prefer the prediction to the re-encoding it imitates, raising five-shot in-context segmentation from 0.432 to 0.491 mean intersection over union (\miou{}) and depth accuracy on 18 of 21 datasets. Distilled students sometimes overtake their teachers~\citep{hinton2015distilling, ranzinger2024radio}, and here the cause is variance reduction, since training over tens of thousands of images shrinks what a re-encoding does not share with nearby inputs. It is not the per-image artifact that registers and test-time decomposition remove inside one encoding~\citep{darcet2024vision, yang2024denoising}, as \cref{sec:related} details. We organize this into an averaging law that predicts where the reversal appears and reverses.
\begin{itemize}
  \setlength{\itemsep}{1pt}
  \setlength{\parskip}{0pt}
  \item We introduce foveal re-encoding (FoRE), an interface that addresses a frozen vision foundation model by a location and a scale rather than by a resolution, together with the distillation target that gives the interface its content, the encoding the backbone itself would produce once the queried region fills the frame, learned from unlabeled images alone.
  \item We separate what re-encoding provides from what resampling reaches, and give an averaging law for when a distilled re-encoding beats its teacher and when it does not.
  \item We show that the interface is practical rather than diagnostic, since one encoding of the view serves a stream of glances at a small cost each, which is cheaper than re-encoding from the second glance onward and than upsampling the whole frame over a fovea's range.
\end{itemize}

\section{Foveal Re-Encoding}
\label{sec:method}

\subsection{Problem setting and geometry}
\label{sec:method_setting}

Let $\bb$ denote a frozen vision transformer that maps a square image to a grid of patch features. Every image is center-cropped to a square canonical frame, kept at its full resolution, to which all normalized coordinates refer. The global view $I^{g}$ is that frame resized to a fixed view resolution, which the backbone encodes in a single pass, and its encoding $\Fg=\bb(I^{g})$ is the coarse map, a patch grid whose resolution lies far below the pixel grid. The backbone and the view are instantiated in \cref{sec:setup}. A point query
\begin{equation}
  q=(\mathbf{c},r),\qquad \mathbf{c}\in[0,1]^{2},\quad r\in[0.10,\,0.25],
  \label{eq:query}
\end{equation}
pairs a normalized center with a normalized radius, sampled log-uniformly over that range during training and drawn from the same range at evaluation. The query selects the square box
\begin{equation}
  B(q)=\bigl\{\mathbf{x}:\lVert\mathbf{x}-\mathbf{c}\rVert_{\infty}\le(1+\beta)\,r\bigr\},
  \label{eq:box}
\end{equation}
in which $\beta=0.15$ is a context margin. The box is square because the encoder consumes square inputs, and which subset of it a query may change is a separate question, settled in \cref{sec:method_arch}.

The box is cut twice, and the two crops differ only in where their pixels come from. The teacher crop $I^{z}$ is cut from the canonical frame at its full resolution, before any resizing, whereas the student crop $I^{v}$ is cut from the global view $I^{g}$ and so holds no pixel outside the view the backbone has already encoded. Both are then resized to the view resolution, the input size the backbone is run at, and they play distinct roles,
\begin{equation}
  \Tz=\bb(I^{z}),
  \qquad\quad
  \Zs=\md(\Fg,q,I^{v}).
  \label{eq:teacher_student}
\end{equation}
The zoom teacher $\Tz$ is the backbone's re-encoding of the box, and by native resolution we mean that its pixels come from the canonical frame rather than the view. Its patch grid, the teacher grid, is the grid on which the student modulator $\md$ renders its prediction $\Zs$. Throughout the paper superscripts name image kinds and subscripts index patches, with $i$ running over the coarse grid and $j$ over the teacher grid. Wherever the canonical frame is wider than the view the teacher does resolve detail the view discarded, bounded by the query magnification because the teacher crop is itself resized to the view resolution, and elsewhere the two crops carry the same pixels. The teacher remains equally far from the interpolated coarse map in both regimes, as \cref{sec:appendix_impl} verifies.

Since $B(q)$ spans a fraction $2(1+\beta)\,r$ of the frame and is re-encoded at the same resolution as the view, the query range of \cref{eq:query} corresponds to magnifications
\begin{equation}
  \frac{1}{2(1+\beta)\,r}\;\in\;[1.7,\,4.3].
  \label{eq:magnification}
\end{equation}
How much of the teacher is reachable from $I^{v}$ at all? A control teacher $\Tz^{v}=\bb(I^{v})$ answers this by applying the identical crop-and-encode procedure to the student's own pixel input, measuring what a backbone-equivalent computation recovers from those pixels. In our main instantiation, measured on held-out images whose canonical frames are twice as wide as the view so that the two crops genuinely differ, the cosine between $\Tz^{v}$ and $\Tz$ is 0.986. Almost the entire benefit of looking closer therefore comes from re-encoding the region at the scale of the query rather than from resolving new pixels, which \cref{sec:appendix_ctrl} confirms on the readouts. It is that scale-conditioned re-encoding, which a transformer performs differently when a structure occupies a few patches and when it fills the frame, that the student learns. In the same measurement our deployed model attains a patch cosine of 0.847 against 0.635 for bilinear sampling of $\Fg$, closing three fifths of the distance to the control teacher. Which of its two inputs carries that content is measurable in the same way. Withholding the coarse map leaves the modulator below plain interpolation, whereas withholding the crop pixels costs almost nothing (\cref{sec:analysis_ablation}), so a glance is a query-local remapping of the wide-field encoding rather than a regression of features from pixels, which is what lets it cost a fraction of a forward pass.

\subsection{Zoom modulator}
\label{sec:method_arch}

\paragraph{Support.}
Which region may a query change? We take the support to be a sublevel set of a distance $\rho$ on the canonical frame,
\begin{equation}
  S(q)=\bigl\{\mathbf{x}:\rho(\mathbf{x},\mathbf{c})\le\kappa r\bigr\},
  \label{eq:support}
\end{equation}
where $\kappa=1.10$ is a support multiplier, and we ask which $\rho$ the query itself justifies. The support is a function of the query alone, so rotating the image about $\mathbf{c}$ rotates the support with it, while $q$, carrying nothing but a center and a scale, is unchanged by that rotation, so $S(q)$ must be invariant under every rotation about $\mathbf{c}$. A norm whose balls are invariant under all rotations is a multiple of the Euclidean norm, so isotropy alone fixes $\rho(\mathbf{x},\mathbf{c})=\lVert\mathbf{x}-\mathbf{c}\rVert_{2}$ and makes $S(q)$ a disc of radius $\kappa r$, whereas the $\ell_{1}$ diamond and the $\ell_{\infty}$ box of \cref{eq:box} are invariant only under the rotations that permute the axes. An anisotropic support would resolve detail farther along some image directions than others for a reason present in neither the query nor the image, and it would blunt the scalar $r$, since a box of half-side $\kappa r$ reaches $\sqrt{2}\,\kappa r$ diagonally and so supervises an extent that differs by 41 percent with direction. The same reasoning makes a biological fovea radial.

\paragraph{Modulated global map.}
Inside $\md$, a context encoder of stacked depthwise convolutional blocks processes $\Fg$ strictly locally into a context map $H$. A point-query encoder embeds $q$ through a rasterized support mask and Fourier features of the center and radius, and a spatial feature-wise linear modulation (FiLM) layer~\citep{perez2018film}, zero-initialized so training starts from the identity, injects that embedding into $H$ to yield a modulated context map $\tilde H$. The frozen map is updated only inside the support,
\begin{equation}
  M_{i}=\Fg_{i}+s_{i}\,\xi(\tilde H_{i}),
  \qquad
  s_{i}=\mathbf{1}\bigl[\mathbf{x}_{i}\in S(q)\bigr],
  \label{eq:modulator}
\end{equation}
with $i$ indexing patches of the coarse grid, $\mathbf{x}_{i}$ the canonical coordinate of patch $i$, and $\xi$ a learned projection, so that the indicator $\mathbf{1}[\cdot]$ makes the hard gate $s_{i}$ zero all change outside the disc.

\paragraph{Fine decoder.}
A coordinate-conditioned fine decoder renders $\Zs$ on the teacher patch grid. With $\mathbf{x}_{j}$ the canonical coordinate of target patch $j$,
\begin{equation}
  \Zs_{j}=M(\mathbf{x}_{j})+s_{j}\,\psi\bigl(\tilde H_{\mathcal{N}(j)},\mathbf{x}_{j},q,I^{v}\bigr),
  \label{eq:decoder}
\end{equation}
where $M(\mathbf{x}_{j})$ bilinearly samples the modulated map, $\mathcal{N}(j)$ its $3\times3$ neighborhood, $I^{v}$ enters through a convolutional encoder, $s_{j}=\mathbf{1}[\mathbf{x}_{j}\in S(q)]$ applies the support test on the fine grid, and $\psi$ is a per-patch multilayer perceptron. This decoder is the dominant lever, as \cref{sec:analysis_ablation} shows.

\paragraph{Structural locality.}
Locality follows from \cref{eq:modulator,eq:decoder} rather than training. The gates zero all change outside $S(q)$, the context encoder has no global pathway, and the decoder reads only local neighborhoods, so distant regions cannot be altered, and everything the model can modulate lies inside the teacher crop because $\kappa\le 1+\beta$. The gates are binary rather than graded so \cref{eq:modulator} leaves the map exactly frozen outside the disc, which keeps the global percept valid with no term in the objective to enforce it. On the teacher grid the residual vanishes outside the disc as well, while the bilinear sample $M(\mathbf{x}_{j})$ still reaches a modulated token within one coarse patch of the boundary, so exactness on that grid holds outside a band of that width, which no reported number touches because every readout scores supported positions only. The disc leaves the corners of $B(q)$ unsupervised, which matters only where a support must tile an image, and the box variant covering them costs per-patch matching accuracy, so the disc remains the default, as \cref{sec:appendix_gate} reports.

\subsection{Self-supervised distillation objective}
\label{sec:method_loss}

The objective is a single distillation term, the mean cosine distance to the teacher over supported patches,
\begin{equation}
  \mathcal{L}
  =\frac{\sum_{j}s_{j}\bigl(1-\cos(\Zs_{j},\Tz_{j})\bigr)}{\sum_{j}s_{j}},
  \label{eq:zoom}
\end{equation}
with the teacher under stop-gradient. Training reads only unlabeled images and the backbone receives no gradient, so at test time the view is encoded once and each further query costs only the modulator and the decoder. Corpus and optimization details appear in \cref{sec:setup,sec:appendix_impl}.

\section{Experimental Setup}
\label{sec:setup}

\paragraph{Instantiation.}
Our main experiments instantiate the method on DINOv3 ViT-L/16~\citep{simeoni2025dinov3} with a $512^2$ global view, whose coarse map is a $32\times32$ grid of 1024-dimensional patch features, and teacher crops are re-encoded at that same resolution. The modulator carries 9.2M trainable parameters and trains for 24k steps with two queries per image, while the backbone-generality study of \cref{sec:results_domains} retrains it unchanged on DINOv2 ViT-L/14~\citep{oquab2023dinov2} and Franca ViT-L/14~\citep{venkataramanan2026franca} with $448^2$ views and on RADIO ViT-L/16~\citep{ranzinger2024radio} with $512^2$ views. Architecture and optimization details are given in \cref{sec:appendix_impl}.

\paragraph{Training data.}
The training corpus holds 15{,}000 unlabeled images, 6{,}000 COCO~\citep{lin2014microsoft} photographs and 9{,}000 aerial and satellite images from six public sources, namely OpenEarthMap~\citep{xia2023openearthmap}, xView2~\citep{gupta2019creating}, LoveDA~\citep{wang2021loveda}, DeepGlobe~\citep{demir2018deepglobe}, SpaceNet1~\citep{van2018spacenet}, and SpaceNet7~\citep{van2021multi}. No annotation reaches it. The corpus shares no image with any evaluation set, few-shot supports included. Every evaluation set is split by image into a fitting portion supplying few-shot supports and a held-out portion carrying every reported number, as \cref{sec:appendix_impl} specifies.

\paragraph{Feature sources under comparison.}
The sources compared throughout are the coarse map itself, denoted lowres, seven upsamplers of it, our student, and the zoom teacher. The upsamplers are bilinear interpolation and joint bilateral upsampling (JBU)~\citep{kopf2007joint} and five learned ones, FeatUp~\citep{fu2024featup}, NAF~\citep{chambon2026naf}, AnyUp~\citep{wimmer2026anyup}, JAFAR~\citep{couairon2026jafar}, and FeatSharp~\citep{ranzinger2025featsharp}, the last of which also re-encodes a fixed $2\times2$ tiling of the view, each matched to our backbone. Every source but the teacher starts from that coarse map and sees no pixel outside the view, whereas the teacher spends a backbone pass per query and cuts its crop at native resolution, so it is a cost reference rather than a competitor.

\paragraph{Evaluation suite.}
Throughout the paper a readout is a fixed, lightweight protocol mapping frozen patch features to task predictions, so varying only the feature source isolates feature quality. The remote sensing suite covers 21 datasets spanning land cover, buildings, roads, and small objects, the natural-image suite covers PASCAL VOC~\citep{everingham2010pascal}, ADE20K~\citep{zhou2017scene}, and COCO-Stuff~\citep{caesar2018coco}, and the indoor suite uses NYUv2~\citep{silberman2012indoor} with real metric depth, surface normals, and forty-class segmentation. \Cref{tab:datasets} names each with its reference. Query crops have radii in $[0.10,0.25]$ and come from the held-out portion of each dataset. The readouts comprise five few-shot segmentation classifiers at one and five shots, namely prototype matching~\citep{snell2017prototypical}, self-support prototypes~\citep{fan2022self}, FSSDINO~\citep{zakir2026revealing}, INSID3~\citep{cuttano2026insid3}, and FROST~\citep{park2027frost}. They are joined by linear-probe and trained-decoder segmentation, linear and decoder-based depth and surface-normal probing, patch retrieval, unsupervised clustering and segmentation, faithfulness of the class-activation map (CAM), crop classification, temporal label propagation, and semantic correspondence, each named with its reference in \cref{sec:appendix_impl} alongside the seeds and split protocol. Three metrics need a definition. The depth threshold accuracy $\delta_1$ is the fraction of pixels whose predicted depth lies within a factor of 1.25 of the target, and J\&F is the mean of region similarity and contour accuracy. The CAM average gain is the rise in classifier confidence for the predicted class when crop features are pooled with the map as weights rather than uniformly, as a percentage of the headroom to full confidence. Significance uses two-sided Wilcoxon signed-rank tests over datasets.

\paragraph{Protocols.}
Unless a section states otherwise, results follow a crop-grid protocol that extracts features for identical query crops from every source and runs every readout on the cached features with the same code and seeds. Our ports retain every published hyperparameter and differ from the original repositories only as \cref{sec:appendix_impl} lists, and since every source runs under one port those differences cannot bias the comparison between sources. They do put absolute values on a different footing from the numbers published for these classifiers, which predict on a finer full-image grid and threshold at pixel resolution, so every ordering we report is between feature sources rather than between methods. Every dataset contributes two query crops on each of 120 images, half of them fitting whatever a readout needs and half carrying the reported numbers. Scores are computed only on the patches inside the query support, the region our method may modify, so all sources are scored on identical patches, and every few-shot number averages three episode seeds shared across sources.

\section{Results}
\label{sec:results}

\begin{table}[t]
  \centering
  \scriptsize
  \setlength{\tabcolsep}{2.0pt}
  \caption{\textbf{Few-shot and probe segmentation.} Mean \miou{} over the 21 remote sensing datasets, with every readout defined in \cref{sec:setup}. Bold marks the best source excluding the teacher, and the two right columns count the datasets where our student beats the strongest upsampler and the teacher.}
  \label{tab:fewshot}
  \begin{tabular}{@{}lccccccccccccc@{}}
    \toprule
    Readout & Shots & lowres & bilinear & JBU & FeatUp & NAF & AnyUp & JAFAR & FeatSharp & Ours & Teacher & vs.\ upsampler & vs.\ teacher \\
    \midrule
    \multirow{2}{*}{Prototype} & 1 & 0.392 & 0.393 & 0.372 & 0.391 & 0.402 & 0.381 & 0.404 & \textbf{0.411} & 0.404 & 0.438 & 9/21 & 4/21 \\
     & 5 & 0.472 & 0.475 & 0.448 & 0.471 & 0.486 & 0.465 & 0.490 & 0.492 & \textbf{0.502} & 0.539 & 13/21 & 4/21 \\
    \multirow{2}{*}{Self-support} & 1 & 0.382 & 0.375 & 0.356 & 0.376 & 0.383 & 0.358 & 0.389 & 0.399 & \textbf{0.408} & 0.441 & 10/21 & 7/21 \\
     & 5 & 0.453 & 0.451 & 0.431 & 0.445 & 0.460 & 0.435 & 0.467 & 0.467 & \textbf{0.485} & 0.523 & 13/21 & 5/21 \\
    \multirow{2}{*}{FSSDINO} & 1 & 0.388 & 0.396 & 0.371 & 0.391 & 0.403 & 0.382 & 0.402 & \textbf{0.412} & 0.393 & 0.426 & 8/21 & 5/21 \\
     & 5 & 0.462 & 0.471 & 0.440 & 0.467 & 0.480 & 0.460 & 0.483 & 0.486 & \textbf{0.493} & 0.523 & 11/21 & 6/21 \\
    \multirow{2}{*}{INSID3} & 1 & 0.340 & 0.322 & 0.313 & 0.316 & 0.324 & 0.278 & 0.324 & 0.351 & \textbf{0.421} & 0.378 & 18/21 & 14/21 \\
     & 5 & 0.368 & 0.345 & 0.326 & 0.340 & 0.347 & 0.295 & 0.345 & 0.383 & \textbf{0.491} & 0.432 & 21/21 & 13/21 \\
    \multirow{2}{*}{FROST} & 1 & 0.187 & 0.174 & 0.131 & 0.155 & 0.166 & 0.168 & 0.149 & 0.209 & \textbf{0.399} & 0.379 & 21/21 & 13/21 \\
     & 5 & 0.207 & 0.216 & 0.130 & 0.183 & 0.194 & 0.182 & 0.164 & 0.259 & \textbf{0.512} & 0.488 & 21/21 & 13/21 \\
    \midrule
    Linear probe & -- & 0.540 & 0.560 & 0.526 & 0.552 & 0.574 & 0.565 & 0.577 & 0.568 & \textbf{0.583} & 0.605 & 11/21 & 7/21 \\
    \bottomrule
  \end{tabular}
\end{table}

\begin{table}[t]
  \centering
  \scriptsize
  \setlength{\tabcolsep}{2.0pt}
  \caption{\textbf{Regression, retrieval, and unsupervised readouts.} Means over the 21 remote sensing datasets, except CAM and classification, which need a class label per crop and average 19, and temporal propagation, a single time-series benchmark on SpaceNet7. Arrows give the direction of improvement, bold marks the best source excluding the teacher, and \cref{sec:setup} defines the metrics.}
  \label{tab:regression}
  \begin{tabular}{@{}lcccccccccc@{}}
    \toprule
    Evaluation & lowres & bilinear & JBU & FeatUp & NAF & AnyUp & JAFAR & FeatSharp & Ours & Teacher \\
    \midrule
    Depth $\delta_1$ (linear head) $\uparrow$      & 0.292 & 0.297 & 0.286 & 0.297 & 0.297 & 0.290 & 0.292 & 0.298 & \textbf{0.323} & 0.311 \\
    Depth RMSE (linear head) $\downarrow$          & 2.212 & 2.207 & 2.275 & 2.209 & 2.223 & 2.246 & 2.229 & 2.193 & \textbf{2.037} & 2.137 \\
    CAM average gain $\uparrow$                    & 32.7  & 29.5  & 29.1  & 30.0  & 29.5  & 25.7  & 29.8  & 31.6 & \textbf{48.2}  & 32.1 \\
    Crop classification accuracy $\uparrow$        & 0.826 & 0.828 & 0.825 & 0.828 & 0.828 & 0.826 & 0.829 & 0.829 & \textbf{0.841} & 0.824 \\
    \midrule
    Trained decoder \miou{} $\uparrow$             & 0.567 & 0.573 & 0.552 & 0.561 & 0.583 & 0.584 & 0.594 & 0.592 & \textbf{0.601} & 0.613 \\
    Trained decoder depth $\delta_1$ $\uparrow$    & 0.359 & 0.361 & 0.350 & 0.357 & 0.358 & 0.362 & 0.360 & 0.365 & \textbf{0.390} & 0.413 \\
    Retrieval precision at 1 $\uparrow$            & 0.616 & 0.644 & 0.594 & 0.643 & 0.652 & 0.623 & 0.631 & 0.652 & \textbf{0.659} & 0.696 \\
    Clustering normalized mutual information $\uparrow$ & 0.244 & 0.252 & 0.234 & 0.252 & 0.268 & 0.255 & 0.269 & 0.263 & \textbf{0.279} & 0.299 \\
    STEGO unsupervised \miou{} $\uparrow$          & 0.281 & 0.263 & 0.264 & 0.257 & 0.257 & 0.268 & 0.258 & 0.265 & \textbf{0.286} & 0.275 \\
    Deep-spectral \miou{} $\uparrow$               & 0.402 & 0.397 & 0.397 & 0.399 & 0.408 & 0.399 & \textbf{0.413} & \textbf{0.413} & \textbf{0.413} & 0.430 \\
    Temporal propagation J\&F $\uparrow$           & 0.239 & 0.293 & 0.322 & 0.286 & 0.302 & 0.308 & 0.330 & 0.309 & \textbf{0.352} & 0.398 \\
    \bottomrule
  \end{tabular}
\end{table}

\subsection{Main results under frozen readouts}
\label{sec:results_beat}

Two regimes separate cleanly in \cref{tab:fewshot}, and they organize the rest of the paper. Under in-context matching readouts, which compare each query patch directly against support patches, the student is not merely the best non-teacher source on every readout but surpasses the teacher on all four of them, at 0.491 against 0.432 for five-shot INSID3 and 0.399 against 0.379 for one-shot FROST. Its lead over the strongest upsampler on FROST holds at a Wilcoxon $p$ below $10^{-6}$ for both shot counts, and its five-shot INSID3 advantage of 0.059 is significant at $p=0.011$, while the remaining three matching rows are ahead without reaching significance. Under prototype-style and probe readouts, which average support patches into class statistics before classifying, the teacher recovers the lead, although the student is still the best non-teacher source on nine of the eleven rows. Both regimes reappear in \cref{tab:regression}. A shared linear head puts the student ahead of the teacher on depth threshold accuracy on 18 of 21 datasets at $p=1\times10^{-4}$, on the root mean squared error (RMSE) on all 21 at $p<10^{-6}$, and on CAM faithfulness on all 19, while a trained decoder on the same depth task flips the ordering back. Per-dataset tables and the significance analysis are in \cref{sec:appendix_tables,sec:appendix_significance}.

\subsection{Generalization across domains and backbones}
\label{sec:results_domains}

These effects could be artifacts of pseudo-ground-truth targets or of one domain, and three tests rule that out. First, repeating the study on the four benchmarks outside remote sensing returns the pattern of \cref{tab:fewshot,tab:regression}. Our model leads every source under both matching readouts, at 0.402 against the teacher's 0.353 for one-shot FROST and 0.470 against 0.408 for INSID3, and ahead of it on depth and CAM faithfulness, as \cref{tab:crossdomain} reports. The linear probe is the one row where the teacher recovers, as fitted readouts do in remote sensing. The aerial-only variant, for which photographs and indoor scenes are equally out of domain, tracks it closely and leads on depth and CAM.

Second, the advantage survives a switch to measured ground truth, since on the real metric depth of NYUv2 our model raises $\delta_1$ from the teacher's 0.218 to 0.227 and one-shot FROST on its forty measured classes gives 0.324 against 0.309, as \cref{sec:appendix_nyuv2} reports.

Third, the pattern survives a change of backbone. Retraining the same modulator and recipe on frozen DINOv2, Franca, and RADIO ViT-L reproduces both regimes on ten datasets and six readouts, as \cref{sec:appendix_backbones} reports, so the effect follows the modulator, not the checkpoint or objective.

\subsection{Beyond the crop grid}
\label{sec:results_beyond}

The crop grid compares sources on identical queries, so we also test the features where they would be deployed. The reference implementations of FROST and INSID3 run unmodified at their native $1024^2$ resolution with only the encoder replaced, and our model supplies the $64\times64$ grid they expect by tiling the frame with $7\times7$ queries over one $512^2$ encoding, as \cref{sec:appendix_refpipe} details. On the four remote sensing datasets of \cref{tab:refpipe}, our model leads every upsampler on seven of the eight rows and is level with FeatSharp on the eighth, and on four rows it exceeds a native encoding with four times as many patch tokens, by up to 0.080 \miou{} on LandCover.ai.

Three further measurements address what distillation might lose. On MVTec AD, outside both corpus and suite, a nearest-neighbor detector at defect-centered queries separates defective from normal patches better in our features than the teacher's, at patch AUROC 0.936 against 0.915 and on twelve of fifteen categories, so distillation does not erase these deviations (\cref{sec:appendix_mvtec}). Replacing everything outside a query box moves our prediction a median 2.5 to 2.8 times less than the coarse map, while the features at a query retain 97 percent of what the coarse map carries about the surrounding scene against 72 percent for the teacher, which sees only its crop (\cref{sec:appendix_context}). Over all 5{,}826 query crops, none is farther from the teacher under our model than under bilinear sampling or the best upsampler per crop, and our 99th-percentile error lies below the median of bilinear sampling (\cref{sec:appendix_perquery}). FOVI~\citep{blauch2026fovi}, which foveates the input of an adapted encoder, trails our model on every segmentation readout and in depth on five datasets (\cref{sec:appendix_fovi}). A head fitted on our features detects objects smaller than one coarse patch, which have no token of their own, at more than twice the average precision of the best upsampler (\cref{sec:appendix_detection}).

\subsection{Queries chosen by a policy}
\label{sec:results_gaze}

\begin{wraptable}{r}{0.38\textwidth}
  \vspace{-\baselineskip}
  \centering
  \scriptsize
  \setlength{\tabcolsep}{3pt}
  \caption{\textbf{Queries chosen by a policy.} Mean \miou{} over five high-resolution datasets, scored on whole images, over every scored class and over the small-object classes alone.}
  \label{tab:gaze}
  \begin{tabular}{@{}lcccc@{}}
    \toprule
    & \multicolumn{2}{c}{All classes} & \multicolumn{2}{c}{Small objects} \\
    \cmidrule(lr){2-3}\cmidrule(lr){4-5}
    Readout & lowres & Ours & lowres & Ours \\
    \midrule
    INSID3, 1 shot & 0.382 & 0.409 & 0.248 & 0.328 \\
    INSID3, 5 shots & 0.472 & 0.501 & 0.284 & 0.401 \\
    FROST, 1 shot & 0.412 & 0.438 & 0.226 & 0.288 \\
    FROST, 5 shots & 0.508 & 0.546 & 0.313 & 0.417 \\
    \bottomrule
  \end{tabular}
\end{wraptable}
Every query so far has been supplied to the model, so the open question is whether the interface can choose its own from one pass, and under in-context segmentation it can, since the reference images defining a class also rank the coarse map. We score 49 candidate regions by the cosine between their coarse features and a prototype pooled from the reference masks, re-encode the top eight, and leave the map bilinear elsewhere, as \cref{sec:appendix_gaze} details. The readout then runs unmodified over whole images from five datasets whose frames are 1.9 to 5.9 times wider than the view. \Cref{tab:gaze} averages every scored class on the left and, on the right, the classes whose ground-truth components are small, a criterion fixed by annotation. The policy leads the coarse map in every cell, by 0.026 to 0.038 \miou{} over all classes and 0.062 to 0.117 over the small ones, so the gain concentrates where one wide pass loses most. Eight re-encodings cost 11 milliseconds beyond the view and recover 59 to 82 percent of what all 49 buy there, at a sixth of the decoding.

\subsection{Efficiency}
\label{sec:results_eff}

\begin{wraptable}{r}{0.38\textwidth}
  \vspace{-\baselineskip}
  \centering
  \footnotesize
  \setlength{\tabcolsep}{4pt}
    \caption{\textbf{Efficiency.} Milliseconds per point query on an RTX A6000.}
  \label{tab:efficiency}
  \begin{tabular}{@{}lcc@{}}
    \toprule
    Cost (ms) $\downarrow$ & Amortized & Standalone \\
    \midrule
    bilinear & 1.47 & 23.1 \\
    JBU      & 19.6 & 314 \\
    FeatUp   & 16.7 & 267 \\
    NAF      & 31.9 & 511 \\
    AnyUp    & 14.7 & 235 \\
    JAFAR    & 11.3 & 182 \\
    FeatSharp & 8.11 & 130 \\
    Ours     & 2.85 & 24.5 \\
    Teacher  & 16.6 & 16.6 \\
    \bottomrule
  \end{tabular}
\end{wraptable}
\Cref{tab:efficiency} separates two ways of charging for a query. The amortized cost shares one backbone pass across sixteen queries from an image, the standalone cost charges every query a pass of its own, and the teacher has none to share, so the two coincide. Only the student combines accuracy near the teacher's with interpolation-level cost, staying within a factor of two of bilinear sampling, 5.8 times cheaper than the teacher, and 2.8 to 11 times cheaper than the learned upsamplers. On the accuracy-cost frontiers of \cref{fig:pareto}, our model is the only point above the coarse map under in-context matching and lies between bilinear sampling and the teacher under the linear probe. The cumulative cost stays below the teacher from the second query onward, below FeatSharp up to about 78 queries, and below every other full-frame upsampler up to 184, as \cref{sec:appendix_latency} measures. The teacher row batches all sixteen crops in one pass, the choice least favorable to us.

\subsection{Qualitative results}
\label{sec:results_qual}

\begin{figure}[htb]
  \centering
  \includegraphics[width=0.90\linewidth]{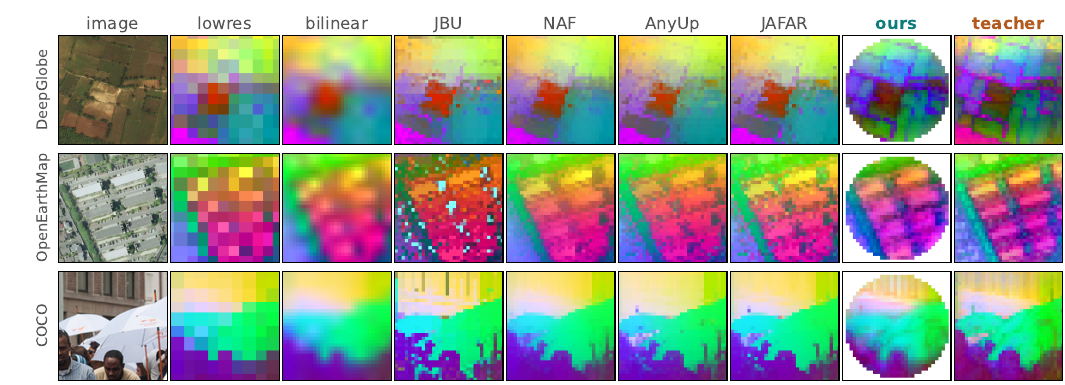}
  \caption{\textbf{Qualitative comparison.} Joint PCA of patch features, one query crop per row, computed over the eight sources shown so colors are comparable within a row. The teacher column is the zoom re-encoding, and our output is masked white outside the query support, which it leaves unchanged.}
  \label{fig:qual}
\end{figure}

\Cref{fig:qual} compares eight feature sources on three query crops, with sixteen further datasets in \cref{sec:appendix_gallery}. Two observations recur. First, no upsampler recovers structure the coarse map has lost, most strikingly where field boundaries and rows of buildings exist only in the two re-encoding columns. Second, the student reproduces the semantic structure of the teacher while its maps are visibly smoother, although smoothness by itself does not account for the advantage that follows. The three crops are overhead farmland, a dense residential block, and a crowd under umbrellas, so the pattern is not particular to one domain, though it is weakest on the photograph, whose structures the wide-field pass already resolves. What separates the two re-encoding columns from the other six is not the quality of the interpolation but the target it was fitted to, as \cref{sec:analysis_upsamplers} argues.

\section{The Averaging Law}
\label{sec:analysis}

\subsection{Canonicalization through distillation}
\label{sec:analysis_canon}

Why should a student trained only to imitate its teacher surpass it? A modulator of fixed capacity fits one smooth function across tens of thousands of images, so rather than render each crop on its own terms it regresses the targets of similar inputs together, shrinking whatever varies idiosyncratically between them. The output is a canonicalized re-encoding, a variance-reduced version rather than a degraded copy, and the shrunk part behaves as noise for a readout that compares patches across images. The averaging therefore runs over neighborhoods of the input space rather than over repeated draws of one input, a reading \cref{sec:method_setting} rules out by measuring how nearly the student's own pixels fix it, and \cref{sec:appendix_law,sec:appendix_controls} formalize the account, test it directly, and separate it from the competing ones. Two controls there cut against the obvious reading, since ensembling the teacher over photometric and sub-patch perturbations moves no readout past 0.002 \miou{}, against the 0.020 to 0.059 the student gains, and the margin is largest where crops carry identical pixels.

The account separates what is proved from what is measured. With the residual $\eta=\Tz-\Zs$, an identity rather than an assumption, \cref{prop:reversal} proves three directions for readouts that decide in a whitened metric. Matching against supports from other images favors the student when $\eta$ widens each within-class distance more than any between-class one, averaging $n$ patches per class shrinks the label-free part of $\eta$ as $n^{-1/2}$ and favors the teacher when the class means of $\eta$ widen the gaps between classes, and matching within one scene reverses the first. Their averages are measured rather than assumed. In the matching readouts' metric, the student separates classes better across images on 17 of 21 datasets at $p=0.0009$, pairs within one image shift the comparison toward the teacher on all 21 at $p=10^{-6}$, $\eta$ carries a label component at forty times chance, and the cross-image difference tracks each dataset's matching margin at Pearson 0.47 (\cref{tab:residual}).

\subsection{Averaging capacity of the readout}
\label{sec:analysis_law}

\begin{wrapfigure}{R}{0.42\textwidth}
  \vspace{-\intextsep}
  \centering
  \includegraphics[width=0.40\textwidth]{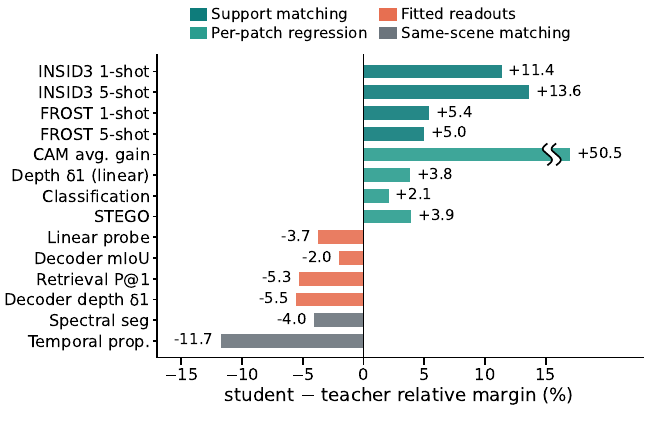}
  \caption{\textbf{Averaging law.} Relative margin of the student over the teacher for each readout of \cref{tab:fewshot,tab:regression}, ordered by the internal averaging it performs. \Cref{tab:significance} tests every difference but temporal propagation. The CAM bar is truncated at the glyph, its printed value exact.}
  \label{fig:law}
\end{wrapfigure}
Variance reduction trades a small bias for a large decrease in variance, and whether that pays off is decided downstream, so we group readouts by the internal averaging they perform. Matching readouts such as FROST and INSID3 whiten features and compare individual patches against support patches by winner-take-all voting, so the shrunk part propagates into decisions and the student's variance reduction is worth most, between $+5.0$ and $+13.6$ percent in \cref{fig:law}. Per-patch regression with a shared head, as in linear depth probing and CAM, passes that component through in the same way. Fitted readouts average over patches when they estimate class statistics or fit weights, as prototype classifiers, linear probes, retrieval over pooled statistics, and above all a trained decoder do, and that pooling shrinks the component without the student's help, so the teacher's extra information wins, by 2.0 to 5.3 percent for the probe, decoder, and retrieval and up to 7.7 percent for prototype-style classifiers. The linear probe and linear depth head have identical capacity yet land on opposite sides, which the law explains at the output rather than during fitting, since the shrunk part enters a regression estimate linearly whereas a classification argmax absorbs perturbations below its decision margin. Depth isolates this, since the same features and targets flip from $+3.8$ percent under a linear head to $-5.5$ percent under a trained decoder in \cref{fig:law}, so only the readout's capacity changes.

\subsection{Upsampling versus re-encoding}
\label{sec:analysis_upsamplers}

Among the upsamplers of \cref{tab:fewshot,tab:regression} that resample the single encoding, the best improves on the plain coarse map by at most 0.037 \miou{} on any segmentation readout and falls below it on three of the four in-context matching readouts, by 0.013 to 0.021. FeatSharp, the one upsampler that re-encodes part of the image, improves on it under all four, by 0.011 to 0.052, yet inside the query supports it stays nearly as far from a re-encoding of the queried region as bilinear sampling, at patch cosine 0.659 against 0.647, because its tiles are fixed in advance. The student adds 0.180 over each dataset's strongest upsampler on FROST at one shot and 0.246 at five. Every source here reads the same coarse map and the same global view, ours included, since it too remaps that map rather than rebuilding features from pixels, so what separates them is how the prediction is rendered and what it is fitted to, and \cref{sec:appendix_target} varies only the target. Fitted to the encoding of the whole image at the query magnification, the kind of target upsamplers regress, our decoder already reaches 0.458 \miou{} under five-shot FROST, so per-query rendering carries most of that margin, yet it stays barely above bilinear sampling in patch cosine to the zoom teacher, at 0.643. Fitted to a target narrowed to the query, where \cref{sec:method_setting} locates almost the whole distance between the coarse map and a re-encoding, it reaches 0.813 and passes the teacher under INSID3 and in depth. Consistent with this, our gain over the interpolation baselines tracks task headroom at Pearson correlation 0.82, measured between the teacher-minus-bilinear gap of a dataset and the student-minus-bilinear gain on it over the ten few-shot rows of \cref{tab:fewshot} and the 21 datasets, with per-readout correlations from 0.67 to 0.90, so coarse land-cover tasks saturate while buildings, roads, vehicles, and small objects benefit most. The same relation holds on photographs at Pearson correlation 0.78 over 33 dataset-by-readout pairs, where a teacher that fails to beat interpolation leaves no gap to recover while our distance to the teacher barely moves between domains, as \cref{sec:appendix_natural} details. That several upsamplers fall below the coarse map is not an artifact of our ports, and the ordering persists where every learned upsampler runs its authors' released checkpoint, as \cref{sec:appendix_upsamplers,sec:appendix_dinov2b} show.

\subsection{The same-scene exception}
\label{sec:analysis_exception}

If the student wins by shrinking what a re-encoding does not share with nearby inputs, it must lose wherever that component carries the signal, which is the sharpest bound on where these features belong. Canonicalization moves every patch toward what its neighbors in the input space have in common, whereas a match confined to one scene turns on the opposite quantity, on what makes these patches unlike one another rather than unlike the patches of other scenes. Temporal label propagation matches patches across frames of one scene, where the teacher leads by a wide margin, 0.398 against 0.352 J\&F on SpaceNet7 and 0.688 against 0.568 on DAVIS. On DAVIS it also falls furthest behind the strongest upsamplers, NAF at 0.603 and JAFAR at 0.594, though it stays above bilinear at 0.558. Deep-spectral segmentation, which partitions one crop by its internal affinity structure, shows the same reversed sign, and single-vector correspondence on SPair-71k, which averages on neither side of the match, leaves plain bilinear features the strongest source apart from the teacher, as \cref{sec:appendix_spair} details. These reversals are predictions of the law rather than exceptions, and whether the match crosses scenes fixes the regime in advance.

\section{Conclusion}
\label{sec:conclusion}

We have given a frozen vision foundation model a fovea. FoRE keeps the coarse map as periphery and, for any queried location, predicts the features of a native-resolution re-encoding from that map and the queried box of the same view, self-supervised and structurally local. Across 25 datasets and more than fifteen readouts its features lead every upsampling alternative on matched inputs under in-context matching, and on per-patch readouts surpass even the re-encoding they imitate, which our averaging law explains. One global encoding becomes an interactive stream of high-acuity glances at 2.8 milliseconds each, a step toward active perception on frozen foundation models.

\paragraph{Limitations and outlook.}
Four limits bound the claims. The teacher's pixel advantage measured in \cref{sec:method_setting} persists at the largest magnifications wherever fine detail cannot be inferred from context, as on iSAID small objects. The trained range covers magnifications of 1.7 to 4.3, so a task demanding more must train wider or reapply the model to its own output, which \cref{sec:appendix_recursive} shows stays self-consistent for a second step, though only qualitatively. Inside published pipelines we cover a whole frame by tiling it with queries, which is not the use the interface is built for, and pipelines that place their own queries remain to be built. On real NYUv2 surface normals every source lies within two degrees of mean angular error of every other, so we base no claim on them, as \cref{sec:appendix_nyuv2} records. Richer policies than the one \cref{sec:results_gaze} deploys are the natural continuation.

\clearpage
\subsection*{AI use statement}

Generative AI tools were used to assist with drafting and revising the manuscript. Specifically, they were used to improve the clarity, structure, and presentation of the text during the writing and editing process. The author reviewed and verified all AI-assisted content and takes full responsibility for the final manuscript.

\subsection*{Reproducibility Statement}

Everything needed to reproduce the results is specified in the paper. \Cref{sec:method} defines the geometry, the architecture, and the training objective, \cref{sec:setup} names the backbone, the view resolution, the training corpus, and the feature sources under comparison, and \cref{sec:appendix_impl} lists the optimizer settings, the layer widths, the query-sampling ranges, the caching and split protocol, and the exact respects in which our ports of the published readouts differ from the original repositories. The per-dataset numbers behind every averaged row of the main text are tabulated in \cref{sec:appendix_tables,sec:appendix_natural}. Training reads unlabeled images only and never updates the backbone, so a single frozen public checkpoint together with the listed hyperparameters determines the model. Code and trained modulator checkpoints are available at \url{https://github.com/jhpark-ai/FoRE}.

\bibliographystyle{iclr2027_conference}
\bibliography{main,extra}

\clearpage
\appendix
\renewcommand{\arraystretch}{0.95}

\section{Related Work}
\label{sec:related}

\paragraph{Frozen foundation features for dense prediction.}
Self-supervised transformers such as DINO~\citep{caron2021emerging}, DINOv2~\citep{oquab2023dinov2}, and DINOv3~\citep{simeoni2025dinov3} support segmentation, depth, and correspondence without fine-tuning~\citep{amir2021deep, balazevic2023towards}, read out by lightweight protocols such as linear probes, prototype classifiers~\citep{snell2017prototypical}, self-support matching~\citep{fan2022self}, in-context nearest neighbors~\citep{liu2023matcher}, and unsupervised correspondence distillation~\citep{hamilton2022unsupervised, melas2022deep}. Such features carry per-image artifacts, which registers~\citep{darcet2024vision} and test-time artifact decomposition~\citep{yang2024denoising} remove within a single encoding, whereas the variance reduction we analyze in \cref{sec:analysis} arises across an entire corpus and is therefore of a different kind. Lightweight specialization updates about two percent of the parameters of DINOv3 to adapt it to remote sensing~\citep{park2026specialize}, whereas we leave the backbone unchanged.

\paragraph{Feature upsampling.}
Joint bilateral upsampling~\citep{kopf2007joint} sharpens a coarse feature map using the image as guidance, and FeatUp~\citep{fu2024featup} popularized learned, backbone-aware upsampling, followed by AnyUp~\citep{wimmer2026anyup}, JAFAR~\citep{couairon2026jafar}, neighborhood attention filtering~\citep{chambon2026naf}, and LoftUp~\citep{huang2025loftup}, which cross-attends from Fourier features of the guidance image to the coarse tokens at any output resolution. FeatSharp~\citep{ranzinger2025featsharp} goes furthest toward re-encoding, since it passes a fixed tiling of the image through the backbone at inference and fuses the tile encodings into its upsampled map, at the cost of a backbone pass per tile.

\paragraph{What supervises an upsampler.}
These methods differ in how they refine the coarse map and, more consequentially here, in what supervises them. JAFAR, AnyUp, and neighborhood attention filtering regress the features the backbone produces when the same image is encoded at a higher input resolution, so their target samples a fixed field of view more finely. FeatUp instead constrains its prediction so that downsampling it reproduces the low-resolution features of several jittered views, some of which are zoomed, so a narrowed field of view does reach its objective, although only through a downsampling operator and never on the grid the prediction is made on. LoftUp adds to that reconstruction term an agreement between a region of its prediction and the backbone's encoding of the corresponding crop of a higher-resolution copy of the image, although that crop constrains one map serving the whole view at a resolution fixed in advance rather than the encoding of a queried region on the grid of that region alone. Since \cref{sec:method_setting} measures that almost the entire distance between the coarse map and a re-encoding comes from narrowing the field of view rather than from added pixels, the difference between these targets is where the gap lives, and our modulator consumes the identical coarse map and view while being fitted to the target that carries it. FeatSharp keeps the multi-view reconstruction objective of FeatUp and receives its tile encodings as inputs, so its prediction draws on re-encoded content while being fitted to the same kind of target, which is why it improves on the coarse map under in-context matching without approaching a re-encoding of the queried region, as \cref{sec:analysis_upsamplers} reports. A more invasive remedy retrains the encoder itself for flexible patch sizes or native resolutions~\citep{beyer2023flexivit, dehghani2023patch}, which presupposes pretraining rather than a frozen checkpoint and still scales with image area.

\paragraph{Foveated and active vision.}
Concentrating resolution where it is needed has a long history in active perception~\citep{bajcsy1988active}, and glimpse-based networks~\citep{mnih2014recurrent, jaderberg2015spatial} learn where to crop or warp the input of a small task network trained end to end. Fusing a high-resolution crop with a low-resolution context view is established practice in task-trained dense prediction~\citep{hoyer2022hrda}, and query-conditioned computation is central to promptable segmentation~\citep{kirillov2023segment}. FOVI~\citep{blauch2026fovi} brings a retina-like sampling layout to deep vision models by resampling a variable-resolution sensor array onto a uniform cortical grid and adapting the backbone to it, so it changes what the encoder sees, whereas we leave both the input and the encoder untouched and predict how the frozen features of a queried region change under a closer look, which keeps every existing readout applicable, and a learned fixation policy of its kind could supply our queries. Our setting differs from all of these in that the high-acuity pathway is retrofitted onto a frozen encoder in feature space, with the coarse map serving as peripheral percept and the foveal features supervised by the backbone's own re-encoding instead of by a task loss.

\paragraph{Regions in multimodal models.}
Multimodal language models face the same choice between context and acuity at the level of regions. Grasp Any Region~\citep{wang2026grasp} extracts region features from the global feature map by RoI-Align so that a region keeps its context, which is the operation our bilinear baseline performs, and Zooming without Zooming~\citep{wei2026zooming} zooms into micro-crops only while generating training data and distills the answers into a model that reads the full image in one pass. That second work shares our premise that the benefit of zooming can be distilled, and it distills answers into a trained language model, whereas we distill feature maps for a frozen vision encoder and keep the region addressable by a query at inference.

\paragraph{Knowledge distillation and students that surpass teachers.}
Distilled students occasionally outperform their teachers in classification, an effect commonly attributed to soft targets~\citep{hinton2015distilling, furlanello2018born}, although a controlled study of it finds that a student rarely reproduces the predictive distribution of its teacher even where it scores above it~\citep{stanton2021does}, and a student distilled from several heterogeneous foundation teachers can exceed all of them on dense benchmarks~\citep{ranzinger2024radio}. In our case the single teacher is the student's own frozen backbone applied to a different crop, the target is a feature map rather than a label distribution, and the gain materializes only under specific readouts, a dependence that places the cause in the features rather than in the optimization and connects it to variance reduction under averaging~\citep{breiman1996bagging}.

\section{Implementation Details}
\label{sec:appendix_impl}

\paragraph{Architecture.}
The context encoder consists of three depthwise-separable convolutional blocks of width 256 operating on the $32\times32$ frozen feature grid. The point-query encoder concatenates a rasterized support mask, Fourier features of the center and radius with eight frequencies, and the log radius into a 64-dimensional embedding. Spatial feature-wise linear modulation is zero-initialized so that the network is exactly the identity at initialization, which makes the cosine to the teacher start exactly at the bilinear baseline. The coordinate-conditioned fine decoder gathers a $3\times3$ token neighborhood around each target coordinate, concatenates a convolutional encoding of the cropped global view at $256^2$ with 96 channels, and applies a four-layer multilayer perceptron of width 1024 per rendered patch. The full modulator has 9{,}207{,}393 trainable parameters.

\paragraph{Training.}
Training uses AdamW with learning rate $10^{-4}$, weight decay 0.05, a linear warmup of 1{,}000 steps, 24{,}000 steps in total, batch size 8 per GPU on two GPUs, and two queries per image drawn with a minimum separation margin. Radii are sampled log-uniformly from $[0.10,0.25]$, the crop context margin is $\beta=0.15$, and the hard-support multiplier is $\kappa=1.10$. Both views receive photometric augmentation. The backbone is asserted frozen after the first backward pass, and startup validation enforces that view sizes are exact multiples of the patch size and that $\kappa\le 1+\beta$, so that every location the model can modulate is under teacher supervision.

\paragraph{FeatSharp.}
FeatSharp is trained with its authors' implementation and default hyperparameters in its $2\times$ configuration on DINOv3 ViT-L/16 at the $512^2$ view, for 6{,}000 steps, twice its default schedule, on the training corpus of \cref{sec:setup}. At inference it receives the same $512^2$ view as every other upsampler and returns its prediction in the raw feature space of the backbone.

\paragraph{Evaluation crops.}
Evaluation crops use radii in $[0.10,0.25]$ with fixed seeds shared across all feature sources, and every dataset contributes two crops per image. Every few-shot result averages three episode seeds, each of which redraws the support and query assignment, and the seeds are shared across feature sources so that all sources see identical episodes. Cached features are stored in half precision. For every readout and every feature source, scores are computed only on patches inside the query support, which is the region our method is allowed to modify, so that all sources are scored on identical patches.

\paragraph{Separation of training and evaluation data.}
Crops are split by image parity into a fitting half and a held-out evaluation half, so that the two crops of one image always fall on the same side and no image is shared between the halves. This split sits inside a separation that already holds at the level of images, since the training corpus of \cref{sec:setup} shares no image with any of the 25 evaluation sets. None of the 15{,}000 images the modulator is distilled on therefore appears in either half of any evaluation set, and no support crop of any few-shot episode comes from an image the modulator was trained on.

\paragraph{Fitting the readouts.}
Every fitted readout, meaning the linear probe, the trained decoder, the depth heads, the normal head, and the CAM classifier, is trained on the fitting half and evaluated on the held-out half. Few-shot episodes draw their support crops from the fitting half and score on query crops from the held-out half, use at most forty query crops per class, and are repeated over the three seeds described above. Depth probing follows the JAFAR protocol with a linear 256-bin head whose prediction is the expectation of the bin centers under its normalized weights, so the readout is a regression, trained for 20 epochs under a scale-invariant logarithmic loss plus a gradient term, using Depth-Anything-V2-Small~\citep{yang2024depth} predictions as targets on datasets without depth annotation and real metric depth on NYUv2. The trained segmentation decoder is a UPerNet-style pyramid decoder~\citep{xiao2018unified} trained identically for every source. The remaining readouts of \cref{sec:setup} are STEGO-style~\citep{hamilton2022unsupervised} and deep-spectral~\citep{melas2022deep} unsupervised segmentation, temporal label propagation on SpaceNet7 time series and on DAVIS~\citep{pont2017davis}, and semantic correspondence on SPair-71k~\citep{min2019spair}.

\paragraph{Crop-grid ports.}
The crop-grid readouts follow the reference implementations at their published hyperparameters, and one difference is common to all of them. The five few-shot classifiers, FROST and INSID3 included, run on the $32\times32$ crop grid and are scored by patch-level intersection over union, whereas their references predict on a finer full-image grid, $64\times64$ for FROST, and threshold at pixel resolution, so absolute crop-grid numbers are not comparable to published full-image numbers. Reference defaults are otherwise kept throughout, including the whitened features that FROST compares without renormalizing them and the single nearest neighbor per view that INSID3 votes with, and the one further deviation is that our FROST port omits the flip-augmented support anchors. CAM and crop classification need a class label per crop and therefore drop SpaceNet7 and Massachusetts Roads, whose thin roads and buildings never form the majority label of a crop.

\paragraph{Canonical resolution versus the view.}
Fourteen of the 25 evaluation sets have canonical images that are typically wider than the $512^2$ view, by median factors between 1.3 and 13, so on them the zoom teacher resolves pixel detail the view has discarded. On the remaining eleven, which include every natural and indoor benchmark, the canonical image is at or below the view resolution and the two crops of \cref{sec:method_setting} carry the same pixels. The teacher's distance to the interpolated coarse map is nonetheless the same in both regimes, at patch cosine 0.63 on LandCover.ai and 0.67 on WHU, whose canonical images are 512 pixels wide, against 0.67 on iSAID, whose canonical images are 3.4 times wider than the view. This is the evidence behind the statement in \cref{sec:method_setting} that what separates the teacher from the coarse map is not primarily pixels.

\section{Evaluation Datasets}
\label{sec:appendix_datasets}

\Cref{tab:datasets} names the 25 datasets of the evaluation suite in the order the per-dataset tables of \cref{sec:appendix_tables} use, together with what each of them labels. Three further benchmarks lie outside that suite, DAVIS~\citep{pont2017davis} for temporal label propagation on video and SPair-71k~\citep{min2019spair} for semantic correspondence, which are scored per sequence or per image pair rather than per query crop, and MVTec AD~\citep{bergmann2019mvtec} for industrial anomaly detection, a domain the suite does not cover. Their numbers appear in \cref{sec:analysis_exception}, \cref{tab:spair}, and \cref{sec:appendix_mvtec} respectively. Where the per-dataset tables shorten a name, this table gives it in full, so WBS is the Water Bodies dataset, DLRSD is the Dense Labeling Remote Sensing Dataset, and Mass. is Massachusetts.

\begin{table}[htbp]
  \centering
  \footnotesize
  \setlength{\tabcolsep}{5pt}
  \caption{\textbf{The evaluation suite.} The 21 remote sensing datasets, the three photographic ones, and the indoor one, in the order used throughout the appendix. Query crops are drawn from the held-out portion of each of them, as \cref{sec:appendix_impl} describes.}
  \label{tab:datasets}
  \begin{tabular}{@{}ll@{}}
    \toprule
    Dataset & Labels \\
    \midrule
    LoveDA~\citep{wang2021loveda} & urban and rural land cover \\
    ISPRS Potsdam~\citep{rottensteiner2012isprs} & very high resolution urban classes \\
    ISPRS Vaihingen~\citep{rottensteiner2012isprs} & the same classes over a smaller town \\
    iSAID~\citep{zamir2019isaid} & small object categories in satellite images \\
    DeepGlobe~\citep{demir2018deepglobe} & rural land cover \\
    LandCover.ai~\citep{boguszewski2021landcover} & buildings, woodland, water, and roads \\
    FloodNet~\citep{rahnemoonfar2021floodnet} & flooded and intact structures after a hurricane \\
    UAVid~\citep{lyu2020uavid} & oblique urban drone video \\
    UDD5~\citep{chen2018large} & the five-class split of the Urban Drone Dataset \\
    DLRSD~\citep{shao2018performance} & dense labels over the {UC} Merced scenes \\
    WBS~\citep{escobar2021waterbodies} & water bodies in Sentinel-2 scenes \\
    OpenEarthMap~\citep{xia2023openearthmap} & global land cover at sub-meter resolution \\
    DFC2020~\citep{robinson2021global} & coarse global land cover from Sentinel imagery \\
    Five-Billion-Pixels~\citep{tong2023enabling} & Gaofen-2 land cover in twenty-four categories \\
    SpaceNet1~\citep{van2018spacenet} & building footprints over Rio de Janeiro \\
    SpaceNet2~\citep{van2018spacenet} & building footprints over four further cities \\
    SpaceNet7~\citep{van2021multi} & monthly building footprints, also our time series \\
    WHU Building~\citep{ji2018fully} & building footprints in aerial imagery \\
    Mass. Buildings~\citep{mnih2013machine} & building footprints over Massachusetts \\
    Mass. Roads~\citep{mnih2013machine} & road centerlines over Massachusetts \\
    xView2~\citep{gupta2019creating} & building footprints and damage grades \\
    \midrule
    PASCAL VOC~\citep{everingham2010pascal} & objects in photographs \\
    ADE20K~\citep{zhou2017scene} & scene parsing in photographs \\
    COCO-Stuff~\citep{caesar2018coco} & things and stuff in photographs \\
    NYUv2~\citep{silberman2012indoor} & indoor depth, normals, and forty classes \\
    \bottomrule
  \end{tabular}
\end{table}

\section{Assets and Licenses}
\label{sec:appendix_assets}

All datasets are public research benchmarks used under their respective licenses, MVTec AD among them under its non-commercial research license, and the backbone checkpoints are the official public releases. Learned-upsampler baselines use the authors' public implementations, FeatSharp under the NVIDIA source code license, and the FOVI comparison uses the checkpoint its authors release.

\section{Backbone Generality}
\label{sec:appendix_backbones}

The method is defined for any frozen vision transformer, so we repeat the study on three further backbones, DINOv2 ViT-L/14, Franca ViT-L/14, and RADIO ViT-L/16. Each is frozen and each carries a modulator of its own, retrained from scratch because a modulator is tied to the feature space it was distilled in, and every other element of the recipe is the one \cref{sec:setup} describes. The view is $448^2$ for the two backbones with a patch size of 14 and $512^2$ for the one with a patch size of 16, so that all three decode the same $32\times32$ grid and carry the same 9.2M modulator parameters. Every upsampler is likewise matched to the backbone it is evaluated on. The sweep covers ten datasets, eight overhead benchmarks, namely LoveDA, Potsdam, SpaceNet2, iSAID, UAVid, WHU Building, Vaihingen, and DFC2020, together with the two photographic benchmarks PASCAL VOC and ADE20K. Vaihingen and DFC2020 were added after the sweep had already run on the other eight, and including them costs us a row rather than buying one, since it turns a five-shot FROST advantage on RADIO into the tie reported below.

\Cref{tab:backbones} reports every readout, and the two regimes of \cref{sec:analysis_law} separate on each backbone as they do on DINOv3. Under in-context matching our model is the best source apart from the teacher on eleven of the twelve rows and ahead of its own teacher on eight of them, one-shot INSID3 on DINOv2 being the row an upsampler wins. One-shot FROST is the readout on which the teacher keeps a lead on all three backbones, and five-shot FROST on RADIO ends level with it at 0.495 against 0.495. Per-patch depth puts it first among the deployable sources and above its own teacher on all three. The linear probe fits weights of its own, so the teacher recovers there exactly as it does throughout the study, and since a probe is also the setting the learned upsamplers are ordinarily tuned for, NAF leads that row on every backbone while our model stays close to its own teacher.

\begin{table}[htbp]
  \centering
  \footnotesize
  \setlength{\tabcolsep}{4pt}
  \caption{\textbf{Backbone generality.} Every readout of the study that is defined per dataset, averaged over the ten datasets of this sweep, for three frozen backbones that each carry a modulator of their own trained under the identical recipe. Every upsampler is matched to the backbone it is evaluated on, higher is better throughout, and bold marks the best source excluding the teacher.}
  \label{tab:backbones}
  \begin{tabular}{@{}lcccccccc@{}}
    \toprule
    Evaluation & lowres & bilinear & JBU & FeatUp & NAF & AnyUp & Ours & Teacher \\
    \midrule
    \multicolumn{9}{@{}l}{DINOv2 ViT-L/14} \\
    INSID3, 1 shot \miou{} & 0.265 & 0.340 & 0.329 & 0.343 & \textbf{0.375} & 0.307 & 0.360 & 0.258 \\
    INSID3, 5 shots \miou{} & 0.268 & 0.367 & 0.360 & 0.364 & 0.405 & 0.337 & \textbf{0.426} & 0.278 \\
    FROST, 1 shot \miou{} & 0.256 & 0.269 & 0.221 & 0.261 & 0.261 & 0.208 & \textbf{0.384} & 0.388 \\
    FROST, 5 shots \miou{} & 0.255 & 0.323 & 0.209 & 0.303 & 0.309 & 0.230 & \textbf{0.497} & 0.494 \\
    Linear probe \miou{} & 0.443 & 0.478 & 0.456 & 0.473 & \textbf{0.514} & 0.504 & 0.486 & 0.487 \\
    Depth $\delta_1$ (linear) & 0.262 & 0.269 & 0.260 & 0.269 & 0.272 & 0.268 & \textbf{0.287} & 0.271 \\
    \midrule
    \multicolumn{9}{@{}l}{Franca ViT-L/14} \\
    INSID3, 1 shot \miou{} & 0.327 & 0.308 & 0.294 & 0.302 & 0.310 & 0.282 & \textbf{0.393} & 0.362 \\
    INSID3, 5 shots \miou{} & 0.349 & 0.336 & 0.311 & 0.329 & 0.329 & 0.309 & \textbf{0.435} & 0.420 \\
    FROST, 1 shot \miou{} & 0.227 & 0.220 & 0.188 & 0.206 & 0.225 & 0.198 & \textbf{0.355} & 0.378 \\
    FROST, 5 shots \miou{} & 0.256 & 0.286 & 0.191 & 0.274 & 0.270 & 0.186 & \textbf{0.486} & 0.471 \\
    Linear probe \miou{} & 0.450 & 0.481 & 0.458 & 0.482 & \textbf{0.510} & 0.508 & 0.490 & 0.492 \\
    Depth $\delta_1$ (linear) & 0.259 & 0.268 & 0.260 & 0.267 & 0.271 & 0.266 & \textbf{0.286} & 0.270 \\
    \midrule
    \multicolumn{9}{@{}l}{RADIO ViT-L/16} \\
    INSID3, 1 shot \miou{} & 0.329 & 0.354 & 0.337 & 0.360 & 0.363 & 0.309 & \textbf{0.432} & 0.375 \\
    INSID3, 5 shots \miou{} & 0.356 & 0.389 & 0.361 & 0.394 & 0.381 & 0.320 & \textbf{0.504} & 0.408 \\
    FROST, 1 shot \miou{} & 0.233 & 0.235 & 0.190 & 0.219 & 0.219 & 0.188 & \textbf{0.375} & 0.391 \\
    FROST, 5 shots \miou{} & 0.257 & 0.285 & 0.170 & 0.281 & 0.246 & 0.197 & \textbf{0.495} & 0.495 \\
    Linear probe \miou{} & 0.479 & 0.508 & 0.475 & 0.499 & \textbf{0.530} & 0.515 & 0.511 & 0.516 \\
    Depth $\delta_1$ (linear) & 0.265 & 0.271 & 0.261 & 0.270 & 0.272 & 0.268 & \textbf{0.285} & 0.275 \\
    \bottomrule
  \end{tabular}
\end{table}

\section{Comparison on DINOv2 ViT-B/14}
\label{sec:appendix_dinov2b}

\Cref{tab:released} repeats the readouts of \cref{tab:backbones} on a fourth frozen backbone, DINOv2 ViT-B/14, on which every learned upsampler runs a checkpoint released by its own authors. NAF and AnyUp are backbone agnostic and run the single checkpoint each of them publishes, while JAFAR and LoftUp~\citep{huang2025loftup} each publish one for this backbone. The learned upsamplers of this table are exactly the four whose released weights cover this backbone. The modulator follows the recipe of \cref{sec:appendix_backbones}, the query crops are the ones that sweep uses, and the readouts are unchanged, so the table is read exactly as \cref{tab:backbones} is.

The ordering matches the rest of the study. LoftUp is the strongest of the upsamplers under in-context matching, and our model is ahead of every upsampler on five of the six rows, by 0.156 \miou{} at one-shot FROST and 0.219 at five shots, and the exception is the linear probe, where NAF leads at 0.512 against our 0.492, which is the fitted readout the learned upsamplers are ordinarily tuned for. Our model is above its own teacher on all six rows, including per-patch depth at 0.290 against 0.271 and the linear probe, which is the one place this backbone departs from the pattern, since a fitted readout returns the lead to the teacher on every other backbone we ran. The teacher meanwhile falls below interpolation under INSID3, at 0.285 and 0.326 against 0.326 and 0.362, which is the inversion the DINOv2 rows of \cref{tab:backbones} also show.

\begin{table}[htbp]
  \centering
  \footnotesize
  \setlength{\tabcolsep}{4pt}
  \caption{\textbf{DINOv2 ViT-B/14.} A fourth frozen backbone, on which every learned upsampler runs a checkpoint released by its own authors, since NAF and AnyUp are backbone agnostic and JAFAR and LoftUp each publish one for this backbone. The modulator follows the recipe of \cref{sec:appendix_backbones} and every entry is a mean over the same ten datasets. Higher is better throughout and bold marks the best source excluding the teacher.}
  \label{tab:released}
  \begin{tabular}{@{}lccccccccc@{}}
    \toprule
    Evaluation & lowres & bilinear & JBU & NAF & AnyUp & JAFAR & LoftUp & Ours & Teacher \\
    \midrule
    INSID3, 1 shot \miou{} & 0.296 & 0.326 & 0.317 & 0.347 & 0.293 & 0.308 & 0.372 & \textbf{0.379} & 0.285 \\
    INSID3, 5 shots \miou{} & 0.303 & 0.362 & 0.355 & 0.379 & 0.322 & 0.328 & 0.418 & \textbf{0.441} & 0.326 \\
    FROST, 1 shot \miou{} & 0.247 & 0.232 & 0.205 & 0.224 & 0.206 & 0.179 & 0.249 & \textbf{0.405} & 0.388 \\
    FROST, 5 shots \miou{} & 0.243 & 0.286 & 0.197 & 0.279 & 0.231 & 0.184 & 0.271 & \textbf{0.505} & 0.485 \\
    Linear probe \miou{} & 0.444 & 0.478 & 0.467 & \textbf{0.512} & 0.511 & 0.490 & 0.445 & 0.492 & 0.486 \\
    Depth $\delta_1$ (linear) & 0.261 & 0.267 & 0.259 & 0.269 & 0.265 & 0.262 & 0.264 & \textbf{0.290} & 0.271 \\
    \bottomrule
  \end{tabular}
\end{table}

\section{Latency Against the Number of Queries}
\label{sec:appendix_latency}

\begin{figure}[htbp]
  \centering
  \includegraphics[width=0.66\linewidth]{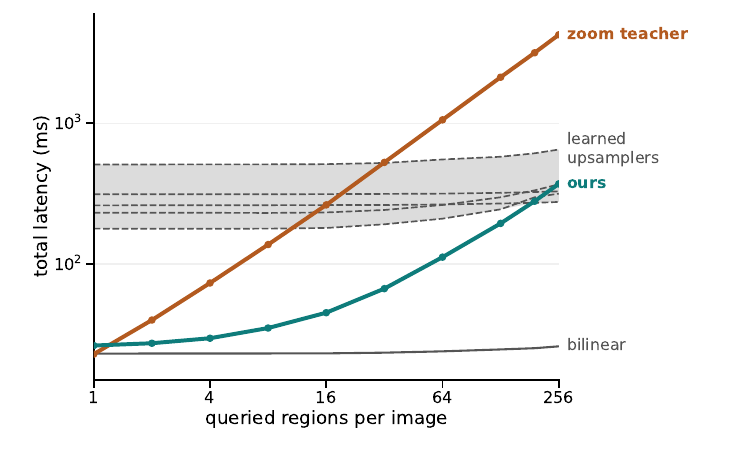}
  \caption{\textbf{Latency against the number of queried regions.} Measured time to serve a growing number of point queries on one image on an RTX A6000. The teacher re-encodes once per query in batches of at most sixteen crops, our model encodes the view once and decodes each query from it, and each learned upsampler encodes the view once, upsamples the whole frame once, and then only gathers from the result, which is what puts the five of them in the band. Every source is timed in a process of its own so that no other model is resident on the device and each point is the mean of two repetitions that agree to within 3 percent.}
  \label{fig:latency}
\end{figure}

\Cref{fig:latency} measures the cost of one image as a function of how many of its regions are queried, and three regimes appear. The teacher spends a backbone pass per query, 16.6 milliseconds once its batches are full, and so has the steepest curve. Our model spends 23.0 milliseconds encoding the view and 1.35 per query after it. The learned upsamplers spend that same pass plus one over the whole frame and then serve every query for the price of a gather, which places them on a nearly flat line at a high offset. Our curve is below the teacher from the second query onward and below every full-frame upsampler in the figure up to 184 queries. FeatSharp, which re-encodes four tiles on top of its own pass over the view, costs 130 milliseconds per image whatever the number of queries, as \cref{tab:efficiency} lists, so our curve stays below it up to about 78 queries. In the regime the interface is built for, a bounded number of glances at a wide field, foveation is the cheapest route to re-encoded features. At a single query the teacher is the cheaper of the two, at 23.0 milliseconds against 26.4, because one re-encoding costs about what encoding the view costs and only our model also returns the periphery. The standalone column of \cref{tab:efficiency} charges a query the view pass plus the per-query cost measured inside a full batch of sixteen, which is why it reads 24.5 milliseconds where a query timed alone here costs 26.4. Past 184 queries the whole frame is being asked for and one dense pass is the better arrangement.

\begin{figure}[htbp]
  \centering
  \includegraphics[width=0.92\linewidth]{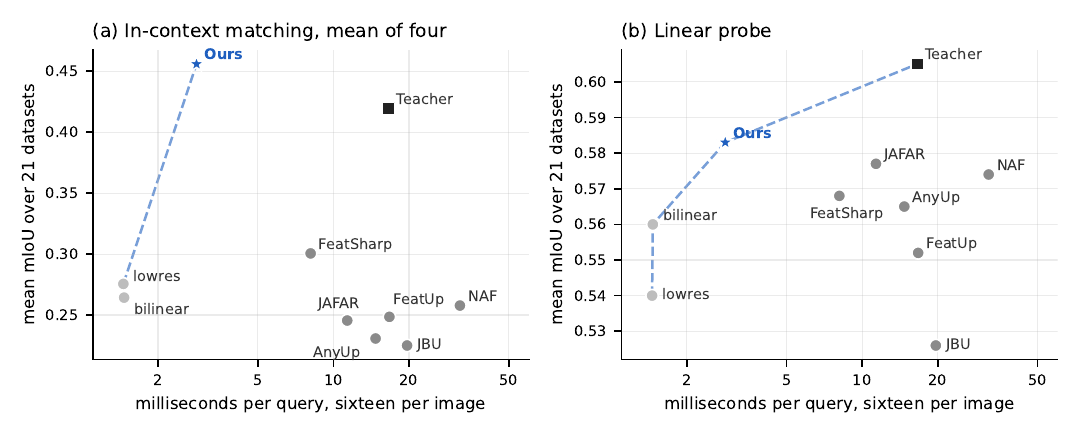}
  \caption{\textbf{Accuracy against cost.} Amortized milliseconds per query, measured as in \cref{tab:efficiency}, against the 21-dataset mean \miou{} of \cref{tab:fewshot}, averaged over the four in-context matching readouts on the left and for the linear probe on the right. The dashed line joins the sources that no other source beats on both axes at once.}
  \label{fig:pareto}
\end{figure}

\Cref{fig:pareto} sets the amortized cost of \cref{tab:efficiency} against accuracy. Under the four in-context matching readouts the only source on the frontier besides the coarse map itself is our model, which is more accurate than the teacher at a sixth of its cost and than every upsampler, of which only bilinear interpolation is cheaper. Under the linear probe the frontier runs from the coarse map and bilinear sampling through our model to the teacher, with no learned upsampler on it.

\section{Full Per-Dataset Tables}
\label{sec:appendix_tables}

This section expands every row of \cref{tab:fewshot,tab:regression} to its individual datasets, with one table per readout and the dataset mean repeated at the end of each so that every table can be checked against the corresponding row of the main paper. \Cref{sec:appendix_tab_fewshot} covers the few-shot classifiers and the linear probe, and \cref{sec:appendix_tab_regression} covers the regression, retrieval, and unsupervised readouts. The three natural-image benchmarks are expanded separately in \cref{sec:appendix_natural}, and the backbone comparison of \cref{tab:backbones} is reported as dataset means only. Temporal propagation is omitted because it is a single benchmark rather than a suite, and its per-source numbers already appear in \cref{tab:regression}.

\subsection{Few-shot and probe segmentation}
\label{sec:appendix_tab_fewshot}
The eleven tables of this section expand every row of \cref{tab:fewshot} to its individual datasets. Sources appear in the order used in the main paper, and the final row of each table repeats the dataset mean, which matches the corresponding entry of \cref{tab:fewshot} exactly. Throughout this appendix bold marks the best source excluding the teacher, which re-encodes the crop at native resolution and is reported as a cost reference rather than as a competing method, and \cref{tab:datasets} names every dataset in full, so that Mass. abbreviates Massachusetts, WBS the Water Bodies dataset, and DLRSD the Dense Labeling Remote Sensing Dataset.

\begin{table}[H]
  \centering
  \small
  \setlength{\tabcolsep}{3pt}
  \caption{\textbf{Per-dataset \miou{} for prototype matching at one shot.}}
  \label{tab:app_proto_1shot}
\begin{tabular}{@{}lcccccccccc@{}}
    \toprule
    Dataset & lowres & bilinear & JBU & FeatUp & NAF & AnyUp & JAFAR & FeatSharp & Ours & Teacher \\
    \midrule
    LoveDA & 0.393 & 0.394 & 0.383 & 0.389 & 0.397 & 0.377 & 0.394 & \textbf{0.414} & 0.401 & 0.405 \\
    Potsdam & 0.505 & 0.509 & 0.498 & 0.511 & 0.510 & 0.501 & 0.510 & \textbf{0.515} & 0.443 & 0.440 \\
    Vaihingen & 0.435 & 0.438 & 0.375 & 0.425 & 0.433 & 0.409 & 0.428 & \textbf{0.444} & 0.395 & 0.524 \\
    iSAID & 0.320 & 0.318 & 0.272 & 0.328 & 0.323 & 0.312 & 0.321 & 0.317 & \textbf{0.354} & 0.395 \\
    DeepGlobe & 0.457 & 0.458 & 0.416 & 0.465 & 0.457 & 0.422 & 0.443 & \textbf{0.477} & 0.417 & 0.428 \\
    LandCover.ai & 0.566 & 0.567 & 0.571 & 0.588 & 0.589 & 0.559 & 0.578 & \textbf{0.623} & 0.564 & 0.584 \\
    FloodNet & 0.554 & 0.561 & 0.530 & 0.553 & 0.594 & 0.582 & \textbf{0.600} & 0.578 & 0.571 & 0.623 \\
\bottomrule
  \end{tabular}
\end{table}

\begin{table}[H]
  \centering
  \small
  \setlength{\tabcolsep}{3pt}
  \caption{\textbf{Per-dataset \miou{} for prototype matching at five shots.}}
  \label{tab:app_proto_5shot}
  \begin{tabular}{@{}lcccccccccc@{}}
    \toprule
    Dataset & lowres & bilinear & JBU & FeatUp & NAF & AnyUp & JAFAR & FeatSharp & Ours & Teacher \\
    \midrule
    LoveDA & 0.526 & 0.527 & 0.502 & 0.527 & 0.530 & 0.492 & 0.525 & \textbf{0.546} & 0.537 & 0.541 \\
    Potsdam & 0.578 & 0.579 & 0.563 & 0.580 & 0.580 & 0.564 & 0.578 & \textbf{0.582} & 0.517 & 0.509 \\
    Vaihingen & 0.553 & 0.564 & 0.488 & 0.547 & 0.565 & 0.535 & 0.565 & \textbf{0.573} & 0.556 & 0.650 \\
    iSAID & 0.406 & 0.415 & 0.366 & 0.408 & 0.432 & 0.416 & 0.429 & 0.412 & \textbf{0.437} & 0.512 \\
    DeepGlobe & 0.530 & 0.538 & 0.522 & 0.545 & 0.539 & 0.511 & 0.523 & \textbf{0.549} & \textbf{0.549} & 0.555 \\
    LandCover.ai & 0.704 & 0.711 & 0.703 & 0.701 & 0.729 & 0.728 & 0.725 & \textbf{0.732} & 0.708 & 0.715 \\
    FloodNet & 0.644 & 0.652 & 0.616 & 0.631 & 0.666 & 0.667 & 0.687 & 0.659 & \textbf{0.692} & 0.734 \\
\bottomrule
  \end{tabular}
\end{table}

\begin{table}[H]
  \centering
  \small
  \setlength{\tabcolsep}{3pt}
  \caption{\textbf{Per-dataset \miou{} for self-support prototypes at one shot.}}
  \label{tab:app_ssp_1shot}
  \begin{tabular}{@{}lcccccccccc@{}}
    \toprule
    Dataset & lowres & bilinear & JBU & FeatUp & NAF & AnyUp & JAFAR & FeatSharp & Ours & Teacher \\
    \midrule
    LoveDA & 0.371 & 0.361 & 0.352 & 0.365 & 0.358 & 0.331 & 0.353 & 0.387 & \textbf{0.397} & 0.393 \\
    Potsdam & 0.462 & 0.465 & 0.443 & \textbf{0.468} & 0.460 & 0.449 & 0.460 & 0.461 & 0.419 & 0.391 \\
    Vaihingen & 0.429 & 0.427 & 0.365 & 0.427 & 0.422 & 0.394 & 0.424 & \textbf{0.442} & 0.401 & 0.555 \\
    iSAID & 0.337 & 0.334 & 0.264 & 0.327 & 0.324 & 0.305 & 0.330 & 0.345 & \textbf{0.375} & 0.445 \\
    DeepGlobe & 0.409 & 0.399 & 0.356 & 0.412 & 0.409 & 0.348 & 0.393 & \textbf{0.423} & 0.416 & 0.429 \\
    LandCover.ai & 0.489 & 0.472 & \textbf{0.537} & 0.499 & 0.493 & 0.473 & 0.501 & 0.528 & 0.508 & 0.508 \\
    FloodNet & 0.604 & 0.611 & 0.550 & 0.595 & 0.636 & 0.622 & \textbf{0.654} & 0.624 & 0.635 & 0.689 \\
\bottomrule
  \end{tabular}
\end{table}

\begin{table}[H]
  \centering
  \small
  \setlength{\tabcolsep}{3pt}
  \caption{\textbf{Per-dataset \miou{} for self-support prototypes at five shots.}}
  \label{tab:app_ssp_5shot}
  \begin{tabular}{@{}lcccccccccc@{}}
    \toprule
    Dataset & lowres & bilinear & JBU & FeatUp & NAF & AnyUp & JAFAR & FeatSharp & Ours & Teacher \\
    \midrule
    LoveDA & 0.523 & 0.520 & 0.486 & 0.514 & 0.520 & 0.474 & 0.514 & \textbf{0.545} & 0.523 & 0.540 \\
    Potsdam & 0.567 & 0.566 & 0.551 & \textbf{0.569} & 0.568 & 0.553 & \textbf{0.569} & 0.562 & 0.479 & 0.469 \\
    Vaihingen & 0.509 & 0.502 & 0.454 & 0.490 & 0.504 & 0.482 & 0.515 & 0.523 & \textbf{0.535} & 0.635 \\
    iSAID & 0.397 & 0.389 & 0.313 & 0.367 & 0.385 & 0.351 & 0.383 & 0.386 & \textbf{0.428} & 0.511 \\
    DeepGlobe & 0.511 & 0.520 & 0.499 & \textbf{0.529} & 0.525 & 0.478 & 0.506 & 0.519 & 0.520 & 0.538 \\
    LandCover.ai & 0.579 & 0.573 & \textbf{0.630} & 0.568 & 0.590 & 0.577 & 0.604 & 0.585 & 0.600 & 0.609 \\
    FloodNet & 0.646 & 0.655 & 0.611 & 0.642 & 0.671 & 0.651 & 0.683 & 0.659 & \textbf{0.692} & 0.743 \\
\bottomrule
  \end{tabular}
\end{table}

\begin{table}[H]
  \centering
  \small
  \setlength{\tabcolsep}{3pt}
  \caption{\textbf{Per-dataset \miou{} for FSSDINO at one shot.}}
  \label{tab:app_fssdino_1shot}
  \begin{tabular}{@{}lcccccccccc@{}}
    \toprule
    Dataset & lowres & bilinear & JBU & FeatUp & NAF & AnyUp & JAFAR & FeatSharp & Ours & Teacher \\
    \midrule
    LoveDA & 0.399 & 0.402 & 0.397 & 0.397 & 0.409 & 0.396 & 0.401 & \textbf{0.433} & 0.393 & 0.395 \\
    Potsdam & 0.488 & 0.508 & 0.490 & \textbf{0.509} & 0.508 & 0.494 & 0.507 & 0.499 & 0.430 & 0.422 \\
    Vaihingen & 0.444 & 0.454 & 0.391 & 0.443 & 0.452 & 0.425 & 0.448 & \textbf{0.471} & 0.396 & 0.527 \\
    iSAID & 0.323 & 0.313 & 0.278 & 0.312 & 0.309 & 0.301 & 0.312 & 0.313 & \textbf{0.349} & 0.401 \\
    DeepGlobe & 0.431 & 0.438 & 0.410 & \textbf{0.453} & 0.436 & 0.417 & 0.433 & 0.451 & 0.390 & 0.391 \\
    LandCover.ai & 0.532 & 0.554 & 0.559 & 0.573 & 0.564 & 0.541 & 0.560 & \textbf{0.596} & 0.521 & 0.497 \\
    FloodNet & 0.556 & 0.555 & 0.528 & 0.534 & \textbf{0.575} & 0.555 & 0.570 & 0.574 & 0.537 & 0.577 \\
\bottomrule
  \end{tabular}
\end{table}

\begin{table}[H]
  \centering
  \small
  \setlength{\tabcolsep}{3pt}
  \caption{\textbf{Per-dataset \miou{} for FSSDINO at five shots.}}
  \label{tab:app_fssdino_5shot}
  \begin{tabular}{@{}lcccccccccc@{}}
    \toprule
    Dataset & lowres & bilinear & JBU & FeatUp & NAF & AnyUp & JAFAR & FeatSharp & Ours & Teacher \\
    \midrule
    LoveDA & 0.510 & 0.519 & 0.491 & 0.514 & 0.518 & 0.484 & 0.513 & \textbf{0.541} & 0.532 & 0.525 \\
    Potsdam & 0.579 & 0.596 & 0.584 & 0.595 & \textbf{0.598} & 0.587 & \textbf{0.598} & 0.590 & 0.500 & 0.484 \\
    Vaihingen & 0.552 & 0.565 & 0.491 & 0.544 & 0.558 & 0.527 & 0.538 & \textbf{0.576} & 0.547 & 0.656 \\
    iSAID & 0.390 & 0.405 & 0.349 & 0.398 & 0.420 & 0.390 & 0.411 & 0.394 & \textbf{0.449} & 0.525 \\
    DeepGlobe & 0.512 & 0.528 & 0.514 & \textbf{0.544} & 0.542 & 0.526 & 0.524 & 0.543 & 0.523 & 0.537 \\
    LandCover.ai & 0.648 & 0.657 & 0.624 & 0.669 & 0.680 & 0.688 & 0.678 & \textbf{0.691} & 0.684 & 0.678 \\
    FloodNet & 0.630 & 0.644 & 0.605 & 0.624 & 0.654 & 0.631 & 0.670 & 0.653 & \textbf{0.679} & 0.707 \\
\bottomrule
  \end{tabular}
\end{table}

\begin{table}[H]
  \centering
  \small
  \setlength{\tabcolsep}{3pt}
  \caption{\textbf{Per-dataset \miou{} for INSID3 at one shot.}}
  \label{tab:app_insid3_1shot}
  \begin{tabular}{@{}lcccccccccc@{}}
    \toprule
    Dataset & lowres & bilinear & JBU & FeatUp & NAF & AnyUp & JAFAR & FeatSharp & Ours & Teacher \\
    \midrule
    LoveDA & 0.369 & 0.346 & 0.343 & 0.343 & 0.359 & 0.293 & 0.341 & 0.404 & \textbf{0.428} & 0.341 \\
    Potsdam & 0.477 & 0.490 & 0.475 & \textbf{0.516} & 0.505 & 0.473 & 0.494 & 0.477 & 0.501 & 0.309 \\
    Vaihingen & 0.408 & 0.387 & 0.333 & 0.395 & 0.391 & 0.321 & 0.403 & 0.415 & \textbf{0.469} & 0.511 \\
    iSAID & 0.264 & 0.228 & 0.213 & 0.218 & 0.242 & 0.197 & 0.248 & 0.233 & \textbf{0.434} & 0.512 \\
    DeepGlobe & 0.455 & 0.419 & 0.390 & 0.422 & 0.422 & 0.382 & 0.404 & 0.435 & \textbf{0.474} & 0.435 \\
    LandCover.ai & 0.536 & 0.530 & 0.507 & 0.503 & 0.502 & 0.469 & 0.511 & 0.568 & \textbf{0.676} & 0.523 \\
    FloodNet & 0.528 & 0.534 & 0.497 & 0.496 & 0.543 & 0.426 & 0.538 & 0.568 & \textbf{0.720} & 0.664 \\
\bottomrule
  \end{tabular}
\end{table}

\begin{table}[H]
  \centering
  \small
  \setlength{\tabcolsep}{3pt}
  \caption{\textbf{Per-dataset \miou{} for INSID3 at five shots.}}
  \label{tab:app_insid3_5shot}
  \begin{tabular}{@{}lcccccccccc@{}}
    \toprule
    Dataset & lowres & bilinear & JBU & FeatUp & NAF & AnyUp & JAFAR & FeatSharp & Ours & Teacher \\
    \midrule
    LoveDA & 0.385 & 0.385 & 0.366 & 0.405 & 0.374 & 0.320 & 0.397 & 0.453 & \textbf{0.517} & 0.394 \\
    Potsdam & 0.507 & 0.515 & 0.490 & 0.531 & 0.517 & 0.461 & 0.514 & 0.519 & \textbf{0.576} & 0.338 \\
    Vaihingen & 0.429 & 0.411 & 0.381 & 0.414 & 0.430 & 0.354 & 0.442 & 0.447 & \textbf{0.578} & 0.632 \\
    iSAID & 0.297 & 0.290 & 0.323 & 0.271 & 0.294 & 0.265 & 0.325 & 0.283 & \textbf{0.509} & 0.530 \\
    DeepGlobe & 0.478 & 0.448 & 0.446 & 0.461 & 0.441 & 0.405 & 0.442 & 0.468 & \textbf{0.545} & 0.447 \\
    LandCover.ai & 0.560 & 0.576 & 0.557 & 0.531 & 0.562 & 0.530 & 0.541 & 0.597 & \textbf{0.748} & 0.601 \\
    FloodNet & 0.587 & 0.573 & 0.548 & 0.522 & 0.564 & 0.475 & 0.563 & 0.617 & \textbf{0.781} & 0.702 \\
\bottomrule
  \end{tabular}
\end{table}

\begin{table}[H]
  \centering
  \small
  \setlength{\tabcolsep}{3pt}
  \caption{\textbf{Per-dataset \miou{} for FROST at one shot.}}
  \label{tab:app_frost_1shot}
  \begin{tabular}{@{}lcccccccccc@{}}
    \toprule
    Dataset & lowres & bilinear & JBU & FeatUp & NAF & AnyUp & JAFAR & FeatSharp & Ours & Teacher \\
    \midrule
    LoveDA & 0.230 & 0.229 & 0.134 & 0.183 & 0.220 & 0.143 & 0.163 & 0.253 & \textbf{0.408} & 0.356 \\
    Potsdam & 0.305 & 0.288 & 0.272 & 0.252 & 0.308 & 0.315 & 0.299 & 0.268 & \textbf{0.503} & 0.410 \\
    Vaihingen & 0.279 & 0.305 & 0.200 & 0.267 & 0.278 & 0.206 & 0.233 & 0.318 & \textbf{0.475} & 0.536 \\
    iSAID & 0.222 & 0.217 & 0.185 & 0.170 & 0.266 & 0.238 & 0.178 & 0.225 & \textbf{0.361} & 0.454 \\
    DeepGlobe & 0.238 & 0.203 & 0.155 & 0.222 & 0.179 & 0.184 & 0.238 & 0.251 & \textbf{0.423} & 0.437 \\
    LandCover.ai & 0.254 & 0.287 & 0.230 & 0.286 & 0.245 & 0.276 & 0.256 & 0.320 & \textbf{0.650} & 0.489 \\
    FloodNet & 0.329 & 0.330 & 0.221 & 0.319 & 0.277 & 0.287 & 0.232 & 0.361 & \textbf{0.612} & 0.602 \\
\bottomrule
  \end{tabular}
\end{table}

\begin{table}[H]
  \centering
  \small
  \setlength{\tabcolsep}{3pt}
  \caption{\textbf{Per-dataset \miou{} for FROST at five shots.}}
  \label{tab:app_frost_5shot}
  \begin{tabular}{@{}lcccccccccc@{}}
    \toprule
    Dataset & lowres & bilinear & JBU & FeatUp & NAF & AnyUp & JAFAR & FeatSharp & Ours & Teacher \\
    \midrule
    LoveDA & 0.182 & 0.210 & 0.123 & 0.194 & 0.180 & 0.181 & 0.193 & 0.243 & \textbf{0.514} & 0.431 \\
    Potsdam & 0.314 & 0.289 & 0.237 & 0.250 & 0.260 & 0.269 & 0.266 & 0.304 & \textbf{0.571} & 0.477 \\
    Vaihingen & 0.317 & 0.387 & 0.167 & 0.324 & 0.316 & 0.237 & 0.260 & 0.405 & \textbf{0.621} & 0.715 \\
    iSAID & 0.226 & 0.237 & 0.213 & 0.199 & 0.325 & 0.255 & 0.249 & 0.250 & \textbf{0.505} & 0.572 \\
    DeepGlobe & 0.296 & 0.316 & 0.221 & 0.308 & 0.264 & 0.233 & 0.232 & 0.344 & \textbf{0.540} & 0.521 \\
    LandCover.ai & 0.287 & 0.311 & 0.191 & 0.300 & 0.290 & 0.285 & 0.266 & 0.399 & \textbf{0.779} & 0.689 \\
    FloodNet & 0.438 & 0.461 & 0.285 & 0.437 & 0.393 & 0.384 & 0.424 & 0.430 & \textbf{0.838} & 0.786 \\
\bottomrule
  \end{tabular}
\end{table}

\begin{table}[H]
  \centering
  \small
  \setlength{\tabcolsep}{3pt}
  \caption{\textbf{Per-dataset \miou{} for linear-probe segmentation.}}
  \label{tab:app_probe}
  \begin{tabular}{@{}lcccccccccc@{}}
    \toprule
    Dataset & lowres & bilinear & JBU & FeatUp & NAF & AnyUp & JAFAR & FeatSharp & Ours & Teacher \\
    \midrule
    LoveDA & 0.510 & 0.523 & 0.499 & 0.510 & \textbf{0.538} & 0.519 & 0.534 & 0.530 & 0.531 & 0.534 \\
    Potsdam & 0.597 & 0.613 & 0.593 & 0.610 & \textbf{0.618} & 0.615 & 0.615 & 0.606 & 0.598 & 0.543 \\
    Vaihingen & 0.518 & 0.557 & 0.470 & 0.545 & 0.570 & 0.546 & 0.567 & 0.555 & \textbf{0.575} & 0.623 \\
    iSAID & 0.273 & 0.307 & 0.287 & 0.303 & 0.343 & 0.334 & 0.326 & 0.305 & \textbf{0.360} & 0.453 \\
    DeepGlobe & 0.447 & 0.456 & 0.446 & 0.454 & 0.460 & \textbf{0.463} & 0.456 & 0.458 & 0.446 & 0.464 \\
    LandCover.ai & 0.701 & 0.733 & 0.691 & 0.728 & 0.739 & 0.736 & 0.738 & \textbf{0.742} & 0.740 & 0.687 \\
    FloodNet & 0.559 & 0.591 & 0.536 & 0.577 & 0.605 & 0.611 & \textbf{0.621} & 0.593 & 0.595 & 0.670 \\
\bottomrule
  \end{tabular}
\end{table}

\subsection{Regression, retrieval, and unsupervised readouts}
\label{sec:appendix_tab_regression}
The ten tables of this section expand the rows of \cref{tab:regression} that are defined per dataset. Temporal propagation has no such expansion because it is a single benchmark on SpaceNet7 time series. Higher is better in every table except the one reporting root mean squared error.

\begin{table}[H]
  \centering
  \small
  \setlength{\tabcolsep}{3pt}
  \caption{\textbf{Per-dataset linear-probe depth threshold accuracy $\delta_1$.}}
  \label{tab:app_depth_d1}
\begin{tabular}{@{}lcccccccccc@{}}
    \toprule
    Dataset & lowres & bilinear & JBU & FeatUp & NAF & AnyUp & JAFAR & FeatSharp & Ours & Teacher \\
    \midrule
    LoveDA & 0.293 & 0.296 & 0.290 & 0.296 & 0.296 & 0.291 & 0.293 & 0.295 & \textbf{0.319} & 0.310 \\
    Potsdam & 0.240 & 0.245 & 0.239 & 0.244 & 0.244 & 0.240 & 0.243 & 0.243 & \textbf{0.261} & 0.263 \\
    Vaihingen & 0.224 & 0.231 & 0.208 & 0.227 & 0.227 & 0.218 & 0.224 & 0.235 & \textbf{0.253} & 0.234 \\
    iSAID & 0.254 & 0.260 & 0.249 & 0.259 & 0.260 & 0.250 & 0.254 & 0.263 & \textbf{0.270} & 0.267 \\
    DeepGlobe & 0.324 & 0.336 & 0.329 & 0.338 & 0.336 & 0.327 & 0.325 & 0.334 & \textbf{0.344} & 0.348 \\
    LandCover.ai & 0.327 & 0.331 & 0.327 & 0.329 & 0.330 & 0.327 & 0.326 & 0.328 & \textbf{0.362} & 0.349 \\
    FloodNet & 0.296 & 0.303 & 0.280 & 0.302 & 0.303 & 0.289 & 0.297 & 0.303 & \textbf{0.326} & 0.315 \\
\bottomrule
  \end{tabular}
\end{table}

\begin{table}[H]
  \centering
  \small
  \setlength{\tabcolsep}{3pt}
  \caption{\textbf{Per-dataset linear-probe depth root mean squared error, where lower is better.}}
  \label{tab:app_depth_rmse}
  \begin{tabular}{@{}lcccccccccc@{}}
    \toprule
    Dataset & lowres & bilinear & JBU & FeatUp & NAF & AnyUp & JAFAR & FeatSharp & Ours & Teacher \\
    \midrule
    LoveDA & 2.264 & 2.260 & 2.300 & 2.260 & 2.275 & 2.293 & 2.283 & 2.244 & \textbf{2.114} & 2.155 \\
    Potsdam & 2.564 & 2.558 & 2.572 & 2.559 & 2.561 & 2.578 & 2.563 & 2.557 & \textbf{2.420} & 2.445 \\
    Vaihingen & 2.319 & 2.304 & 2.424 & 2.315 & 2.360 & 2.434 & 2.369 & 2.270 & \textbf{2.112} & 2.293 \\
    iSAID & 2.244 & 2.235 & 2.298 & 2.234 & 2.240 & 2.286 & 2.257 & 2.210 & \textbf{2.117} & 2.214 \\
    DeepGlobe & 1.994 & 1.971 & 2.004 & 1.972 & 1.976 & 2.006 & 2.004 & 1.962 & \textbf{1.883} & 1.910 \\
    LandCover.ai & 2.128 & 2.117 & 2.155 & 2.110 & 2.124 & 2.134 & 2.127 & 2.110 & \textbf{1.937} & 2.010 \\
    FloodNet & 2.222 & 2.218 & 2.276 & 2.216 & 2.246 & 2.272 & 2.251 & 2.198 & \textbf{2.015} & 2.147 \\
\bottomrule
  \end{tabular}
\end{table}

\begin{table}[H]
  \centering
  \small
  \setlength{\tabcolsep}{3pt}
  \caption{\textbf{Per-dataset class-activation-map average gain.} SpaceNet7 and Massachusetts Roads are excluded because their buildings and roads never form the majority label of a crop.}
  \label{tab:app_cam_AG}
  \begin{tabular}{@{}lcccccccccc@{}}
    \toprule
    Dataset & lowres & bilinear & JBU & FeatUp & NAF & AnyUp & JAFAR & FeatSharp & Ours & Teacher \\
    \midrule
    LoveDA & 27.5 & 24.6 & 20.5 & 25.1 & 23.6 & 19.2 & 23.0 & 27.3 & \textbf{44.7} & 26.4 \\
    Potsdam & 33.5 & 31.5 & 29.6 & 32.5 & 31.3 & 28.7 & 31.7 & 33.0 & \textbf{47.9} & 20.3 \\
    Vaihingen & 67.7 & 63.7 & 59.7 & 63.9 & 64.4 & 57.5 & 65.1 & 68.8 & \textbf{73.6} & 66.3 \\
    iSAID & 20.4 & 17.5 & 17.8 & 17.5 & 17.3 & 14.5 & 17.4 & 17.9 & \textbf{35.2} & 18.9 \\
    DeepGlobe & 39.0 & 34.0 & 31.5 & 34.2 & 32.4 & 25.0 & 30.4 & 37.7 & \textbf{55.0} & 41.8 \\
    LandCover.ai & 27.5 & 23.8 & 22.3 & 24.7 & 23.7 & 21.3 & 24.2 & 26.3 & \textbf{42.2} & 28.6 \\
    FloodNet & 37.3 & 34.7 & 31.4 & 35.3 & 35.9 & 31.0 & 36.0 & 36.8 & \textbf{55.5} & 38.6 \\
\bottomrule
  \end{tabular}
\end{table}

\begin{table}[H]
  \centering
  \small
  \setlength{\tabcolsep}{3pt}
  \caption{\textbf{Per-dataset crop classification accuracy.} SpaceNet7 and Massachusetts Roads are excluded because their buildings and roads never form the majority label of a crop.}
  \label{tab:app_cam_acc}
  \begin{tabular}{@{}lcccccccccc@{}}
    \toprule
    Dataset & lowres & bilinear & JBU & FeatUp & NAF & AnyUp & JAFAR & FeatSharp & Ours & Teacher \\
    \midrule
    LoveDA & 0.675 & 0.675 & 0.658 & \textbf{0.683} & 0.667 & 0.658 & 0.658 & 0.675 & 0.675 & 0.700 \\
    Potsdam & 0.783 & 0.775 & \textbf{0.792} & 0.775 & 0.767 & 0.783 & 0.767 & 0.767 & 0.767 & 0.650 \\
    Vaihingen & 0.742 & 0.733 & 0.758 & 0.750 & 0.767 & 0.733 & 0.758 & 0.758 & \textbf{0.783} & 0.792 \\
    iSAID & \textbf{1.000} & \textbf{1.000} & \textbf{1.000} & 0.992 & \textbf{1.000} & \textbf{1.000} & \textbf{1.000} & 0.992 & 0.983 & 1.000 \\
    DeepGlobe & 0.867 & 0.867 & 0.858 & 0.867 & 0.867 & 0.867 & 0.867 & 0.867 & \textbf{0.883} & 0.825 \\
    LandCover.ai & 0.950 & 0.950 & 0.950 & 0.942 & \textbf{0.958} & \textbf{0.958} & 0.950 & 0.950 & 0.950 & 0.908 \\
    FloodNet & \textbf{0.858} & 0.850 & 0.842 & \textbf{0.858} & \textbf{0.858} & 0.842 & 0.842 & 0.833 & \textbf{0.858} & 0.842 \\
\bottomrule
  \end{tabular}
\end{table}

\begin{table}[H]
  \centering
  \small
  \setlength{\tabcolsep}{3pt}
  \caption{\textbf{Per-dataset trained-decoder segmentation \miou{}.}}
  \label{tab:app_decoder_miou}
  \begin{tabular}{@{}lcccccccccc@{}}
    \toprule
    Dataset & lowres & bilinear & JBU & FeatUp & NAF & AnyUp & JAFAR & FeatSharp & Ours & Teacher \\
    \midrule
    LoveDA & 0.537 & 0.542 & 0.527 & 0.525 & 0.541 & 0.534 & 0.546 & 0.557 & \textbf{0.574} & 0.558 \\
    Potsdam & 0.624 & 0.619 & 0.614 & 0.619 & \textbf{0.630} & 0.628 & 0.629 & 0.622 & 0.605 & 0.542 \\
    Vaihingen & 0.548 & 0.556 & 0.514 & 0.533 & 0.569 & 0.556 & 0.573 & 0.571 & \textbf{0.589} & 0.611 \\
    iSAID & 0.333 & 0.362 & 0.269 & 0.329 & 0.357 & 0.342 & 0.344 & 0.347 & \textbf{0.381} & 0.466 \\
    DeepGlobe & 0.427 & 0.429 & 0.397 & 0.433 & 0.425 & \textbf{0.470} & 0.450 & 0.443 & 0.462 & 0.459 \\
    LandCover.ai & 0.792 & \textbf{0.811} & 0.756 & 0.743 & 0.788 & 0.771 & 0.780 & 0.803 & 0.794 & 0.728 \\
    FloodNet & 0.638 & 0.647 & 0.612 & 0.638 & 0.657 & 0.674 & 0.687 & 0.667 & \textbf{0.688} & 0.675 \\
\bottomrule
  \end{tabular}
\end{table}

\begin{table}[H]
  \centering
  \small
  \setlength{\tabcolsep}{3pt}
  \caption{\textbf{Per-dataset trained-decoder depth threshold accuracy $\delta_1$.}}
  \label{tab:app_depth_dec_d1}
  \begin{tabular}{@{}lcccccccccc@{}}
    \toprule
    Dataset & lowres & bilinear & JBU & FeatUp & NAF & AnyUp & JAFAR & FeatSharp & Ours & Teacher \\
    \midrule
    LoveDA & 0.335 & 0.331 & \textbf{0.336} & 0.334 & 0.320 & 0.312 & 0.327 & 0.332 & 0.332 & 0.369 \\
    Potsdam & 0.294 & 0.297 & 0.293 & 0.296 & 0.286 & 0.309 & 0.279 & 0.304 & \textbf{0.325} & 0.357 \\
    Vaihingen & 0.362 & 0.374 & 0.320 & 0.341 & 0.363 & 0.352 & 0.359 & 0.336 & \textbf{0.402} & 0.420 \\
    iSAID & 0.285 & 0.311 & 0.303 & 0.297 & 0.290 & 0.311 & 0.311 & 0.325 & \textbf{0.328} & 0.330 \\
    DeepGlobe & 0.334 & 0.317 & 0.320 & 0.328 & 0.347 & 0.356 & 0.337 & 0.321 & \textbf{0.386} & 0.373 \\
    LandCover.ai & 0.366 & 0.356 & 0.388 & 0.379 & 0.355 & \textbf{0.391} & 0.374 & 0.379 & 0.368 & 0.448 \\
    FloodNet & 0.422 & 0.441 & 0.417 & 0.427 & 0.445 & 0.427 & 0.429 & 0.450 & \textbf{0.463} & 0.480 \\
\bottomrule
  \end{tabular}
\end{table}

\begin{table}[H]
  \centering
  \small
  \setlength{\tabcolsep}{3pt}
  \caption{\textbf{Per-dataset patch retrieval precision at 1.}}
  \label{tab:app_feature_tasks_p1}
  \begin{tabular}{@{}lcccccccccc@{}}
    \toprule
    Dataset & lowres & bilinear & JBU & FeatUp & NAF & AnyUp & JAFAR & FeatSharp & Ours & Teacher \\
    \midrule
    LoveDA & 0.571 & \textbf{0.602} & 0.539 & 0.586 & 0.594 & 0.543 & 0.549 & 0.593 & 0.566 & 0.590 \\
    Potsdam & 0.661 & 0.676 & 0.649 & \textbf{0.683} & 0.673 & 0.670 & 0.653 & 0.670 & 0.628 & 0.571 \\
    Vaihingen & 0.652 & 0.732 & 0.617 & 0.713 & \textbf{0.735} & 0.667 & 0.693 & 0.727 & 0.733 & 0.839 \\
    iSAID & 0.455 & 0.431 & 0.408 & 0.468 & \textbf{0.550} & 0.442 & 0.508 & 0.501 & 0.468 & 0.652 \\
    DeepGlobe & 0.476 & 0.516 & 0.485 & 0.528 & 0.523 & \textbf{0.539} & 0.503 & 0.498 & 0.485 & 0.519 \\
    LandCover.ai & 0.795 & 0.838 & 0.763 & \textbf{0.853} & 0.842 & 0.762 & 0.765 & 0.844 & 0.838 & 0.840 \\
    FloodNet & 0.584 & 0.661 & 0.535 & \textbf{0.673} & 0.662 & 0.600 & 0.625 & 0.653 & 0.670 & 0.696 \\
\bottomrule
  \end{tabular}
\end{table}

\begin{table}[H]
  \centering
  \small
  \setlength{\tabcolsep}{3pt}
  \caption{\textbf{Per-dataset clustering normalized mutual information.}}
  \label{tab:app_feature_tasks_nmi}
  \begin{tabular}{@{}lcccccccccc@{}}
    \toprule
    Dataset & lowres & bilinear & JBU & FeatUp & NAF & AnyUp & JAFAR & FeatSharp & Ours & Teacher \\
    \midrule
    LoveDA & 0.346 & 0.358 & 0.314 & 0.355 & 0.362 & 0.342 & 0.344 & \textbf{0.369} & 0.368 & 0.366 \\
    Potsdam & 0.405 & 0.419 & 0.412 & 0.409 & \textbf{0.445} & 0.438 & 0.439 & 0.423 & 0.387 & 0.410 \\
    Vaihingen & 0.413 & 0.440 & 0.349 & 0.425 & 0.454 & 0.446 & \textbf{0.460} & 0.435 & 0.438 & 0.521 \\
    iSAID & 0.127 & 0.132 & 0.120 & 0.124 & 0.146 & 0.138 & 0.144 & 0.136 & \textbf{0.163} & 0.178 \\
    DeepGlobe & 0.254 & 0.263 & 0.214 & 0.269 & 0.259 & 0.218 & 0.239 & \textbf{0.286} & 0.280 & 0.279 \\
    LandCover.ai & 0.299 & 0.297 & 0.257 & 0.308 & 0.286 & 0.273 & 0.275 & \textbf{0.311} & 0.285 & 0.297 \\
    FloodNet & 0.428 & 0.450 & 0.397 & 0.456 & 0.486 & 0.454 & 0.486 & 0.463 & \textbf{0.504} & 0.500 \\
\bottomrule
  \end{tabular}
\end{table}

\begin{table}[H]
  \centering
  \small
  \setlength{\tabcolsep}{3pt}
  \caption{\textbf{Per-dataset STEGO-style unsupervised segmentation \miou{}.}}
  \label{tab:app_stego_unsup_miou}
  \begin{tabular}{@{}lcccccccccc@{}}
    \toprule
    Dataset & lowres & bilinear & JBU & FeatUp & NAF & AnyUp & JAFAR & FeatSharp & Ours & Teacher \\
    \midrule
    LoveDA & \textbf{0.217} & 0.198 & 0.179 & 0.172 & 0.174 & 0.177 & 0.177 & 0.210 & 0.194 & 0.192 \\
    Potsdam & \textbf{0.332} & 0.295 & 0.279 & 0.285 & 0.286 & 0.249 & 0.273 & 0.270 & 0.285 & 0.215 \\
    Vaihingen & 0.118 & 0.097 & 0.112 & 0.119 & 0.140 & 0.133 & 0.135 & 0.111 & \textbf{0.236} & 0.321 \\
    iSAID & 0.053 & 0.053 & 0.055 & 0.038 & 0.056 & 0.055 & 0.050 & \textbf{0.067} & 0.054 & 0.062 \\
    DeepGlobe & 0.144 & 0.194 & 0.191 & 0.211 & 0.199 & \textbf{0.238} & 0.220 & 0.206 & 0.190 & 0.214 \\
    LandCover.ai & \textbf{0.453} & 0.339 & 0.314 & 0.345 & 0.321 & 0.365 & 0.318 & 0.336 & 0.328 & 0.285 \\
    FloodNet & 0.239 & 0.228 & 0.179 & 0.155 & 0.197 & 0.249 & 0.188 & 0.237 & \textbf{0.283} & 0.236 \\
\bottomrule
  \end{tabular}
\end{table}

\begin{table}[H]
  \centering
  \small
  \setlength{\tabcolsep}{3pt}
  \caption{\textbf{Per-dataset deep-spectral unsupervised segmentation \miou{}.}}
  \label{tab:app_spectralseg_spectral_miou}
  \begin{tabular}{@{}lcccccccccc@{}}
    \toprule
    Dataset & lowres & bilinear & JBU & FeatUp & NAF & AnyUp & JAFAR & FeatSharp & Ours & Teacher \\
    \midrule
    LoveDA & 0.445 & 0.442 & 0.430 & 0.442 & 0.447 & 0.432 & 0.444 & \textbf{0.465} & 0.455 & 0.460 \\
    Potsdam & 0.527 & 0.525 & 0.529 & 0.522 & 0.538 & 0.535 & \textbf{0.546} & 0.540 & 0.500 & 0.525 \\
    Vaihingen & 0.412 & 0.414 & 0.368 & 0.412 & 0.421 & 0.407 & 0.423 & \textbf{0.430} & 0.398 & 0.467 \\
    iSAID & 0.290 & 0.281 & 0.285 & 0.279 & 0.290 & 0.284 & 0.294 & 0.286 & \textbf{0.299} & 0.311 \\
    DeepGlobe & 0.420 & 0.411 & 0.397 & 0.414 & 0.417 & 0.380 & 0.407 & \textbf{0.435} & 0.422 & 0.433 \\
    LandCover.ai & 0.523 & 0.521 & 0.500 & 0.525 & 0.521 & 0.516 & 0.517 & \textbf{0.528} & 0.520 & 0.526 \\
    FloodNet & 0.529 & 0.515 & 0.504 & 0.530 & 0.549 & 0.523 & 0.554 & 0.552 & \textbf{0.556} & 0.577 \\
\bottomrule
  \end{tabular}
\end{table}

\section{Queries Supplied by the Task}
\label{sec:appendix_roi}

Every other protocol in this paper draws query centers uniformly, which measures how well an arbitrary region is served. This section repeats the study with queries of the kind an application issues~\citep{ebel2026artificial}, so that the region is one a task has already selected. The arm differs from the main protocol in the query alone, since the images, the readouts, the episode seeds, and the feature sources are those of \cref{sec:setup}, and the uniform arm reported beside it runs the main protocol unchanged and reproduces its numbers for every source.

Queries are placed from the annotation without any of it reaching the model, which still receives only the global view, the point query, and the queried box of that view. Within each image we take the connected components of every foreground class, center a query on the bounding box of a component, and give it the smallest radius whose support disc contains that box, clipped into the trained range of \cref{sec:method_setting}. A component counts as resolvable when at least eight patches of its class fall inside the support on the prediction grid, which excludes objects finer than that grid can carry, and we keep up to two resolvable components per image under the separation rule the sampler already enforces. Object scale asks for the top of the trained range, since 93 percent of these queries sit at the smallest radius and their mean magnification is 4.3 against 3.0 for uniform queries. Five datasets qualify because their annotation delineates individual objects, whereas a connected component of a land-cover or road map is a region of arbitrary extent whose bounding box carries no scale an application would request.

Two consequences of the construction bound what the comparison can say. The arms score different crop populations, since 57 of the 600 images hold no resolvable component and contribute nothing to the object arm, so the two halves of \cref{tab:approiquery} are not two measurements of one quantity and the claim we draw is the ordering of sources inside each arm. The teacher also gains from the change, as the limitations of \cref{sec:conclusion} anticipate, because these queries sit at the magnifications where fine detail cannot be inferred from context, so this protocol speaks about the sources that can be deployed at interactive cost rather than about the teacher.

\begin{table}[htbp]
  \centering
  \scriptsize
  \setlength{\tabcolsep}{3.5pt}
  \caption{\textbf{Queries placed by the task.} Every readout on each of the five remote sensing datasets whose annotation delineates individual objects, with the mean over them closing each block. Queries are drawn uniformly in the left half, as everywhere else in the paper, and centered on an annotated object in the right half, with the radius that fits the object into the support. Bold marks the best source excluding the teacher.}
  \label{tab:approiquery}
  \begin{tabular}{@{}lcccccccc@{}}
    \toprule
    & \multicolumn{4}{c}{Queries drawn uniformly} & \multicolumn{4}{c}{Queries placed on objects} \\
    \cmidrule(lr){2-5}\cmidrule(lr){6-9}
    Dataset & lowres & bilinear & Ours & Teacher & lowres & bilinear & Ours & Teacher \\
    \midrule
    \multicolumn{9}{@{}l}{INSID3, 1 shot} \\
    iSAID & 0.264 & 0.228 & \textbf{0.434} & 0.512 & 0.193 & 0.187 & \textbf{0.307} & 0.426 \\
    WHU Building & 0.573 & 0.369 & \textbf{0.679} & 0.637 & 0.447 & 0.339 & \textbf{0.762} & 0.765 \\
    SpaceNet2 & 0.358 & 0.323 & \textbf{0.399} & 0.358 & 0.370 & 0.305 & \textbf{0.443} & 0.441 \\
    Mass. Buildings & 0.197 & 0.197 & \textbf{0.215} & 0.246 & 0.195 & 0.191 & \textbf{0.217} & 0.293 \\
    xView2 & 0.220 & 0.205 & \textbf{0.412} & 0.471 & 0.211 & 0.193 & \textbf{0.397} & 0.390 \\
    \cmidrule(lr){1-9}
    Mean & 0.322 & 0.264 & \textbf{0.428} & 0.445 & 0.283 & 0.243 & \textbf{0.425} & 0.463 \\
    \midrule
    \multicolumn{9}{@{}l}{INSID3, 5 shots} \\
    iSAID & 0.297 & 0.290 & \textbf{0.509} & 0.530 & 0.232 & 0.243 & \textbf{0.408} & 0.481 \\
    WHU Building & 0.595 & 0.375 & \textbf{0.746} & 0.776 & 0.502 & 0.336 & \textbf{0.762} & 0.808 \\
    SpaceNet2 & 0.402 & 0.322 & \textbf{0.495} & 0.390 & 0.347 & 0.315 & \textbf{0.477} & 0.515 \\
    Mass. Buildings & 0.177 & 0.199 & \textbf{0.206} & 0.262 & 0.076 & 0.187 & \textbf{0.205} & 0.298 \\
    xView2 & 0.239 & 0.202 & \textbf{0.462} & 0.518 & 0.252 & 0.197 & \textbf{0.453} & 0.550 \\
    \cmidrule(lr){1-9}
    Mean & 0.342 & 0.278 & \textbf{0.484} & 0.495 & 0.282 & 0.256 & \textbf{0.461} & 0.530 \\
    \midrule
    \multicolumn{9}{@{}l}{FROST, 1 shot} \\
    iSAID & 0.222 & 0.217 & \textbf{0.361} & 0.454 & 0.171 & 0.122 & \textbf{0.300} & 0.414 \\
    WHU Building & 0.186 & 0.254 & \textbf{0.627} & 0.599 & 0.295 & 0.248 & \textbf{0.750} & 0.722 \\
    SpaceNet2 & 0.162 & 0.049 & \textbf{0.407} & 0.318 & 0.262 & 0.225 & \textbf{0.462} & 0.474 \\
    Mass. Buildings & 0.075 & 0.038 & \textbf{0.209} & 0.307 & 0.052 & 0.074 & \textbf{0.315} & 0.427 \\
    xView2 & 0.114 & 0.083 & \textbf{0.506} & 0.497 & 0.110 & 0.194 & \textbf{0.401} & 0.511 \\
    \cmidrule(lr){1-9}
    Mean & 0.152 & 0.128 & \textbf{0.422} & 0.435 & 0.178 & 0.172 & \textbf{0.446} & 0.510 \\
    \midrule
    \multicolumn{9}{@{}l}{FROST, 5 shots} \\
    iSAID & 0.226 & 0.237 & \textbf{0.505} & 0.572 & 0.179 & 0.168 & \textbf{0.415} & 0.557 \\
    WHU Building & 0.285 & 0.376 & \textbf{0.787} & 0.820 & 0.257 & 0.220 & \textbf{0.779} & 0.836 \\
    SpaceNet2 & 0.144 & 0.116 & \textbf{0.595} & 0.476 & 0.240 & 0.200 & \textbf{0.535} & 0.577 \\
    Mass. Buildings & 0.012 & 0.006 & \textbf{0.216} & 0.348 & 0.002 & 0.002 & \textbf{0.307} & 0.471 \\
    xView2 & 0.062 & 0.083 & \textbf{0.540} & 0.495 & 0.085 & 0.088 & \textbf{0.543} & 0.615 \\
    \cmidrule(lr){1-9}
    Mean & 0.146 & 0.163 & \textbf{0.529} & 0.542 & 0.153 & 0.136 & \textbf{0.516} & 0.611 \\
    \midrule
    \multicolumn{9}{@{}l}{Linear probe} \\
    iSAID & 0.273 & 0.307 & \textbf{0.360} & 0.453 & 0.247 & 0.258 & \textbf{0.291} & 0.396 \\
    WHU Building & 0.776 & 0.822 & \textbf{0.874} & 0.916 & 0.727 & 0.784 & \textbf{0.859} & 0.905 \\
    SpaceNet2 & 0.735 & 0.765 & \textbf{0.772} & 0.790 & 0.683 & 0.718 & \textbf{0.742} & 0.756 \\
    Mass. Buildings & 0.420 & 0.430 & \textbf{0.551} & 0.672 & 0.394 & 0.401 & \textbf{0.582} & 0.707 \\
    xView2 & 0.648 & 0.672 & \textbf{0.725} & 0.778 & 0.622 & 0.654 & \textbf{0.732} & 0.802 \\
    \cmidrule(lr){1-9}
    Mean & 0.570 & 0.599 & \textbf{0.656} & 0.722 & 0.535 & 0.563 & \textbf{0.641} & 0.713 \\
    \bottomrule
  \end{tabular}
\end{table}

\clearpage
\section{Choosing Where to Look}
\label{sec:appendix_gaze}

\Cref{sec:results_gaze} closes the loop the rest of the paper leaves open, so the system picks its own queries instead of receiving them. This section gives the construction and the controls.

\paragraph{Candidates and assembly.}
A fixed grid of $7\times7$ point queries covers the frame, each at radius $0.125/(1+\beta)$, so its box spans a quarter of the frame and its magnification is 4.0, near the top of the trained range. Each candidate is decoded on a $16^2$ grid and one candidate owns every cell of a $64^2$ canvas, an assignment that leaves the canvas coordinates at the uniform grid of cell centers whichever candidate owns them, so all sources land on identical coordinates and the ground truth is a nearest-neighbor resize of the canonical mask. Selecting a subset of candidates is then exact masking over one full assembly, which is why a single extraction serves every budget and every policy.

\paragraph{The policy.}
A prototype is the mean of the $\ell_{2}$-normalized coarse features inside the reference masks, pooled over the reference images, and a candidate scores as the largest cosine to that prototype among the coarse cells it owns. Both quantities come from the pass that produced the coarse map, so ranking the candidates costs no further backbone work. The reference images are re-encoded at every candidate, since a reference and its mask are given in advance and can be prepared offline.

\paragraph{Evaluation.}
Five datasets whose canonical frames exceed the view carry the study, iSAID, UAVid, Vaihingen, FloodNet, and UDD5, at 120 images each, split by image parity into a reference half and a scored half. Every readout runs unmodified at the canvas resolution and is scored over the whole image, with three episode seeds and 25 query images, 15 under INSID3. A class counts as small-object when its area-weighted mean ground-truth component, $\sum_{k} a_{k}^{2}/\sum_{k} a_{k}$ over components of area $a_{k}$, is at most 64 canvas cells. A median cannot serve, since roads and trees also break into components of a few cells, whereas the area-weighted mean separates the vehicle and small-structure classes of each suite from everything else by more than an order of magnitude.

\paragraph{What the budget buys.}
\Cref{tab:appgaze} sweeps the budget. Eight regions cost 11 milliseconds of decoding beyond the 23 the view costs and recover 59 to 82 percent of what re-encoding all forty-nine buys on the small-object classes, at a sixth of that decoding; over all classes, where the labels cover the frame, they recover 31 to 55 percent. Placing the same eight from the annotation rather than from the prototype gains 0.009 to 0.055 \miou{}, and the eight the policy picks hold 51 percent of the ground-truth foreground against 73 percent for that oracle, so the policy concedes coverage but little accuracy, and sixteen regions match the oracle under FROST. The teacher row is a ceiling rather than an alternative, since it spends a backbone pass per region, and its lead here is the one \cref{sec:appendix_controls} predicts, every dataset of this study having a canonical frame wider than the view.

\paragraph{Both sides of the match must be re-encoded.}
The gain is not a property of the reference side. Re-encoding the references while leaving the query on the coarse map moves the small-object mean by $-0.035$ to $+0.004$, whereas re-encoding the query as well moves it by $+0.027$ to $+0.221$. Re-encoding the query against coarse references recovers much of that, and adding the reference side on top of it gains a further 0.001 to 0.069, most of all on the vehicle classes. The two sides therefore interact, and a readout that compares individual patches wants both of its arguments at the scale it compares them at.

\paragraph{Scope.}
These numbers compare feature maps under one port and are not a ranking of methods, as every crop-grid result in this paper is. The teacher is read at the canvas grid rather than at its own finer one, which is the comparison the canvas defines but understates what a backbone pass per region resolves.

\begin{table}[htbp]
  \centering
  \footnotesize
  \setlength{\tabcolsep}{4pt}
  \caption{\textbf{Choosing where to look, every budget.} Mean \miou{} over the five datasets, scored on whole images, with each readout at one and five shots. The left half averages every scored class and the right half the small-object classes, with I for INSID3, F for FROST, and the digit giving the shot count. The four- and sixteen-region rows were run under FROST alone. Bold marks the best row that neither consults the annotation nor spends a backbone pass per region.}
  \label{tab:appgaze}
  \begin{tabular}{@{}lcccccccc@{}}
    \toprule
    & \multicolumn{4}{c}{All classes} & \multicolumn{4}{c}{Small objects} \\
    \cmidrule(lr){2-5}\cmidrule(lr){6-9}
    Feature map & I-1 & I-5 & F-1 & F-5 & I-1 & I-5 & F-1 & F-5 \\
    \midrule
    lowres & 0.382 & 0.472 & 0.412 & 0.508 & 0.248 & 0.284 & 0.226 & 0.313 \\
    bilinear & 0.349 & 0.424 & 0.425 & 0.523 & 0.163 & 0.180 & 0.261 & 0.340 \\
    Ours, four regions & -- & -- & 0.428 & 0.531 & -- & -- & 0.269 & 0.389 \\
    Ours, eight regions & 0.409 & 0.501 & 0.438 & 0.546 & 0.328 & 0.401 & 0.288 & 0.417 \\
    Ours, sixteen regions & -- & -- & 0.451 & 0.563 & -- & -- & 0.304 & 0.434 \\
    Eight regions from the annotation & 0.445 & 0.529 & 0.448 & 0.555 & 0.383 & 0.428 & 0.304 & 0.430 \\
    Ours, all forty-nine & \textbf{0.470} & \textbf{0.564} & \textbf{0.465} & \textbf{0.577} & \textbf{0.368} & \textbf{0.426} & \textbf{0.331} & \textbf{0.442} \\
    Teacher, all forty-nine & 0.471 & 0.566 & 0.480 & 0.588 & 0.430 & 0.500 & 0.401 & 0.500 \\
    \bottomrule
  \end{tabular}
\end{table}

\section{Beyond the Crop Grid}
\label{sec:appendix_beyond}

This section collects the evaluations that leave the crop-grid protocol of \cref{sec:setup}, which \cref{sec:results_beyond} summarizes. They run the published pipelines unmodified, move to a domain outside the suite, probe what the features retain about the surroundings of a query, look at individual queries rather than dataset means, and compare against a foveated encoder.

\subsection{Unmodified reference pipelines}
\label{sec:appendix_refpipe}

The crop-grid protocol of \cref{sec:setup} compares feature sources on identical query crops, and it leaves open whether the student can serve a published pipeline as a drop-in encoder. We therefore run the official implementations of FROST and INSID3 unmodified, at their $1024^2$ full-image resolution with one-shot episodes, and replace only the encoder object they call. Every source shares one $512^2$ encoding of the image, to which FeatSharp adds its own tile encodings. The upsamplers resample it to the $64\times64$ grid the pipelines expect, and our model covers the frame with the $7\times7$ grid of point queries of \cref{sec:appendix_gaze}, each at radius $0.125/(1+\beta)$, and assembles their predictions on that grid, where the 4.0 percent of cells that lie outside every disc keep the sample of the modulated map that \cref{eq:decoder} returns outside the support. The native column instead encodes the $1024^2$ image directly. \Cref{tab:refpipe} reports four remote sensing datasets that span land cover, buildings, damage assessment, and small objects.

\begin{table}[htbp]
  \centering
  \scriptsize
  \setlength{\tabcolsep}{2.4pt}
  \caption{\textbf{Unmodified reference pipelines.} One-shot \miou{} of the official FROST and INSID3 implementations run at $1024^2$ on whole images, with only the encoder replaced. Every source but the last shares one $512^2$ encoding of the image, FeatSharp adding its own tile encodings, and the native column encodes the $1024^2$ image directly, with four times as many patch tokens. Bold marks the best source excluding the native encoding.}
  \label{tab:refpipe}
  \begin{tabular}{@{}llccccccccc@{}}
    \toprule
    Dataset & Pipeline & bilinear & JBU & FeatUp & NAF & AnyUp & JAFAR & FeatSharp & Ours & Native \\
    \midrule
    \multirow{2}{*}{LandCover.ai} & INSID3 & 0.541 & 0.488 & 0.515 & 0.531 & 0.513 & 0.509 & 0.502 & \textbf{0.634} & 0.554 \\
     & FROST & 0.501 & 0.454 & 0.496 & 0.511 & 0.495 & 0.511 & \textbf{0.532} & 0.531 & 0.524 \\
    \multirow{2}{*}{WHU Building} & INSID3 & 0.505 & 0.474 & 0.498 & 0.500 & 0.410 & 0.615 & 0.670 & \textbf{0.771} & 0.780 \\
     & FROST & 0.667 & 0.541 & 0.669 & 0.749 & 0.723 & 0.755 & 0.744 & \textbf{0.788} & 0.808 \\
    \multirow{2}{*}{xView2} & INSID3 & 0.213 & 0.190 & 0.199 & 0.220 & 0.158 & 0.223 & 0.273 & \textbf{0.447} & 0.431 \\
     & FROST & 0.360 & 0.357 & 0.320 & 0.430 & 0.413 & 0.461 & 0.369 & \textbf{0.471} & 0.545 \\
    \multirow{2}{*}{iSAID} & INSID3 & 0.155 & 0.114 & 0.135 & 0.160 & 0.122 & 0.162 & 0.184 & \textbf{0.219} & 0.172 \\
     & FROST & 0.159 & 0.149 & 0.151 & 0.165 & 0.152 & 0.164 & 0.168 & \textbf{0.175} & 0.183 \\
    \bottomrule
  \end{tabular}
\end{table}

Our model leads bilinear interpolation and every upsampler on seven of the eight rows and is level with FeatSharp on the eighth, at 0.531 against 0.532 under FROST on LandCover.ai. On four rows it also exceeds the native encoding, which processes four times as many patch tokens, by up to 0.080 \miou{} on LandCover.ai and 0.047 on iSAID under INSID3, and three of the remaining four rows lie within 0.020 of it. These numbers come from a use the interface is not built for, since a whole frame is covered by 49 queries rather than a few regions selected by a task.

\subsection{Anomaly detection on MVTec AD}
\label{sec:appendix_mvtec}

Distillation shrinks what varies idiosyncratically between similar crops, as \cref{sec:analysis_canon} argues, which raises the question of whether it also erases the rare local deviations a task may need. Industrial anomaly detection asks for exactly such deviations, so we evaluate on all fifteen categories of MVTec AD~\citep{bergmann2019mvtec}, which lies outside both the training corpus and the evaluation suite. The readout is a nearest-neighbor detector in the style of PatchCore~\citep{roth2022towards}. Two random queries on every defect-free training image fill a memory bank with their supported patches, of which a random tenth is kept in place of the greedy coreset of PatchCore, and every test image receives two queries, each centered on a random defect pixel if the image is anomalous and placed at random otherwise. Placing the queries by the defect mask puts a defect inside every query on an anomalous image, so the experiment asks whether the features at a defect still carry it, which is the question distillation raises, rather than how a detector would find the defect without the mask. Each supported patch scores its cosine distance to the nearest patch in the memory bank, and the area under the receiver operating characteristic curve (AUROC) measures how well these scores separate defective from normal patches. Radii follow the training distribution, and both sources are read on identical query grids.

\begin{table}[htbp]
  \centering
  \scriptsize
  \setlength{\tabcolsep}{1.7pt}
  \caption{\textbf{Anomaly detection on MVTec AD.} Patch-level AUROC of a nearest-neighbor detector over the supported patches of each query, for every category and their mean. Bold marks the higher of the two sources.}
  \label{tab:mvtec}
  \begin{tabular}{@{}lcccccccccccccccc@{}}
    \toprule
    Source & \rotatebox{90}{bottle} & \rotatebox{90}{cable} & \rotatebox{90}{capsule} & \rotatebox{90}{carpet} & \rotatebox{90}{grid} & \rotatebox{90}{hazelnut} & \rotatebox{90}{leather} & \rotatebox{90}{metal nut} & \rotatebox{90}{pill} & \rotatebox{90}{screw} & \rotatebox{90}{tile} & \rotatebox{90}{toothbrush} & \rotatebox{90}{transistor} & \rotatebox{90}{wood} & \rotatebox{90}{zipper} & Mean \\
    \midrule
    Teacher & 0.936 & 0.857 & 0.939 & 0.945 & \textbf{0.976} & 0.970 & 0.949 & 0.884 & 0.869 & \textbf{0.936} & \textbf{0.914} & 0.934 & 0.785 & 0.925 & 0.905 & 0.915 \\
    Ours    & \textbf{0.948} & \textbf{0.920} & \textbf{0.951} & \textbf{0.972} & 0.969 & \textbf{0.990} & \textbf{0.956} & \textbf{0.937} & \textbf{0.890} & 0.916 & 0.912 & \textbf{0.941} & \textbf{0.851} & \textbf{0.947} & \textbf{0.947} & \textbf{0.936} \\
    \bottomrule
  \end{tabular}
\end{table}

If canonicalization erased rare deviations, the teacher, which keeps every component specific to its crop, would separate them better at the same queries. \Cref{tab:mvtec} shows the opposite. The student reaches a mean patch AUROC of 0.936 against 0.915 for the teacher and leads it on twelve of the fifteen categories, with the two largest margins on transistor, at 0.851 against 0.785, and cable, at 0.920 against 0.857. At queries that contain a defect, distillation therefore does not suppress the deviations this benchmark contains.

\subsection{Context inside and outside the query}
\label{sec:appendix_context}

A model that edits a global map at a query could let irrelevant surroundings leak into the prediction, and a teacher that sees only its crop could lose the scene context the global map carries. Both effects are measurable, and \cref{tab:context} reports them.

\paragraph{Replacing the background.}
We keep the pixels of the teacher box of an image, context margin included, and replace everything else, either by another image of the same dataset or by an image from another domain, COCO photographs for the overhead datasets and xView2 scenes for the photographic and indoor ones. The teacher is unchanged by construction because its box is. On the supported patches of all 25 evaluation sets we measure how far each source moves, as one minus the cosine between its features before and after the replacement, and how close it stays to the teacher of the original image. The student moves 0.077 under a background from the same dataset and 0.125 under a foreign one, against 0.213 and 0.313 for bilinear sampling of the coarse map, so at the median over datasets it moves 2.8 times less under a background from the same dataset and 2.5 times less under a foreign one, and about half as much or less on every one of the 25. Even under a foreign background it remains closer to the original teacher than the coarse map of the unmodified image, at cosine 0.780 against 0.658.

\paragraph{Reading the surroundings.}
In the other direction we ask how much of the scene outside the box the features of a query retain. A linear classifier receives the mean supported feature of a crop and predicts the dominant class outside the box, fitted on one half of the images and scored on the other. We use the 17 datasets on which that class varies, excluding those where a single class, almost always background, dominates the surroundings of more than 90 percent of crops. Predicting the most frequent class reaches 0.442 accuracy, bilinear sampling of the coarse map 0.647, the teacher 0.590, and the student 0.641. Measured above the majority baseline, the teacher keeps 72 percent of what the coarse map carries about the surroundings and the student 97 percent, and the student also exceeds an oracle that knows the true class histogram inside the support, at 0.635, so its features carry information about the scene beyond the queried region. The student leads the teacher on 13 of the 17 datasets. This follows from \cref{eq:modulator}, since the prediction is the global map plus a residual confined to the support, so the context of the scene remains its default.

\begin{table}[htbp]
  \centering
  \footnotesize
  \setlength{\tabcolsep}{5pt}
  \caption{\textbf{Context inside and outside the query.} The top block replaces everything outside the teacher box and averages the 25 evaluation sets, reporting the movement of each source and its cosine to the teacher of the original image. The bottom block predicts the dominant class outside the box from the supported features of the query on 17 datasets, where predicting the most frequent class reaches 0.442 and an oracle given the class histogram inside the support reaches 0.635.}
  \label{tab:context}
  \begin{tabular}{@{}lccc@{}}
    \toprule
    Measurement & bilinear & Ours & Teacher \\
    \midrule
    Movement, background from the same dataset $\downarrow$ & 0.213 & 0.077 & 0.000 \\
    Movement, background from another domain $\downarrow$  & 0.313 & 0.125 & 0.000 \\
    Cosine to the original teacher, original image $\uparrow$ & 0.658 & 0.851 & 1.000 \\
    Cosine to the original teacher, same-dataset background $\uparrow$ & 0.610 & 0.817 & 1.000 \\
    Cosine to the original teacher, other-domain background $\uparrow$ & 0.558 & 0.780 & 1.000 \\
    \midrule
    Accuracy on the class outside the box $\uparrow$ & 0.647 & 0.641 & 0.590 \\
    \bottomrule
  \end{tabular}
\end{table}

\subsection{Per-query error distribution}
\label{sec:appendix_perquery}

Means over datasets could hide a tail of queries on which the student fails, so we score each of the 5{,}826 query crops of the 25 evaluation sets individually, by the mean cosine distance to the teacher over the patches inside its support. \Cref{tab:perquery} reports the quantiles of that distribution. The 99th percentile of the student, 0.299, lies below the median of bilinear sampling, 0.329, and no crop at all is farther from the teacher under the student than under bilinear sampling or under the best of the other six upsamplers chosen separately for each crop.

\begin{table}[htbp]
  \centering
  \footnotesize
  \setlength{\tabcolsep}{5pt}
  \caption{\textbf{Per-query error distribution.} Cosine distance to the teacher over the supported patches of each of the 5{,}826 query crops of the 25 evaluation sets, where lower is better. The oracle row takes, for every crop separately, the best of the six upsamplers other than bilinear interpolation, and its mean is omitted because it is not a single source.}
  \label{tab:perquery}
  \begin{tabular}{@{}lcccccc@{}}
    \toprule
    & & \multicolumn{4}{c}{Percentile} & \\
    \cmidrule(lr){3-6}
    Source & Mean & 50th & 90th & 95th & 99th & Maximum \\
    \midrule
    bilinear  & 0.342 & 0.329 & 0.472 & 0.560 & 0.682 & 0.834 \\
    FeatSharp & 0.337 & 0.322 & 0.462 & 0.552 & 0.673 & 0.836 \\
    Best upsampler per crop & -- & 0.311 & 0.450 & 0.542 & 0.664 & -- \\
    Ours      & \textbf{0.148} & \textbf{0.140} & \textbf{0.206} & \textbf{0.233} & \textbf{0.299} & \textbf{0.494} \\
    \bottomrule
  \end{tabular}
\end{table}

The crops that are hard for the student are the ones that are hard for every source. Error grows with magnification, from 0.117 at radii between 0.20 and 0.25 to 0.171 below 0.13, but the error of bilinear sampling grows faster, from 0.229 to 0.414, so the share of that distance the student closes is largest at the highest magnifications, at 57 percent against 47 percent at the lowest. Small objects barely matter, since crops whose least frequent class covers under 2 percent of the support average 0.151 against 0.148 overall, and neither do dense boundaries, at 0.149 for the tenth of crops with the most label changes between neighboring patches. Atypical crops, the one percent farthest from their tenth nearest neighbor in the teacher's feature space within a dataset, raise the error to 0.165 while the student still closes 45 percent of the distance from bilinear sampling. The worst percentile concentrates on Potsdam and DLRSD, where bilinear sampling is also at its farthest from the teacher.

\subsection{Comparison with FOVI}
\label{sec:appendix_fovi}

FOVI~\citep{blauch2026fovi} addresses foveation at the input, resampling a retina-like sensor array onto a uniform grid of tokens and adapting the backbone to it, so its output is a feature space of its own rather than that of the frozen backbone. We compare against its largest released DINOv3 model, a ViT-H/16+ with 850M parameters, on the query crops of five datasets. FOVI receives the same $512^2$ view as every other source, fixates at the query center, and its final-layer patch tokens are resampled onto our teacher grid by linear interpolation over the token centers. We run it with the field of view it is trained and evaluated with, the whole view, and with that field narrowed to the query box, which is the setting most favorable to it here, and every readout and episode is shared with the other sources.

\begin{table}[htbp]
  \centering
  \footnotesize
  \setlength{\tabcolsep}{4pt}
  \caption{\textbf{Comparison with FOVI.} Means over LoveDA, Potsdam, iSAID, WHU Building, and PASCAL VOC under the protocols of \cref{tab:fewshot,tab:regression}. FOVI is the ViT-H/16+ model trained with DINOv3, run with its field of view set to the whole view or to the query box. Bold marks the best source.}
  \label{tab:fovi}
  \begin{tabular}{@{}lcccccc@{}}
    \toprule
    & \multicolumn{2}{c}{FROST} & \multicolumn{2}{c}{INSID3} & Linear & Depth \\
    \cmidrule(lr){2-3}\cmidrule(lr){4-5}
    Source & 1 shot & 5 shots & 1 shot & 5 shots & probe & $\delta_1$ \\
    \midrule
    FOVI, whole view & 0.136 & 0.141 & 0.273 & 0.265 & 0.402 & 0.233 \\
    FOVI, query box  & 0.246 & 0.284 & 0.273 & 0.299 & 0.400 & 0.240 \\
    Ours             & \textbf{0.491} & \textbf{0.606} & \textbf{0.517} & \textbf{0.581} & \textbf{0.558} & \textbf{0.284} \\
    \bottomrule
  \end{tabular}
\end{table}

\Cref{tab:fovi} shows our model ahead in both settings, and the same holds on every segmentation readout and depth $\delta_1$ of every one of the five datasets. The two models answer different questions. FOVI summarizes a fixation in 64 tokens of a feature space adapted to classification, whereas our model renders a $32\times32$ grid of the frozen backbone's own features over the queried region, which is what the readouts of this paper consume. A learned fixation policy of the kind FOVI enables could supply the queries that \cref{sec:results_gaze} selects from the coarse map.

\section{Significance Tests}
\label{sec:appendix_significance}

\begin{table}[htbp]
  \centering
  \footnotesize
  \setlength{\tabcolsep}{3pt}
  \caption{\textbf{Significance tests.} Two-sided Wilcoxon signed-rank tests over the remote sensing datasets. The middle block compares our student against the teacher and the bottom block against whichever upsampler, bilinear interpolation included, is strongest on the dataset at hand, so its mean difference need not equal the difference between the means of \cref{tab:fewshot}. Positive mean differences favor the student, and for depth RMSE the sign is flipped so that positive also favors the student.}
  \label{tab:significance}
  \begin{tabular}{@{}lccccccc@{}}
    \toprule
    & & \multicolumn{3}{c}{vs.\ teacher} & \multicolumn{3}{c}{vs.\ best upsampler} \\
    \cmidrule(lr){3-5}\cmidrule(lr){6-8}
    Metric & Shots & wins & difference & $p$ & wins & difference & $p$ \\
    \midrule
    \multirow{2}{*}{INSID3} & 1 & 14/21 & $+0.043$ & 0.065 & 18/21 & $+0.063$ & $5\!\times\!10^{-5}$ \\
     & 5 & 13/21 & $+0.059$ & 0.011 & 21/21 & $+0.103$ & $10^{-6}$ \\
    \multirow{2}{*}{FROST} & 1 & 13/21 & $+0.020$ & 0.37 & 21/21 & $+0.180$ & $10^{-6}$ \\
     & 5 & 13/21 & $+0.024$ & 0.29 & 21/21 & $+0.246$ & $10^{-6}$ \\
    Linear probe   & -- & 7/21  & $-0.022$ & 0.089 & 11/21 & $-0.001$ & 0.92 \\
    Trained decoder& -- & 8/21  & $-0.012$ & 0.36 & 10/21 & $-0.003$ & 0.43 \\
    Depth $\delta_1$ & -- & 18/21 & $+0.012$ & $10^{-4}$ & 20/21 & $+0.024$ & $3\!\times\!10^{-6}$ \\
    Depth RMSE     & -- & 21/21 & $+0.100$ & $10^{-6}$ & 21/21 & $+0.155$ & $10^{-6}$ \\
    CAM average gain & -- & 19/19 & $+16.2$  & $4\!\times\!10^{-6}$ & 19/19 & $+15.6$ & $4\!\times\!10^{-6}$ \\
    Classification & -- & 12/19 & $+0.017$ & 0.067 & 9/19 & $+0.004$ & 0.50 \\
    \bottomrule
  \end{tabular}
\end{table}

\Cref{tab:significance} reports the full test results underlying the significance marks in the main paper. The pattern separates cleanly by readout family, with matching and per-patch regression readouts favoring the student and fitted readouts favoring the teacher, in agreement with the averaging law. The comparison against the strongest upsampler is significant for every matching and per-patch regression metric and indistinguishable from zero for the fitted readouts, where the upsamplers already sit close to the teacher. Read row by row against the teacher the evidence is uneven, and it is worth saying where it is strong. The reversal is individually significant under five-shot INSID3 and under all three per-patch regression metrics, holding on 18 of 21 datasets for depth threshold accuracy, on 21 of 21 for depth error and on 19 of 19 for CAM faithfulness, whereas one-shot INSID3 and both FROST rows lead in the mean and on 13 or 14 of the 21 datasets without reaching significance on 21 paired samples. What the averaging law predicts is which family a readout belongs to rather than the size of any single margin, so we read the table by family and claim no significance for the matching rows one at a time.

\section{A Sufficient Condition for the Reversal}
\label{sec:appendix_law}

\Cref{sec:analysis_canon} attributes the reversal to variance reduction across a corpus, and that account can be written as a condition on the readout, which is what lets it predict an ordering rather than summarize one. Write the teacher as the student plus a residual, $\eta = \Tz - \Zs$, which is an identity and not an assumption, so that every comparison between the two sources is a question about how a readout treats $\eta$. What makes the identity informative is where the residual comes from. A converged student approximates the teacher within the class of maps a modulator of its capacity can realize, and $\eta$ collects the differences that the learned predictor does not reproduce. Two properties hold without any assumption on how close that approximation is, and neither is stochastic. The residual is a deterministic function of the crop, so it is not a sampling error that repetition or ensembling could remove. And for a fixed placement of the query relative to the coarse grid, the student is a continuous function of the features and pixels it reads, so two crops whose inputs nearly coincide receive nearly the same prediction and whatever the teacher changes between them passes into $\eta$, which is to say that $\eta$ differs between crops that look alike in the view. The proposition below concerns this residual directly, so it holds for whatever function the modulator converges to and requires neither that the residual be orthogonal to the class of realizable maps nor that the modulator reach the best member of that class, and the quantities it turns on are measurable, as \cref{tab:residual} reports.

\begin{proposition}
\label{prop:reversal}
Let a readout decide from patch features in the metric it whitens them into, let the teacher be the student plus $\eta$ as above, and call the increment of a pair of patches the amount by which the squared distance between their teacher features exceeds the squared distance between their student features. Then the following hold. (a) If the readout labels a query patch by its nearest support patch and the support patches come from other images, the teacher scores at most as well as the student whenever, for every query patch, the increment to each support patch of its own class is at least the increment to every support patch of another class. (b) Let the readout instead label a query patch by the nearest of its class statistics, each the mean of $n$ support patches of one class, take increments between a query patch and these statistics with each source using its own, and write the value of $\eta$ on each support patch as the mean of $\eta$ over its class plus a fluctuation, the fluctuations having bounded variance and being uncorrelated across the support patches. Then the fluctuations move each class statistic of the teacher by an amount whose variance is of order $1/n$ while the class means of $\eta$ do not diminish, and the teacher scores at least as well as the student whenever, for every query patch, the increment to the statistic of its own class is at most the increment to the statistic of every other class. (c) If support and query patches come from the same scene and $\eta$ takes one value on all patches of a class there, every increment within a class vanishes, so wherever the increments between classes are nonnegative the inequality of (a) reverses and the student scores at most as well as the teacher.
\end{proposition}

The three parts follow from one observation each. A nearest-neighbor decision errs when some support patch of another class lies closer than every support patch of the query's own class, and increments that raise each same-class distance at least as much as any other-class distance preserve that event, so every error of the student is also an error of the teacher, which gives (a). A residual that is constant on each class of a scene cancels in the difference between two patches of one class there and does not cancel between patches of different classes, so the same argument with the two sources exchanged gives (c). For (b), the statistic of the teacher for a class is that of the student plus the mean of $\eta$ over its support patches, which is the class mean of $\eta$ plus an average of $n$ uncorrelated fluctuations and so has a fluctuating part of variance at most their bound divided by $n$, and the argument of (a) with the two sources exchanged turns the condition on the increments into the statement that every error of the teacher is also an error of the student. The query patch enters unaveraged, so its own value of $\eta$ stays in every increment. Without class means of $\eta$ that value would move a query toward some classes and away from others regardless of its label, so the condition rests on those means, and they satisfy it only where they widen the gaps between classes rather than narrow them, which a label component of $\eta$ makes possible but does not guarantee. Part (b) concerns a decision taken by an argmax over classes, whereas a regression output carries the value of $\eta$ at the query patch into its prediction linearly, which is why \cref{sec:analysis_law} groups the linear depth head with the matching readouts. What the proposition supplies is the mechanism and the direction, not the assignment of a readout to a case, which we make from the protocol of each readout by how broadly it pools before deciding.

Each condition is met by a different part of the evidence. Condition (a) holds in the matching family of \cref{tab:fewshot}, and \cref{sec:appendix_controls} rules out the readings of $\eta$ under which it would fail, since neither ensembling nor smoothing reproduces the effect and the margin is largest where the teacher sees exactly the pixels the student sees, so $\eta$ is a limit of the class rather than information the input withholds. Condition (b) matches the prototype classifiers, which average their support into class means before matching and give the teacher its largest margins, and the fitted readouts of \cref{sec:analysis_law}, where the teacher leads by 2.0 to 5.3 percent, point the same way. Condition (c) is the same-scene exception of \cref{sec:analysis_exception}, where propagation within one time series or one video is scored against supports drawn from the same scene.

\paragraph{Measuring the residual.}
Those are arguments from outcomes, and the conditions are also statements about $\eta$ itself, which is observable. We take the teacher and the student on the same query crops of every evaluation set, apply the positional debiasing the matching readouts apply, and whiten by the pooled within-class covariance, which is the metric those readouts decide in, and in that metric we give each source a class separation, the mean squared distance between patches of different classes minus the mean squared distance between patches of one class. Computing it over patch pairs drawn from different images turns condition (a), averaged over queries and support patches rather than imposed on each of them, into the statement that the student separates classes better than the teacher, since the difference between the two separations is the mean increment within a class minus the mean increment between classes, and computing it over pairs drawn from one image turns condition (c) into the statement that this comparison reverses. \Cref{tab:residual} reports both over the 21 remote sensing datasets.

Across images the student separates classes better on 17 of the 21 datasets, by 0.027 on a teacher separation of 0.141, at Wilcoxon $p=0.0009$. Within one image the difference turns negative, at $-0.011$ on 14 of the 21, and the swing between the two regimes runs the same way on every dataset without exception, by 0.039 at $p=10^{-6}$, which is the sharper statement of the two because it is measured on the same patches in the same metric with the same pair of sources and so isolates the pairing rather than the data. The cross-image statistic also does more than carry the right sign, since it orders the datasets, correlating with the margin the student actually holds over the teacher across the four matching readouts at Pearson 0.47 with $p=0.03$, and at 0.54 with $p=0.01$ under one-shot INSID3. Where the residual costs a nearest-neighbor decision most is therefore where the reversal is largest. The four benchmarks outside remote sensing point the same way, with the cross-image difference positive on all four and the swing between the two regimes positive on all four, although four paired samples settle nothing on their own.

Condition (b) rests on a component of $\eta$ that follows the label, since a residual independent of it would be pooled away without returning anything to the teacher. It carries one. The fraction of the variance of $\eta$ that its class means explain averages 0.016 over the same datasets against at most 0.0004 when those labels are permuted, and a linear classifier fitted on $\eta$ alone, with access to neither source, reaches 0.512 mean per-class accuracy against a chance level of 0.269 and beats chance on all 21. Its presence does not by itself show that it widens the gaps between classes, which we read from the prototype classifiers that give the teacher its largest margins. What the teacher holds and the student does not therefore includes structure that a readout pooling many patches can draw on and a winner-take-all match against single support patches cannot separate from the rest of $\eta$, which is the asymmetry the law names.

Three things stay outside what is proved. The lack of correlation that part (b) assumes of the fluctuations of $\eta$ holds at best approximately across images and not among patches of one image, so the $1/n$ rate gives the direction of that effect rather than its size. Part (b) covers readouts that compare a query with class means, and a classifier fitted by least squares, such as the linear probe or the trained decoder, is not such a mean, since $\eta$ enters it through the features it is fitted on and its estimate settles at a rate set by their covariance, so we place these readouts beside the prototype classifiers by how broadly they pool rather than by the proposition. And \cref{tab:residual} measures conditions (a) and (c) as averages over patch pairs, whereas the proposition imposes them on every query patch, so the measurement establishes the averaged inequality, which agrees with the direction the proposition gives without showing that it holds at each decision.

\begin{table}[htbp]
  \centering
  \footnotesize
  \setlength{\tabcolsep}{4pt}
  \caption{\textbf{Geometry of the residual.} Per evaluation set, the class separation of each teacher and student, meaning the mean squared distance between patches of different classes minus the mean squared distance between patches of the same class, measured in the metric the matching readouts decide in. The first three columns take both patches of a pair from different images and the fourth takes both from one image. The label energy is the fraction of the variance of the residual explained by its class means, which never exceeds 0.0004 when those labels are permuted. The last column is the mean margin of the student over the teacher across the four in-context matching readouts of \cref{tab:fewshot}.}
  \label{tab:residual}
  \begin{tabular}{@{}lcccccc@{}}
    \toprule
    & \multicolumn{3}{c}{Across images} & One image & Label & Matching \\
    \cmidrule(lr){2-4}\cmidrule(lr){5-5}\cmidrule(lr){6-6}\cmidrule(lr){7-7}
    Dataset & teacher & student & difference & difference & energy & margin \\
    \midrule
    DeepGlobe & 0.163 & 0.171 & +0.008 & -0.012 & 0.0102 & +0.036 \\
    DFC2020 & 0.177 & 0.218 & +0.041 & +0.003 & 0.0472 & +0.081 \\
    DLRSD & 0.192 & 0.261 & +0.069 & -0.002 & 0.0325 & +0.060 \\
    Five-Billion-Pixels & 0.139 & 0.098 & -0.040 & -0.049 & 0.0672 & -0.067 \\
    FloodNet & 0.317 & 0.377 & +0.060 & +0.029 & 0.0230 & +0.049 \\
    iSAID & 0.154 & 0.197 & +0.043 & +0.000 & 0.0100 & -0.064 \\
    LandCover.ai & 0.157 & 0.188 & +0.031 & -0.003 & 0.0113 & +0.138 \\
    LoveDA & 0.121 & 0.161 & +0.041 & +0.004 & 0.0138 & +0.086 \\
    Mass. Buildings & 0.020 & 0.004 & -0.016 & -0.035 & 0.0037 & -0.079 \\
    Mass. Roads & 0.030 & 0.032 & +0.002 & -0.027 & 0.0010 & -0.060 \\
    OpenEarthMap & 0.191 & 0.225 & +0.033 & -0.029 & 0.0081 & +0.095 \\
    Potsdam & 0.097 & 0.152 & +0.055 & -0.022 & 0.0302 & +0.154 \\
    SpaceNet1 & 0.054 & 0.073 & +0.020 & -0.018 & 0.0017 & +0.040 \\
    SpaceNet2 & 0.078 & 0.072 & -0.006 & -0.039 & 0.0048 & +0.088 \\
    SpaceNet7 & 0.028 & 0.030 & +0.001 & -0.008 & 0.0009 & -0.023 \\
    UAVid & 0.256 & 0.309 & +0.053 & +0.011 & 0.0109 & -0.014 \\
    UDD5 & 0.183 & 0.248 & +0.064 & +0.022 & 0.0083 & +0.113 \\
    Vaihingen & 0.236 & 0.219 & -0.017 & -0.050 & 0.0379 & -0.063 \\
    WBS & 0.068 & 0.098 & +0.031 & -0.040 & 0.0041 & +0.214 \\
    WHU Building & 0.149 & 0.210 & +0.061 & +0.043 & 0.0071 & +0.002 \\
    xView2 & 0.147 & 0.189 & +0.043 & -0.016 & 0.0010 & -0.015 \\
    \midrule
    Mean & 0.141 & 0.168 & +0.027 & -0.011 & 0.0160 & +0.037 \\
    \bottomrule
  \end{tabular}
\end{table}

\section{The Control Teacher on Downstream Readouts}
\label{sec:appendix_ctrl}

\Cref{sec:method_setting} rests the case that looking closer pays through re-encoding rather than through extra pixels on a patch cosine of 0.986 between the control teacher $\Tz^{v}$, which is the frozen backbone applied to the query box cut out of the global view, and the zoom teacher $\Tz$, which cuts the same box at native resolution. A cosine that high need not imply that the difference is downstream-irrelevant, and this paper supplies its own counterexample, since the gate variants of \cref{sec:appendix_gate} differ by thousandths of a cosine at the center of the support and by 0.130 \miou{} under FROST. We therefore put $\Tz^{v}$ through the readouts themselves.

\begin{table}[htbp]
  \centering
  \footnotesize
  \setlength{\tabcolsep}{4pt}
  \caption{\textbf{The control teacher downstream.} Means over the six evaluation sets whose canonical images are widest relative to the view, where the two crops differ most and the comparison therefore has the most to reveal. The control teacher re-encodes the query box cut from the global view and so sees only the pixels the student sees, whereas the teacher cuts the same box at native resolution. Few-shot segmentation and the probe report \miou{} and depth reports $\delta_1$, all higher-better. No source is marked best, because the control teacher is a diagnostic rather than a deployable one, spending a backbone pass per query as the teacher does.}
  \label{tab:ctrlteacher}
  \begin{tabular}{@{}lcccc@{}}
    \toprule
    Readout & bilinear & Ours (main) & Control teacher & Teacher \\
    \midrule
    INSID3, 1 shot   & 0.306 & 0.390 & 0.365 & 0.374 \\
    INSID3, 5 shots  & 0.332 & 0.445 & 0.406 & 0.411 \\
    FROST, 1 shot    & 0.172 & 0.358 & 0.373 & 0.386 \\
    FROST, 5 shots   & 0.210 & 0.465 & 0.457 & 0.475 \\
    Linear probe     & 0.488 & 0.531 & 0.574 & 0.588 \\
    Depth $\delta_1$ & 0.303 & 0.330 & 0.320 & 0.320 \\
    \bottomrule
  \end{tabular}
\end{table}

The six sets are the ones on which the question can be settled, since on the eleven sets whose canonical images are at or below the view resolution the two crops carry the same pixels and the two teachers coincide by construction. Ordered by the width of the canonical frame in units of the view, they are FloodNet at 5.9, DeepGlobe at 4.8, UAVid at 4.2, Massachusetts Buildings and Massachusetts Roads at 2.9, and LoveDA at 2.0, the width at which \cref{sec:method_setting} measures its cosine. Over the query crops of the evaluation suite that cosine falls with the width, from 0.981 on LoveDA to 0.931 on FloodNet, so these are the conditions under which the argument of \cref{sec:method_setting} is weakest. \Cref{tab:ctrlteacher} nonetheless finds the two teachers close. Of the lead the teacher holds over interpolation of the coarse map, the control teacher keeps 94 percent at one-shot FROST and 93 percent at five shots across all six sets, and 92 and 93 percent under INSID3 across the four sets where that lead exceeds 0.02 \miou{} and the ratio is meaningful at all. Per-patch depth is closer still, with the two teachers within 0.0003 in $\delta_1$ on every set while interpolation trails by up to 0.040. The extra pixels are not worth nothing, and the linear probe is where they show, with the control teacher keeping 78 percent of the lead and falling 0.055 \miou{} behind the teacher on FloodNet, the widest set of the six. The largest single gap on any row is 0.064 \miou{} at five-shot FROST on Massachusetts Buildings.

Two cautions apply to reading this table. It selects the sets where the canonical frame is widest, which is also where our own margin over the teacher is smallest, so the ordering between the student and the teacher here is not the one the 21-set means of \cref{tab:fewshot} report and nothing about the averaging law should be read off these columns. And the split it measures is between re-encoding at the scale of the query and resolving finer pixels, not between our method and the teacher, since the student is trained against $\Tz$ throughout.

\section{Controls for the Reversal}
\label{sec:appendix_controls}

The student is smoother than the teacher, and the readouts that prefer it whiten features and then commit to a single support patch, so several accounts of the reversal compete with the one \cref{sec:analysis_canon} gives. \Cref{tab:controls} tests them by constructing further feature sources and pushing each through the protocol of \cref{tab:fewshot} without any other change, so that every number in it is comparable to \cref{tab:fewshot} row for row.

\begin{table}[t]
  \centering
  \footnotesize
  \setlength{\tabcolsep}{4pt}
  \caption{\textbf{Controls for the reversal.} Every row is a feature source evaluated under the protocol of \cref{tab:fewshot}, averaged over the 21 remote sensing datasets of \cref{tab:fewshot}. Few-shot rows report \miou{} at one and five shots and the probe column reports linear-probe \miou{}, all higher-is-better, and the last column is the mean patch cosine to the zoom teacher. The ensembles average eight encodings of the same crop under photometric jitter, under photometric jitter and sub-patch translation, and under displacement and rescaling of the query box. The matched low-pass row uses the blur width at which the teacher carries the same high-frequency energy as ours, and the row below it filters by a full patch.}
  \label{tab:controls}
  \begin{tabular}{@{}lcccccc@{}}
    \toprule
    Source & FROST 1 & FROST 5 & INSID3 1 & INSID3 5 & Probe & Cosine \\
    \midrule
    Bilinear & 0.174 & 0.216 & 0.322 & 0.345 & 0.560 & 0.6362 \\
    Zoom teacher & 0.379 & 0.488 & 0.378 & 0.432 & 0.605 & 1.0000 \\
    Ours & 0.399 & 0.512 & 0.421 & 0.491 & 0.583 & 0.7837 \\
    \midrule
    \multicolumn{7}{@{}l}{\textit{The zoom teacher, modified}} \\
    Photometric ensemble & 0.378 & 0.488 & 0.380 & 0.431 & 0.605 & 0.9995 \\
    Photometric and shift ensemble & 0.365 & 0.473 & 0.374 & 0.428 & 0.605 & 0.9933 \\
    Query-box ensemble & 0.341 & 0.437 & 0.368 & 0.416 & 0.600 & 0.9779 \\
    Low-pass matched to ours & 0.365 & 0.471 & 0.375 & 0.425 & 0.604 & 0.9963 \\
    Low-pass, one patch & 0.303 & 0.398 & 0.344 & 0.380 & 0.577 & 0.9562 \\
    \bottomrule
  \end{tabular}
\end{table}

The first account is that the teacher carries encoder noise which an explicit ensemble would remove as distillation does. It does not survive measurement, because the teacher is a deterministic function of its crop, so its variability exists only relative to nuisance transformations of that crop and those turn out to be small. Averaging eight encodings under photometric jitter leaves the mean at cosine 0.9995 of the single encoding, adding sub-patch translation leaves it at 0.9933, and displacing and rescaling the query box leaves it at 0.9779. The student sits at 0.7837 from the teacher,\footnote{This value averages every patch of the query crops, inside the support and outside it, over the 21 remote sensing datasets of \cref{tab:fewshot} under the query protocol of that table, whereas \cref{sec:analysis_upsamplers,sec:appendix_perquery} score the patches inside the support only. The 0.847 quoted in \cref{sec:method_setting} is a different measurement, taken on held-out images whose canonical frames are twice as wide as the view so that the two crops of \cref{eq:teacher_student} genuinely differ.} so the teacher moves under nuisance by about a tenth of the distance the student covers. Under 8 percent of the squared distance between the student and the teacher lies along the directions these ensembles average out, and no ensemble improves any readout by more than 0.002 \miou{}, whereas the student improves the four matching readouts by 0.020 to 0.059.

The second account is smoothness. Measuring roughness as the squared distance from each patch to the mean of its four neighbors divided by the spread of the map about its own mean, the teacher sits at 0.195 and the student at 0.101. Filtering the teacher down to 0.101 costs it accuracy on all four matching readouts instead of gaining any, as does filtering it by a full patch, so the smoothing that distillation produces is not what a matching readout rewards. Whitening likewise absorbs isotropic high-frequency content, so these readouts are not sensitive to roughness as such, and the visible smoothing in \cref{fig:qual} is a by-product of the averaging rather than its mechanism.

The third account is a position-indexed artifact of the kind that registers and test-time decomposition remove. Registers are not at issue, since the backbone we distill from already carries four of them and what they remove is therefore absent by construction. The remaining possibility is tested by subtracting the position-dependent part of the teacher's mean over crops, an estimate that uses no labels and nothing from our model. Over the six datasets on which we ran it the correction trades one matching family for the other, gaining 0.045 and 0.068 \miou{} under INSID3 at one and five shots while losing 0.071 and 0.118 under FROST. Applying the same correction to every source rather than to the teacher alone shows why it cannot arbitrate. On those same six datasets, whose baselines differ from the 21-dataset means of \cref{tab:fewshot} because of the subset, it moves the student's one-shot FROST accuracy from 0.438 to 0.125 and the coarse map's from 0.199 to 0.176, while moving the teacher's only from 0.400 to 0.329. These pipelines are therefore sensitive to whatever patches share at a grid position, and shifting it perturbs sources by amounts unrelated to what they encode. No modification of the teacher that we tried improves both matching families at once, which the student does.

A last control tests our own account rather than a competitor, because the averaging admits two readings and the suite separates them. Were the averaged quantity something the student's input leaves undetermined, the reversal would be largest where the teacher sees most that the student cannot, and \cref{sec:appendix_impl} identifies those datasets as the fourteen whose canonical images are wider than the view. The measurement inverts that prediction. Averaged over the four in-context matching readouts, our margin over the teacher is 0.006 \miou{} on those fourteen and 0.095 on the eleven whose canonical images are at or below the view resolution, where the two crops of \cref{eq:teacher_student} carry the same pixels and the teacher is a deterministic function of an image the student itself receives. A rank-sum test puts that difference at $p=0.011$, and the margin falls with the ratio of canonical width to view width at Spearman correlation $-0.59$ over the 25 datasets at $p=0.002$. The ordering also survives inside remote sensing alone, at $-0.011$ \miou{} against 0.084 under one-shot FROST across the fourteen wider datasets and the seven whose resolution matches the view, so it is not a difference between domains. Per-patch depth agrees in direction and more weakly, at 0.009 against 0.016 in $\delta_{1}$ without reaching significance. What distillation removes is therefore not a component the input fails to determine but one that a smooth function of fixed capacity cannot fit crop by crop, and its removal pays most where no missing pixel competes with it. This also explains why no perturbation of a single crop reproduces the effect, since the average that matters is taken across the corpus rather than within an image.

\section{Component Ablations}
\label{sec:analysis_ablation}

\begin{table}[htbp]
  \centering
  \footnotesize
  \setlength{\tabcolsep}{4pt}
  \caption{\textbf{Component ablations.} Every trained variant runs for a matched 4k steps except in the last row, and the identity row equals bilinear sampling of the coarse map. The first column is the patch cosine to the zoom teacher on held-out crops, and the remaining five carry the same variant through readouts of \cref{sec:setup}, averaged over SpaceNet2, Vaihingen, Potsdam, WHU Building, and iSAID. Bold marks the best entry in each column.}
  \label{tab:ablation}
  \begin{tabular}{@{}lcccccc@{}}
    \toprule
    & & \multicolumn{2}{c}{FROST \miou{}} & Linear probe & \multicolumn{2}{c}{Depth} \\
    \cmidrule(lr){3-4}\cmidrule(lr){5-5}\cmidrule(lr){6-7}
    Variant & Cosine $\uparrow$ & 1 shot $\uparrow$ & 5 shots $\uparrow$ & \miou{} $\uparrow$ & $\delta_{1}\uparrow$ & RMSE $\downarrow$ \\
    \midrule
    Decoding without the coarse map            & 0.628 & 0.244 & 0.295 & 0.358 & 0.249 & 2.480 \\
    Identity initialization (bilinear)         & 0.635 & 0.222 & 0.281 & 0.613 & 0.272 & 2.278 \\
    Modulation without coordinate decoder      & 0.709 & 0.364 & 0.467 & 0.615 & 0.276 & 2.236 \\
    Query-free decoding                        & 0.812 & 0.422 & 0.572 & 0.629 & 0.290 & 2.144 \\
    Full method, 4k steps                      & 0.813 & 0.424 & 0.574 & 0.630 & 0.292 & 2.141 \\
    Decoding without the crop pixels           & 0.817 & 0.436 & 0.543 & 0.621 & 0.295 & 2.126 \\
    Full method, converged                     & \textbf{0.847} & \textbf{0.478} & \textbf{0.623} & \textbf{0.638} & \textbf{0.302} & \textbf{2.068} \\
    \bottomrule
  \end{tabular}
\end{table}

\Cref{tab:ablation} decomposes the prediction rather than ranking variants against one another, since each row removes one thing the decoder reads and the columns record what that removal costs. Reconstruction alone cannot settle such a question, because \cref{sec:appendix_gate} shows that a difference invisible in cosine can still decide a readout, so every variant is carried through one readout of each kind that \cref{sec:analysis_law} distinguishes, in-context matching at both shot counts, a fitted linear probe, and per-patch depth regression under two metrics.

Three conclusions follow, and the first concerns where the content comes from. Withholding the coarse map, so that the crop pixels together with the coordinates and the query are the only inputs while every tensor shape and therefore the parameter count is left unchanged, does not merely degrade the prediction but places it below interpolation of that same map on all five readouts, at 0.358 against 0.613 \miou{} under the probe and 2.480 against 2.278 in depth error. A network of our capacity that sees the queried pixels and is told where they lie cannot reach what bilinear sampling reaches with no training at all. The wide-field encoding is therefore what supplies the content. Read together with \cref{sec:appendix_ctrl}, where the pixels the teacher sees and the student does not turn out to be worth little, this fixes what the problem actually is. The encoding of a region at the scale of the query is largely reachable from the encoding of the whole view, so the modulator has to remap that encoding under the query rather than rebuild it from the crop, which is why a glance costs a fraction of a forward pass. It does not make the prediction an upsampled coarse map, since every upsampler in \cref{tab:fewshot} reads the same two inputs and is separated from ours by the target it is fitted to rather than by the input it is given, as \cref{sec:analysis_upsamplers} argues.

The second concerns what the coordinate-conditioned decoder contributes. Replacing it by feature-wise modulation alone costs 0.104 cosine, and the readouts locate that loss precisely, since the probe falls by 0.015 \miou{} while five-shot FROST falls by 0.107. The decoder is thus not a generic improvement in feature quality, which a readout that pools many patches would have registered, but the component that makes individual patches discriminable against one another, exactly the regime in which \cref{sec:analysis_law} predicts such a component to matter.

The third concerns the query and the pixels, and reading it needs the spread between runs. A repetition of the matched 4k recipe, trained alongside the ablations, lands 0.006 from its twin in cosine and 0.021 at one-shot FROST, so differences below that are not read here. Conditioning the decoding on the point query beyond crop selection then moves no column, which confirms rather than weakens the account of \cref{sec:method_arch}. The query is not idle under that removal, since it still fixes which patches may change through the gate of \cref{eq:modulator}, the grid the prediction is rendered on, and the scale at which the target is defined. What the ablation removes is the further embedding the decoder receives, and the interface loses nothing by it, because the query addresses a region instead of shaping the features inside it. Withholding the crop pixels leaves the two depth columns and the cosine unchanged within that spread and costs 0.031 \miou{} at five-shot FROST, so that path refines the fine directions that patch matching reads rather than supplying content, and we retain it in the deployed model. Training to convergence improves every column, and the deployed model leads all six.

Two further ablations follow, a support-gate shape ablation that examines the isotropy argument of \cref{sec:method_arch} in \cref{sec:appendix_gate}, and a recursion test showing that the model stays self-consistent when its own output is fed back for a second zoom step in \cref{sec:appendix_recursive}.

\section{Changing Only the Target}
\label{sec:appendix_target}

The comparison between the student and the upsamplers changes two things at once, the architecture that produces the prediction and the target it is fitted to, so we separate them. Three models share the architecture of \cref{sec:method_arch}, the objective of \cref{eq:zoom}, the corpus of \cref{sec:setup}, and one schedule of 4k steps, and they differ only in the map their decoder is fitted to on the teacher grid. The zoom target is the teacher of \cref{eq:teacher_student}, so the zoom-target model is the full 4k model of \cref{tab:ablation}. The full-view target encodes the whole canonical frame at the magnification of the query, $1/(2(1+\beta)r)$, and samples that encoding at the coordinates of the teacher grid, so it has the pixels and the grid density of the zoom target and the field of view of the whole image, which is the kind of target the learned upsamplers of \cref{sec:related} regress. The control target is the control teacher $\Tz^{v}$ of \cref{sec:method_setting}, which narrows the field of view as the zoom target does while using only the pixels of the view. \Cref{tab:target} carries all three through the readouts of \cref{tab:fewshot,tab:regression}.

\begin{table}[htbp]
  \centering
  \footnotesize
  \setlength{\tabcolsep}{4pt}
  \caption{\textbf{Changing only the target.} Three models with the architecture, objective, corpus, and 4k-step schedule held fixed and the training target varied. The first row is the patch cosine to the zoom teacher on the held-out crops of \cref{sec:method_setting}, and the remaining rows are means over the 21 remote sensing datasets, with the bilinear and teacher columns repeating \cref{tab:fewshot,tab:regression}. Few-shot rows and the probe report \miou{}.}
  \label{tab:target}
  \begin{tabular}{@{}lccccc@{}}
    \toprule
    & & \multicolumn{3}{c}{Training target} & \\
    \cmidrule(lr){3-5}
    Evaluation & bilinear & Full view & Control & Zoom & Teacher \\
    \midrule
    Cosine to the zoom teacher $\uparrow$ & 0.635 & 0.643 & 0.828 & 0.813 & -- \\
    INSID3, 1 shot $\uparrow$  & 0.322 & 0.341 & 0.391 & 0.399 & 0.378 \\
    INSID3, 5 shots $\uparrow$ & 0.345 & 0.370 & 0.445 & 0.468 & 0.432 \\
    FROST, 1 shot $\uparrow$   & 0.174 & 0.352 & 0.368 & 0.351 & 0.379 \\
    FROST, 5 shots $\uparrow$  & 0.216 & 0.458 & 0.477 & 0.465 & 0.488 \\
    Linear probe $\uparrow$    & 0.560 & 0.567 & 0.569 & 0.574 & 0.605 \\
    Depth $\delta_1$ (linear head) $\uparrow$ & 0.297 & 0.300 & 0.324 & 0.318 & 0.311 \\
    Depth RMSE (linear head) $\downarrow$     & 2.207 & 2.177 & 2.051 & 2.076 & 2.137 \\
    \bottomrule
  \end{tabular}
\end{table}

The target decides whether the model learns a re-encoding at all. Fitted to the full-view target, the decoder reaches a patch cosine of 0.643 to the zoom teacher, barely above the 0.635 of bilinear sampling, whereas fitted to the zoom target it reaches 0.813. The decoder is not short of capacity in either case, since it fits each target closely, at cosine 0.95 to the full-view target and 0.82 and 0.86 to the other two. The targets themselves explain the gap. The full-view target lies at cosine 0.93 to bilinear interpolation of the coarse map, while the zoom and control targets lie at 0.66 and 0.69, so encoding the same field of view more densely barely changes the representation and narrowing the field of view changes it substantially.

The readouts on which the averaging law places the student above its teacher are carried by the target. Replacing the full-view target by the zoom target raises INSID3 by 0.058 \miou{} at one shot and 0.098 at five, ahead on 19 of the 21 datasets at both shot counts at Wilcoxon $p\le10^{-4}$, raises depth $\delta_1$ by 0.018 on 19 of them at $p=10^{-5}$, and lowers depth error by 0.101 on 20 at $p=2\times10^{-6}$. Only the two narrowed targets carry the student past the teacher on these readouts, on depth error for 20 and 21 of the 21 datasets against 6 for the full-view target. The control target lands with the zoom target on INSID3 and depth and stays within 0.025 of it on every row, so the benefit comes from narrowing the field of view rather than from the pixels the view lacks, which is the distinction \cref{sec:method_setting} draws.

FROST behaves differently, and the difference is informative. Our decoder fitted to the full-view target already reaches 0.352 and 0.458 \miou{} at one and five shots, far above every upsampler in \cref{tab:fewshot}, and neither narrowed target moves them by more than 0.019. Rendering each query on its own coordinate grid is therefore what makes individual patches discriminable for winner-take-all matching, in agreement with the coordinate-decoder row of \cref{tab:ablation}, and the re-encoding target supplies what the decoder renders. The two components are therefore complementary rather than interchangeable.

\Cref{tab:twoaxis} sets the two components side by side on the five datasets of \cref{tab:ablation}, removing one at a time from the full 4k model of that table, which is also the zoom-target model of \cref{tab:target}. Removing the decoder costs FROST most and leaves INSID3 almost unchanged, whereas removing the target costs the cosine and INSID3 most. Either removal also raises depth error above the teacher's 2.215, to 2.236 without the coordinate decoder and 2.239 without the zoom target, from 2.141 for the full model.

\begin{table}[htbp]
  \centering
  \footnotesize
  \setlength{\tabcolsep}{5pt}
  \caption{\textbf{Removing either component.} Change relative to the full 4k model of \cref{tab:ablation}, averaged over its five datasets, with the cosine measured as in \cref{tab:target}. A positive change in depth error is a loss.}
  \label{tab:twoaxis}
  \begin{tabular}{@{}lcccc@{}}
    \toprule
    Removed component & Cosine & FROST, 5 shots & INSID3, 1 shot & Depth RMSE \\
    \midrule
    Coordinate decoder & $-0.104$ & $-0.107$ & $-0.004$ & $+0.095$ \\
    Zoom target        & $-0.170$ & $-0.010$ & $-0.087$ & $+0.098$ \\
    \bottomrule
  \end{tabular}
\end{table}

\section{Upsamplers Below the Coarse Map}
\label{sec:appendix_upsamplers}

Under the matching readouts of \cref{tab:fewshot} several upsamplers land below the plain coarse map, which invites the suspicion that our ports disadvantage them, and two observations rule that out. The effect is confined to one readout family, since in \cref{tab:fewshot} most of the same learned upsamplers improve on the coarse map under prototype classifiers and linear probes, which is the regime they are normally evaluated in. And it has the mechanism the averaging law already supplies. An interpolated vector on a boundary is a blend of the tokens on either side, and whitening rescales exactly the low-variance directions in which such blends differ from real features. A winner-take-all match then has to commit to one support patch, whereas a readout that pools many patches absorbs the blend. Interpolation therefore introduces blended vectors in proportion to how much fine structure an image holds, which is why the cost is largest in remote sensing and why iSAID, whose objects are the smallest in the suite, is where no upsampler escapes it. FeatSharp is the exception on the 21-dataset means, improving on the coarse map under all four matching readouts, and it fits the same account, since part of what it fuses is a re-encoding of image tiles rather than an interpolation of the coarse map.

\section{NYUv2 with Real Ground Truth}
\label{sec:appendix_nyuv2}

\begin{table}[t]
  \centering
  \scriptsize
  \setlength{\tabcolsep}{2.4pt}
  \caption{\textbf{NYUv2 with real ground truth.} An indoor benchmark whose annotations are measured rather than estimated. Depth uses real metric depth in meters, normals are computed from ground-truth depth, and segmentation uses the forty-class labels. Ours (main) is the model used throughout the paper, trained on the aerial pool with COCO photographs mixed in, and Ours (aerial) is the variant trained on the aerial pool alone, which has therefore never seen an indoor or photographic scene. Few-shot segmentation rows report \miou{}, where higher is better, and bold marks the best source excluding the teacher.}
  \label{tab:nyuv2}
  \begin{tabular}{@{}lcccccccccc@{}}
    \toprule
    Evaluation & Shots & bilinear & FeatUp & NAF & AnyUp & JAFAR & FeatSharp & Ours (aerial) & Ours (main) & Teacher \\
    \midrule
    \multirow{2}{*}{Prototype} & 1 & \textbf{0.374} & 0.373 & 0.371 & 0.348 & 0.366 & 0.342 & 0.276 & 0.335 & 0.368 \\
     & 5 & 0.505 & \textbf{0.508} & 0.503 & 0.460 & 0.502 & 0.454 & 0.381 & 0.461 & 0.509 \\
    \multirow{2}{*}{INSID3} & 1 & 0.394 & \textbf{0.407} & 0.375 & 0.315 & 0.369 & 0.343 & 0.366 & \textbf{0.407} & 0.362 \\
     & 5 & 0.420 & 0.407 & 0.398 & 0.311 & 0.412 & 0.335 & 0.447 & \textbf{0.488} & 0.404 \\
    \multirow{2}{*}{FROST} & 1 & 0.188 & 0.179 & 0.180 & 0.158 & 0.193 & 0.142 & \textbf{0.331} & 0.324 & 0.309 \\
     & 5 & 0.244 & 0.229 & 0.213 & 0.165 & 0.176 & 0.178 & 0.444 & \textbf{0.467} & 0.428 \\
    \midrule
    Linear probe \miou{} $\uparrow$ & -- & 0.398 & 0.384 & \textbf{0.406} & 0.375 & 0.394 & 0.354 & 0.352 & 0.377 & 0.363 \\
    Trained decoder \miou{} $\uparrow$ & -- & 0.411 & \textbf{0.416} & 0.402 & 0.402 & 0.398 & 0.375 & 0.372 & 0.385 & 0.361 \\
    Real depth $\delta_1$ $\uparrow$ & -- & 0.199 & 0.199 & 0.198 & 0.198 & 0.199 & 0.199 & \textbf{0.259} & 0.227 & 0.218 \\
    Real depth RMSE (m) $\downarrow$ & -- & 1.954 & 1.940 & 1.953 & 1.938 & 1.924 & 1.941 & \textbf{1.589} & 1.763 & 1.898 \\
    Real normal below $11.25^{\circ}$ (\%) $\uparrow$ & -- & 7.32 & 7.43 & 7.43 & 7.13 & 7.48 & 7.14 & 7.19 & \textbf{7.50} & 7.19 \\
    Retrieval precision at 1 $\uparrow$ & -- & 0.517 & 0.512 & \textbf{0.524} & 0.497 & 0.492 & 0.440 & 0.358 & 0.447 & 0.462 \\
    CAM average gain $\uparrow$ & -- & 23.4 & 24.7 & 24.1 & 20.8 & 23.5 & 26.8 & \textbf{34.4} & 34.1 & 21.8 \\
    \bottomrule
  \end{tabular}
\end{table}

\Cref{tab:nyuv2} gives the complete indoor results, and three observations matter. First, the per-patch advantage over the teacher survives real ground truth. Both variants improve metric depth over the teacher, from $\delta_1$ of 0.218 and 1.898 meters of error to 0.227 and 1.763 for the main model and to 0.259 and 1.589 for the aerial-only variant, and both lead the teacher under FROST segmentation on the forty real classes. The same holds for the pseudo-ground-truth depth of \cref{tab:regression}, so the depth conclusion does not depend on the target being estimated. Second, fitted and pooled readouts pay a visible cross-domain tax when photographs are absent from training, which mixing COCO into the corpus largely removes, consistent with pooled statistics being the component most sensitive to domain shift. Third, real surface normals do not separate the sources, since every source lies between 38.4 and 40.2 degrees of mean angular error and within four tenths of a point in the fraction of accurate normals, so we report normals for completeness and exclude them from every claim.

\section{Natural-Image Suite}
\label{sec:appendix_natural}

\begin{table}[t]
  \centering
  \footnotesize
  \setlength{\tabcolsep}{3.4pt}
  \caption{\textbf{Transfer beyond remote sensing.} Means over VOC, ADE20K, COCO-Stuff, and NYUv2. Ours (aerial) is the aerial-pool variant and bold marks the best source excluding the teacher.}
  \label{tab:crossdomain}
  \begin{tabular}{@{}lccccccccc@{}}
    \toprule
    Evaluation & bilinear & FeatUp & NAF & AnyUp & JAFAR & FeatSharp & \begin{tabular}[b]{@{}c@{}}Ours\\(aerial)\end{tabular} & \begin{tabular}[b]{@{}c@{}}Ours\\(main)\end{tabular} & Teacher \\
    \midrule
    FROST, 1 shot \miou{} $\uparrow$       & 0.229 & 0.212 & 0.217 & 0.200 & 0.207 & 0.208 & 0.399 & \textbf{0.402} & 0.353 \\
    FROST, 5 shots \miou{} $\uparrow$      & 0.278 & 0.242 & 0.250 & 0.197 & 0.203 & 0.199 & 0.572 & \textbf{0.575} & 0.463 \\
    INSID3, 1 shot \miou{} $\uparrow$      & 0.440 & 0.438 & 0.443 & 0.418 & 0.428 & 0.401 & 0.426 & \textbf{0.470} & 0.408 \\
    INSID3, 5 shots \miou{} $\uparrow$     & 0.492 & 0.479 & 0.455 & 0.417 & 0.465 & 0.446 & 0.508 & \textbf{0.541} & 0.404 \\
    Depth $\delta_1$ (linear) $\uparrow$   & 0.212 & 0.212 & 0.213 & 0.211 & 0.213 & 0.211 & \textbf{0.232} & 0.226 & 0.219 \\
    CAM average gain $\uparrow$            & 14.5 & 15.8 & 14.8 & 12.9 & 14.6 & 16.0 & \textbf{25.3} & 24.1 & 14.1 \\
    Linear probe \miou{} $\uparrow$        & 0.316 & 0.316 & \textbf{0.320} & 0.309 & 0.315 & 0.290 & 0.246 & 0.274 & 0.281 \\
    \bottomrule
  \end{tabular}
\end{table}

\begin{table}[t]
  \centering
  \footnotesize
  \setlength{\tabcolsep}{2.7pt}
  \caption{\textbf{Natural-image suite.} Results averaged over PASCAL VOC, ADE20K, and COCO-Stuff. Ours (main) is the model used throughout the paper, whose corpus mixes COCO photographs into the aerial pool, and Ours (aerial) is the variant trained on the aerial pool alone and therefore evaluated fully out of domain, and every few-shot classifier is reported at both shot counts. Few-shot segmentation rows report \miou{}, where higher is better. Bold marks the best source excluding the teacher.}
  \label{tab:natural}
  \begin{tabular}{@{}lcccccccccc@{}}
    \toprule
    Evaluation & Shots & bilinear & FeatUp & NAF & AnyUp & JAFAR & FeatSharp & \begin{tabular}[b]{@{}c@{}}Ours\\(aerial)\end{tabular} & \begin{tabular}[b]{@{}c@{}}Ours\\(main)\end{tabular} & Teacher \\
    \midrule
    \multirow{2}{*}{Prototype} & 1 & 0.478 & 0.476 & \textbf{0.482} & 0.455 & 0.478 & 0.461 & 0.373 & 0.454 & 0.477 \\
     & 5 & 0.615 & 0.616 & \textbf{0.631} & 0.607 & 0.626 & 0.602 & 0.527 & 0.612 & 0.636 \\
    \multirow{2}{*}{Self-support} & 1 & 0.502 & 0.502 & \textbf{0.505} & 0.458 & 0.493 & 0.470 & 0.358 & 0.469 & 0.496 \\
     & 5 & 0.660 & 0.645 & \textbf{0.670} & 0.641 & 0.667 & 0.629 & 0.542 & 0.629 & 0.662 \\
    \multirow{2}{*}{FSSDINO} & 1 & 0.487 & 0.479 & \textbf{0.489} & 0.471 & 0.484 & 0.462 & 0.358 & 0.435 & 0.458 \\
     & 5 & 0.627 & 0.620 & \textbf{0.637} & 0.624 & 0.634 & 0.597 & 0.510 & 0.611 & 0.617 \\
    \multirow{2}{*}{INSID3} & 1 & 0.455 & 0.448 & 0.465 & 0.453 & 0.448 & 0.420 & 0.446 & \textbf{0.491} & 0.424 \\
     & 5 & 0.516 & 0.504 & 0.474 & 0.453 & 0.482 & 0.483 & 0.529 & \textbf{0.559} & 0.404 \\
    \multirow{2}{*}{FROST} & 1 & 0.243 & 0.223 & 0.229 & 0.213 & 0.212 & 0.230 & 0.422 & \textbf{0.428} & 0.368 \\
     & 5 & 0.289 & 0.247 & 0.263 & 0.207 & 0.212 & 0.206 & \textbf{0.614} & 0.611 & 0.475 \\
    \midrule
    Linear probe \miou{} $\uparrow$ & -- & 0.288 & \textbf{0.293} & 0.292 & 0.287 & 0.289 & 0.269 & 0.211 & 0.240 & 0.254 \\
    Depth $\delta_1$ (linear) $\uparrow$ & -- & 0.217 & 0.217 & 0.218 & 0.215 & 0.218 & 0.215 & 0.223 & \textbf{0.226} & 0.220 \\
    CAM average gain $\uparrow$ & -- & 11.5 & 12.8 & 11.7 & 10.3 & 11.6 & 12.5 & \textbf{22.2} & 20.7 & 11.6 \\
    \bottomrule
  \end{tabular}
\end{table}

\Cref{tab:natural} extends the domain-transfer summary of the main paper. The per-patch identity transfers, since even the aerial-only variant beats the teacher under FROST on photographs it has never seen, while pooled and fitted readouts show the cross-domain tax that including photographs removes. Mixing weak-domain samples into the corpus is therefore a positive training lever that costs nothing measurable in domain, which is why the model used throughout the paper is trained on the mixed corpus.

The residual pattern on photographs is the headroom relation of \cref{sec:analysis_upsamplers} rather than a domain failure, and the teacher makes this visible because it is the ceiling of what any re-encoding can deliver. Averaged over the eleven segmentation readouts of each benchmark, the teacher exceeds bilinear interpolation on 8 of 11 readouts on ADE20K but on only 4 of 11 on VOC and 3 of 11 on COCO-Stuff, whose objects commonly occupy a large part of the frame and are therefore already resolved by the wide-field encoding. Our margins follow that ceiling. Across the 33 dataset-by-readout pairs the correlation between the teacher-minus-bilinear headroom and our gain over bilinear is 0.78, matching the 0.82 measured on remote sensing. Splitting the pairs by the sign of the headroom gives $+0.103$ \miou{} mean gain on the fifteen pairs where re-encoding helps against $-0.023$ on the eighteen where it does not. The distance to the teacher, in contrast, is domain independent. On the prototype-style and probe readouts, the family the averaging law places on the teacher's side, our model sits 0.022 \miou{} below the teacher on the natural suite and 0.032 below it on the same readouts in remote sensing. The headroom of those readouts meanwhile falls from $+0.053$ in remote sensing to $-0.008$ on photographs, and our standing against bilinear falls with it by 0.051. The apparent weakness on photographs is therefore a property of what the benchmarks leave to recover rather than of how well the modulator predicts a re-encoding, and it locates the interface where it belongs, on imagery whose structures are small relative to the field of view.

\label{sec:appendix_tab_natural}
The three tables of this section report each of them separately, with the same sources as well as a trained decoder and patch retrieval that the averaged table omits, so that the behavior on photographs can be read per dataset, and the two student variants are named as in \cref{tab:natural}.

\begin{table}[htbp]
  \centering
  \footnotesize
  \setlength{\tabcolsep}{3pt}
  \caption{\textbf{PASCAL VOC.} Per-readout results with the sources of \cref{tab:natural}, where every segmentation row reports \miou{}.}
  \label{tab:app_nat_voc}
  \begin{tabular}{@{}lccccccccc@{}}
    \toprule
    Evaluation & bilinear & FeatUp & NAF & AnyUp & JAFAR & FeatSharp & \begin{tabular}[b]{@{}c@{}}Ours\\(aerial)\end{tabular} & \begin{tabular}[b]{@{}c@{}}Ours\\(main)\end{tabular} & Teacher \\
    \midrule
    Prototype, 1 shot & 0.687 & 0.680 & 0.697 & 0.675 & \textbf{0.705} & 0.674 & 0.483 & 0.635 & 0.667 \\
    Prototype, 5 shots & 0.748 & 0.727 & \textbf{0.774} & 0.756 & \textbf{0.774} & 0.725 & 0.581 & 0.730 & 0.732 \\
    Self-support, 1 shot & 0.668 & 0.658 & \textbf{0.681} & 0.638 & 0.675 & 0.630 & 0.416 & 0.627 & 0.635 \\
    Self-support, 5 shots & 0.805 & 0.781 & \textbf{0.815} & 0.795 & 0.806 & 0.760 & 0.648 & 0.790 & 0.821 \\
    FSSDINO, 1 shot & 0.685 & 0.672 & 0.701 & 0.689 & \textbf{0.710} & 0.659 & 0.468 & 0.612 & 0.636 \\
    FSSDINO, 5 shots & 0.744 & 0.726 & \textbf{0.766} & 0.754 & 0.765 & 0.708 & 0.598 & 0.746 & 0.752 \\
    INSID3, 1 shot & 0.565 & 0.543 & 0.604 & \textbf{0.666} & 0.592 & 0.521 & 0.496 & 0.542 & 0.437 \\
    INSID3, 5 shots & \textbf{0.601} & 0.545 & 0.430 & 0.553 & 0.542 & 0.556 & 0.586 & 0.558 & 0.416 \\
    FROST, 1 shot & 0.231 & 0.202 & 0.221 & 0.213 & 0.203 & 0.294 & 0.550 & \textbf{0.560} & 0.406 \\
    FROST, 5 shots & 0.238 & 0.146 & 0.230 & 0.118 & 0.144 & 0.147 & \textbf{0.701} & 0.653 & 0.393 \\
    Linear probe & 0.531 & 0.549 & 0.538 & \textbf{0.558} & 0.542 & 0.504 & 0.377 & 0.428 & 0.447 \\
    Trained decoder & 0.495 & 0.491 & \textbf{0.532} & 0.494 & 0.529 & 0.445 & 0.435 & 0.483 & 0.467 \\
    Depth $\delta_1$ (linear) & 0.231 & 0.231 & 0.233 & 0.231 & 0.233 & 0.231 & 0.223 & \textbf{0.235} & 0.231 \\
    Retrieval precision at 1 & 0.744 & \textbf{0.750} & 0.732 & 0.719 & 0.713 & 0.654 & 0.443 & 0.586 & 0.663 \\
    CAM gain & 8.9 & 9.8 & 8.7 & 7.6 & 8.4 & 9.3 & \textbf{16.7} & 12.6 & 9.6 \\
    \bottomrule
  \end{tabular}
\end{table}

\begin{table}[htbp]
  \centering
  \footnotesize
  \setlength{\tabcolsep}{3pt}
  \caption{\textbf{ADE20K.} Per-readout results with the sources of \cref{tab:natural}, where every segmentation row reports \miou{}.}
  \label{tab:app_nat_ade20k}
  \begin{tabular}{@{}lccccccccc@{}}
    \toprule
    Evaluation & bilinear & FeatUp & NAF & AnyUp & JAFAR & FeatSharp & \begin{tabular}[b]{@{}c@{}}Ours\\(aerial)\end{tabular} & \begin{tabular}[b]{@{}c@{}}Ours\\(main)\end{tabular} & Teacher \\
    \midrule
    Prototype, 1 shot & 0.341 & 0.338 & 0.338 & 0.297 & 0.331 & 0.321 & 0.300 & \textbf{0.342} & 0.369 \\
    Prototype, 5 shots & 0.530 & 0.542 & 0.539 & 0.500 & 0.530 & 0.528 & 0.519 & \textbf{0.555} & 0.593 \\
    Self-support, 1 shot & \textbf{0.406} & 0.400 & 0.398 & 0.319 & 0.380 & 0.361 & 0.323 & 0.385 & 0.427 \\
    Self-support, 5 shots & 0.563 & 0.548 & \textbf{0.577} & 0.534 & 0.574 & 0.543 & 0.493 & 0.538 & 0.585 \\
    FSSDINO, 1 shot & \textbf{0.362} & 0.348 & 0.345 & 0.320 & 0.334 & 0.328 & 0.286 & 0.320 & 0.350 \\
    FSSDINO, 5 shots & 0.568 & 0.556 & \textbf{0.572} & 0.538 & 0.555 & 0.536 & 0.464 & 0.528 & 0.536 \\
    INSID3, 1 shot & 0.378 & 0.387 & 0.363 & 0.306 & 0.338 & 0.364 & 0.440 & \textbf{0.476} & 0.452 \\
    INSID3, 5 shots & 0.435 & 0.458 & 0.457 & 0.383 & 0.461 & 0.414 & 0.519 & \textbf{0.564} & 0.400 \\
    FROST, 1 shot & 0.283 & 0.249 & 0.249 & 0.232 & 0.232 & 0.220 & 0.352 & \textbf{0.368} & 0.395 \\
    FROST, 5 shots & 0.350 & 0.345 & 0.337 & 0.308 & 0.312 & 0.283 & 0.587 & \textbf{0.600} & 0.570 \\
    Linear probe & 0.175 & 0.169 & \textbf{0.177} & 0.154 & 0.171 & 0.158 & 0.136 & 0.157 & 0.185 \\
    Trained decoder & \textbf{0.178} & \textbf{0.178} & 0.172 & 0.158 & 0.166 & 0.172 & 0.148 & 0.162 & 0.177 \\
    Depth $\delta_1$ (linear) & 0.211 & 0.211 & 0.211 & 0.209 & 0.212 & 0.208 & \textbf{0.224} & \textbf{0.224} & 0.215 \\
    Retrieval precision at 1 & 0.347 & \textbf{0.351} & 0.346 & 0.278 & 0.306 & 0.293 & 0.246 & 0.306 & 0.338 \\
    CAM gain & 16.8 & 17.9 & 17.1 & 15.5 & 17.4 & 18.1 & 31.1 & \textbf{31.6} & 15.5 \\
    \bottomrule
  \end{tabular}
\end{table}

\begin{table}[htbp]
  \centering
  \footnotesize
  \setlength{\tabcolsep}{3pt}
  \caption{\textbf{COCO-Stuff.} Per-readout results with the sources of \cref{tab:natural}, where every segmentation row reports \miou{}.}
  \label{tab:app_nat_cocostuff}
  \begin{tabular}{@{}lccccccccc@{}}
    \toprule
    Evaluation & bilinear & FeatUp & NAF & AnyUp & JAFAR & FeatSharp & \begin{tabular}[b]{@{}c@{}}Ours\\(aerial)\end{tabular} & \begin{tabular}[b]{@{}c@{}}Ours\\(main)\end{tabular} & Teacher \\
    \midrule
    Prototype, 1 shot & 0.405 & 0.409 & \textbf{0.411} & 0.394 & 0.400 & 0.389 & 0.335 & 0.385 & 0.395 \\
    Prototype, 5 shots & 0.568 & 0.579 & \textbf{0.580} & 0.565 & 0.575 & 0.554 & 0.482 & 0.549 & 0.584 \\
    Self-support, 1 shot & 0.430 & \textbf{0.450} & 0.435 & 0.418 & 0.425 & 0.418 & 0.335 & 0.394 & 0.425 \\
    Self-support, 5 shots & 0.611 & 0.607 & 0.620 & 0.593 & \textbf{0.621} & 0.583 & 0.486 & 0.560 & 0.579 \\
    FSSDINO, 1 shot & 0.415 & 0.418 & \textbf{0.419} & 0.405 & 0.408 & 0.400 & 0.319 & 0.372 & 0.388 \\
    FSSDINO, 5 shots & 0.570 & 0.579 & 0.572 & 0.580 & \textbf{0.582} & 0.548 & 0.468 & 0.560 & 0.564 \\
    INSID3, 1 shot & 0.422 & 0.414 & 0.429 & 0.386 & 0.413 & 0.375 & 0.401 & \textbf{0.454} & 0.383 \\
    INSID3, 5 shots & 0.512 & 0.508 & 0.537 & 0.422 & 0.444 & 0.479 & 0.481 & \textbf{0.556} & 0.397 \\
    FROST, 1 shot & 0.216 & 0.218 & 0.217 & 0.195 & 0.201 & 0.177 & \textbf{0.364} & 0.357 & 0.304 \\
    FROST, 5 shots & 0.280 & 0.249 & 0.221 & 0.196 & 0.179 & 0.189 & 0.553 & \textbf{0.582} & 0.462 \\
    Linear probe & 0.159 & \textbf{0.162} & 0.160 & 0.149 & 0.153 & 0.144 & 0.120 & 0.135 & 0.131 \\
    Trained decoder & \textbf{0.164} & 0.150 & 0.157 & 0.143 & 0.157 & 0.150 & 0.146 & 0.143 & 0.130 \\
    Depth $\delta_1$ (linear) & 0.209 & 0.209 & 0.210 & 0.206 & 0.209 & 0.206 & \textbf{0.222} & 0.220 & 0.213 \\
    Retrieval precision at 1 & 0.311 & \textbf{0.330} & 0.309 & 0.288 & 0.282 & 0.268 & 0.201 & 0.259 & 0.264 \\
    CAM gain & 8.9 & 10.6 & 9.4 & 7.8 & 8.9 & 9.9 & \textbf{18.9} & 17.8 & 9.7 \\
    \bottomrule
  \end{tabular}
\end{table}

\section{SPair-71k Correspondence}
\label{sec:appendix_spair}

\begin{table}[htbp]
  \centering
  \footnotesize
  \setlength{\tabcolsep}{6pt}
  \caption{\textbf{SPair-71k correspondence.} Measured on 360 test pairs as the percentage of correct keypoints (PCK) at thresholds of 0.05, 0.10, and 0.15 of the bounding-box size.}
  \label{tab:spair}
  \begin{tabular}{@{}lccc@{}}
    \toprule
    Source & PCK 0.05 & PCK 0.10 & PCK 0.15 \\
    \midrule
    lowres     & 0.402 & 0.582 & 0.676 \\
    bilinear   & 0.428 & \textbf{0.597} & \textbf{0.679} \\
    JBU        & 0.268 & 0.491 & 0.608 \\
    FeatUp     & 0.399 & 0.576 & 0.670 \\
    NAF        & 0.386 & 0.558 & 0.653 \\
    AnyUp      & 0.270 & 0.460 & 0.576 \\
    JAFAR      & 0.313 & 0.499 & 0.604 \\
    FeatSharp  & 0.336 & 0.527 & 0.627 \\
    Ours (aerial) & 0.306 & 0.448 & 0.540 \\
    Ours (main)   & 0.418 & 0.569 & 0.656 \\
    Teacher    & \textbf{0.464} & 0.583 & 0.652 \\
    \bottomrule
  \end{tabular}
\end{table}

\Cref{tab:spair} shows single-vector nearest-neighbor correspondence, a readout with no averaging on either side of the match. As the averaging law predicts, plain bilinear features are the strongest source at the two looser thresholds, and only the teacher improves on them at the strictest one. Every learned upsampler falls below bilinear as well, so this is a property of the task rather than a weakness specific to our student, which itself lands within 0.010 of bilinear at the strictest threshold once photographs are part of its corpus.

\section{Support-Gate Shape Ablation}
\label{sec:appendix_gate}

\begin{table}[htbp]
  \centering
  \footnotesize
  \setlength{\tabcolsep}{6pt}
  \caption{\textbf{Support-gate shape ablation.} Disc against box support gates under the same recipe, reported as FROST one-shot \miou{} on four datasets. The fine-tuned row initializes the box-gate model from the disc-gate weights before retraining with the box objective, and bold marks the best of the three gates.}
  \label{tab:gate}
  \begin{tabular}{@{}lccccc@{}}
    \toprule
    Gate & LoveDA & iSAID & SpaceNet2 & VOC & Mean \\
    \midrule
    bilinear              & 0.229 & 0.217 & 0.049 & 0.231 & 0.181 \\
    Disc (deployed)       & \textbf{0.408} & 0.361 & \textbf{0.407} & \textbf{0.560} & \textbf{0.434} \\
    Box                   & 0.311 & 0.360 & 0.196 & 0.349 & 0.304 \\
    Box, fine-tuned       & 0.325 & \textbf{0.362} & 0.238 & 0.357 & 0.321 \\
    Teacher               & 0.356 & 0.454 & 0.318 & 0.406 & 0.384 \\
    \bottomrule
  \end{tabular}
\end{table}

\begin{figure}[htbp]
  \centering
  \includegraphics[width=0.62\linewidth]{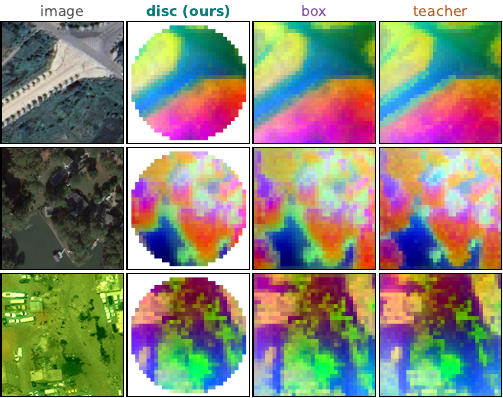}
  \caption{\textbf{Support-gate shape ablation.} Feature panels share a joint PCA per row with the teacher, and the disc output is masked white outside its support. The box model is a valid re-encoder that covers the full crop, but its per-patch discriminative sharpness at the center is slightly lower, which matching readouts amplify, as \cref{tab:gate} quantifies.}
  \label{fig:gate}
\end{figure}

The disc support of \cref{sec:method_arch} is the only rotation-invariant choice, but an axis-aligned box has one practical advantage, since it covers the decoded crop exactly and therefore tiles a whole image without leaving gaps. We accordingly train the box variant under the same recipe and measure what isotropy is worth. The box takes the multiplier $\kappa=1+\beta$ that makes it coincide with $B(q)$, so replacing the disc by it supervises 39 percent more area with the same 9.2M parameters. \Cref{tab:gate} shows the consequence. Under a fitted linear probe the two gates are equivalent, at 0.523 \miou{} for the disc against 0.522 for the box averaged over the same four datasets, but under winner-take-all matching readouts the box gate loses 0.130 \miou{} on average and drops below the teacher. Diagnostics locate the cause at the center of the support rather than at its rim. Averaged over the four datasets, the box model loses 0.0017 cosine to the teacher at the center while gaining 0.0004 at the rim. After whitening the features with fixed statistics the central loss doubles to 0.0033 while the rim still gains, so the deficit sits in low-variance discriminative directions rather than in the extra area the box has to cover. The whitening-based candidate voting of FROST and INSID3 reads exactly that axis and amplifies it, while prototype-averaging readouts cancel it, which is the averaging law operating inside the few-shot family itself. Fine-tuning the box model from the disc weights recovers only an eighth of the deficit and still trails the teacher, so the loss is intrinsic to the box objective, which dilutes the central gradient share across the harder corners, rather than an optimization artifact. \Cref{fig:gate} compares the two students visually.

\begin{figure}[htbp]
  \centering
  \includegraphics[width=0.72\linewidth]{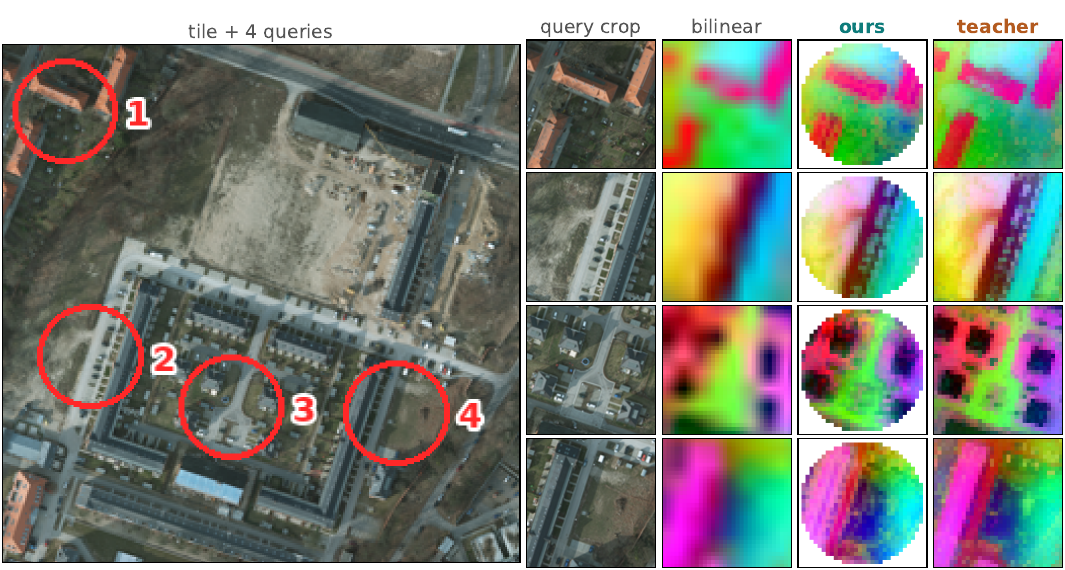}
  \caption{\textbf{Interactive demonstration.} Point queries placed on one large aerial tile, each of them served by the single backbone pass that encoded the tile and decoded at the cost reported in \cref{tab:efficiency}. PCA colors are joint per row, and feature change is confined to the query support.}
  \label{fig:demo}
\end{figure}

\section{Small-Object Detection}
\label{sec:appendix_detection}

Segmentation and depth reward predictions that are smooth over a region, so on their own they cannot rule out that the gains of the student come from a better interpolation of the coarse map. An object smaller than one patch of the coarse map has no token of its own, which makes locating it, and separating it from a neighbor in the same patch, hardest for features interpolated from that map. We therefore evaluate box detection on iSAID~\citep{zamir2019isaid}, whose fifteen categories include vehicles, ships, and storage tanks, and on the buildings of xView2~\citep{gupta2019creating}. Every scene is a $1024^2$ frame encoded as a $512^2$ view, so one patch of the coarse map covers 32 frame pixels and the small objects of the COCO convention~\citep{lin2014microsoft}, whose area is below $32^2$ pixels, are exactly the objects smaller than one patch. The evaluation scenes are the 2{,}047 non-overlapping $1024^2$ tiles of the iSAID validation images and the 933 pre-disaster images of the xView2 test split, neither of which is in the training corpus, and each scene receives two queries from the evaluation sampler of \cref{sec:setup}. Small objects make up 85 percent of the 16{,}280 iSAID objects and 51 percent of the 9{,}935 xView2 buildings whose centers lie in a support.

For every source, a detection head is fitted on the $32\times32$ crop grid from the features alone, without access to the pixels. Two $3\times3$ convolutions with group normalization feed a heatmap of object centers for each class, trained like the center keypoint heatmap of CenterNet~\citep{duan2019centernet}, together with the offset of the center and the logarithm of the box size at each cell. The heads are fitted on 3{,}000 further scenes of each dataset, tiles of the iSAID training images and pre-disaster images of the xView2 tier3 split, with the same crops, schedule, and learning-rate grid for every source, and the learning rate and the epoch are chosen for each source separately on a held-out tenth of those scenes. A second head replaces the convolutions by a single linear layer at each cell. \Cref{tab:detection} reports the COCO box average precision (AP) of the convolutional head over the objects whose center lies in the support, averaged over three seeds. The evaluation is a controlled probe of the localization each source carries rather than an optimized detector, so absolute values are modest for every source and the comparison is between sources under one head and one set of query crops.

\begin{table}[htbp]
  \centering
  \footnotesize
  \setlength{\tabcolsep}{4pt}
  \caption{\textbf{Small-object detection.} COCO box AP ($\times 100$) of a detection head fitted on each source, over the objects whose center lies in the support, averaged over three seeds. AP$_{50}$ counts a detection as correct at an intersection over union of 0.5, small objects have an area below $32^2$ frame pixels and are therefore smaller than one patch of the coarse map, and the shared column keeps the objects whose nearest neighbor lies within one coarse patch. Bold marks the best source other than the two teachers, which re-encode every query.}
  \label{tab:detection}
  \begin{tabular}{@{}lcccccccc@{}}
    \toprule
    & \multicolumn{4}{c}{iSAID} & \multicolumn{4}{c}{xView2 buildings} \\
    \cmidrule(lr){2-5} \cmidrule(l){6-9}
    Source & AP & AP$_{50}$ & Small & Shared & AP & AP$_{50}$ & Small & Shared \\
    \midrule
    bilinear        & 3.2 & 11.4 & 0.3 & 1.1 & 2.4 & 9.5 & 0.3 & 0.2 \\
    JBU             & 1.5 & 6.3 & 0.3 & 0.4 & 0.7 & 2.9 & 0.3 & 0.2 \\
    FeatUp          & 3.0 & 10.8 & 0.2 & 0.6 & 1.3 & 5.5 & 0.3 & 0.1 \\
    NAF             & 2.8 & 11.5 & 0.7 & 0.9 & 3.3 & 13.1 & 0.9 & 0.6 \\
    AnyUp           & 2.2 & 9.2 & 0.7 & 1.1 & 3.0 & 12.3 & 1.2 & 0.8 \\
    JAFAR           & 2.7 & 10.3 & 0.7 & 0.7 & 3.7 & 14.4 & 1.0 & 0.7 \\
    FeatSharp       & 3.8 & 13.9 & 0.7 & 1.0 & 6.5 & 23.4 & 1.2 & 1.2 \\
    Ours            & \textbf{5.6} & \textbf{19.9} & \textbf{1.5} & \textbf{2.0} & \textbf{7.5} & \textbf{26.2} & \textbf{3.1} & \textbf{2.6} \\
    \midrule
    Control teacher & 8.3 & 25.4 & 3.3 & 3.4 & 10.5 & 32.8 & 4.7 & 4.1 \\
    Teacher         & 9.0 & 28.1 & 3.4 & 4.2 & 10.5 & 33.8 & 4.8 & 4.1 \\
    \bottomrule
  \end{tabular}
\end{table}

Bilinear sampling of the coarse map, from which the student starts, finds almost none of the small objects, whereas the student reaches 1.5 and 3.1 AP on them from the same map, more than twice the best upsampler. A paired bootstrap over scenes places the 95 percent interval of this difference above zero against each upsampler on both datasets, in each of the three seeds and with either head. Over all objects the ratio to the best upsampler stays below 1.5, so the lead grows as the objects shrink below the coarse grid, and it remains at least 1.7 on the objects whose nearest neighbor lies within one coarse patch, 79 and 51 percent of all objects, where one token of the coarse map covers both. The linear head keeps the order, with a small-object AP of 0.8 against at most 0.2 for an upsampler on iSAID and 1.4 against 0.4 on xView2, so the ranking does not come from the capacity of the head. On small objects the student closes roughly 40 and 60 percent of the gap between bilinear sampling and the teacher without a backbone pass per query, and the control teacher of \cref{sec:appendix_ctrl}, which re-encodes the pixels of the view alone, lies within 0.2 AP of the teacher there, so what remains of the gap is re-encoding rather than resolution.

\section{Recursive Zoom}
\label{sec:appendix_recursive}

\begin{figure}[t]
  \centering
  \includegraphics[width=\linewidth]{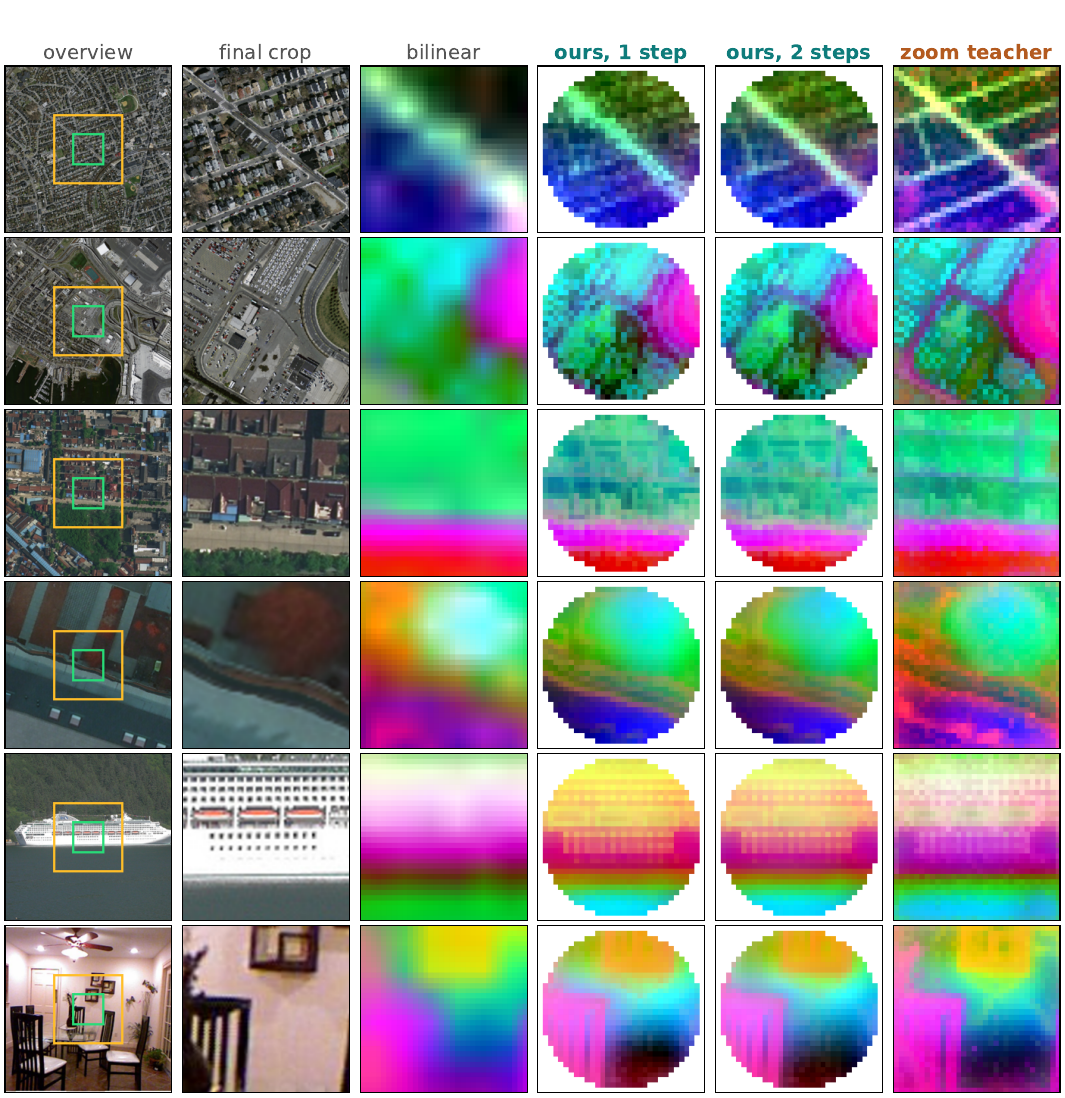}
  \caption{\textbf{Recursive zoom.} The student's first zoom output is fed back to the same model as a new global feature map, and a second zoom into a central subregion is decoded from it. Columns show the overview with the first-step region in yellow and the second-step region in green, the crop of the final region, bilinear features, the direct one-step zoom to the final region, the recursive two-step zoom, and the true teacher re-encoding. Joint PCA colors are shared within each row and the region outside the disc of the query support of our outputs is masked white. Rows span aerial and satellite scenes, a natural image, and an indoor scene.}
  \label{fig:recursive}
\end{figure}

\Cref{fig:recursive} probes self-consistency under recursion. Decoding a second zoom step from the student's own first-step output produces features nearly indistinguishable from the direct one-step zoom to the same final region, and both recover the teacher's structure while removing its speckle, so the student's outputs are valid inputs for further zooming and hierarchical or iterative use does not degrade them.

\section{Additional Qualitative Comparisons}
\label{sec:appendix_gallery}

\begin{figure}[t]
  \centering
  \includegraphics[width=\linewidth]{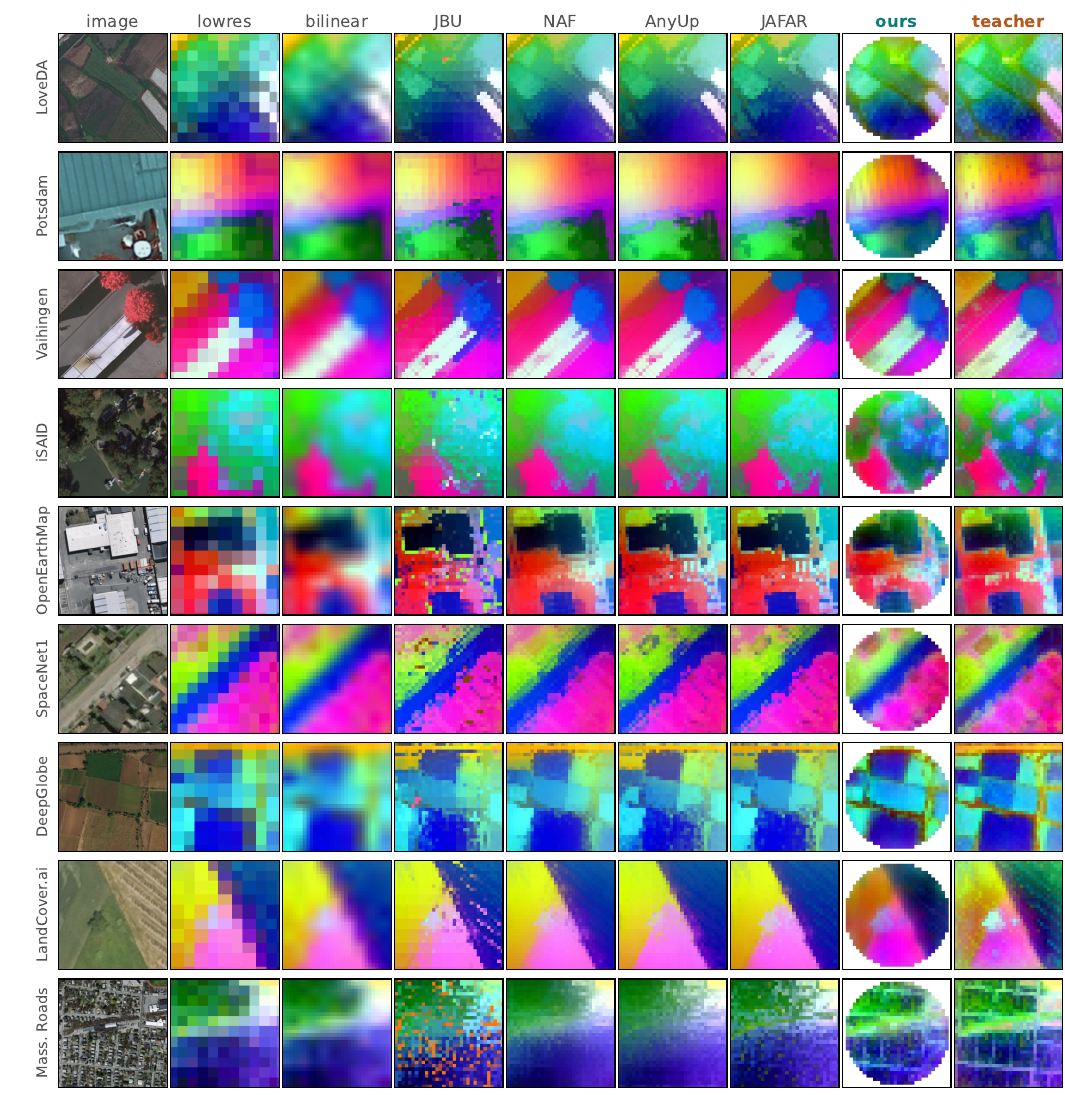}
  \caption{\textbf{Qualitative gallery, overhead imagery.} Joint PCA of patch features for one query crop per dataset across nine satellite and aerial benchmarks, computed jointly over the eight sources shown so that colors are comparable within a row. The teacher column is the zoom re-encoding. Only the two re-encoding columns recover structure absent from the coarse map, such as the road crossing on Potsdam, the agricultural field grid on DeepGlobe, and the street grid on Massachusetts Roads, while our prediction additionally removes the teacher's high-frequency speckle. Feature change is confined to the query support, and the region outside that disc, which our method leaves unchanged by construction, is masked white for clarity.}
  \label{fig:gallery_rs}
\end{figure}

\begin{figure}[t]
  \centering
  \includegraphics[width=\linewidth]{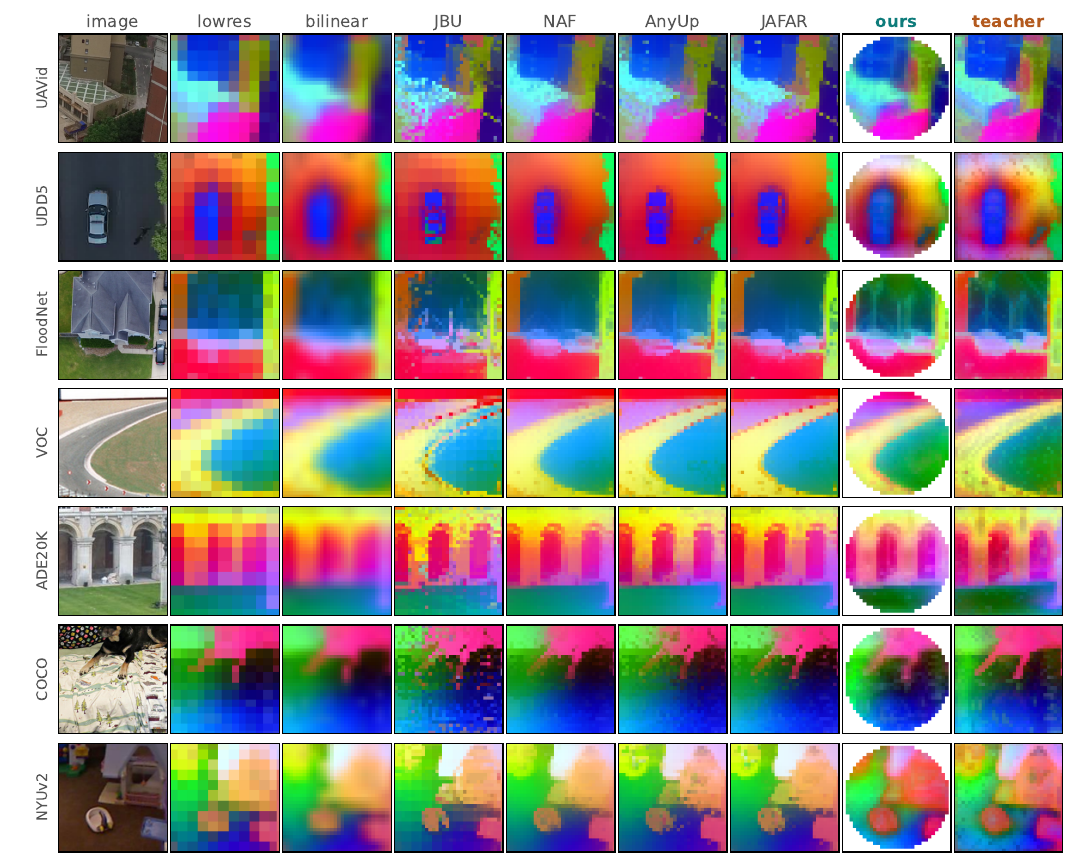}
  \caption{\textbf{Qualitative gallery beyond overhead imagery.} Joint PCA of patch features for one query crop per dataset on drone-view, natural, and indoor benchmarks, computed jointly over the eight sources shown so that colors are comparable within a row. The pattern of the satellite gallery repeats, as on the vehicle on UDD5, the arcades on ADE20K, and the toys on NYUv2, so the foveal prediction is not specific to overhead imagery.}
  \label{fig:gallery_uav}
\end{figure}

\Cref{fig:demo} shows the interface in the regime it is built for, in which one encoded tile is browsed with successive point queries. \Cref{fig:gallery_rs} then extends the qualitative comparison of the main paper to nine further satellite and aerial datasets, and \cref{fig:gallery_uav} covers drone-view, natural, and indoor imagery.

\end{document}